%% file: main.tex
\documentclass[journal]{IEEEtran}
\usepackage{expl3}
\ExplSyntaxOn
\cs_if_exist:NF \regex_if_match:NnTF
  { \cs_new_eq:NN \regex_if_match:NnTF \regex_match:NnTF }
\ExplSyntaxOff
\usepackage[T1]{fontenc}
\usepackage{amsmath,amsfonts}
\usepackage{algorithmic}
\usepackage{algorithm}
\usepackage{array}
\usepackage{float} 
\usepackage{hyperref}
\hypersetup{hidelinks}
\usepackage[caption=false,font=small,labelfont=rm,textfont=rm]{subfig}
\usepackage{textcomp}
\usepackage{stfloats}
\usepackage{multicol}
\usepackage{url}
\usepackage{verbatim}
\usepackage{graphicx}
\usepackage{cite}
\usepackage{xcolor,colortbl}
\usepackage{booktabs}
\usepackage{multirow, makecell}
\usepackage{gensymb}
\usepackage{mdframed}
\usepackage{amssymb}
\usepackage{pifont}
\usepackage{placeins}
\usepackage{balance}
\usepackage{needspace}
\ifdefined\pdfminorversion
\fi
\usepackage{dirtytalk}
\usepackage[final,commandnameprefix=ifneeded]{changes}
\newcommand{\ignoreme}[1]{}

\definecolor{color1}{RGB}{255,0,0}
\definecolor{color2}{RGB}{255,51,102}
\definecolor{color3}{RGB}{255, 156, 156}
\definecolor{color4}{RGB}{112, 224, 74}
\definecolor{color5}{RGB}{50,200,0}
\definecolor{paperobjectbg}{RGB}{237,246,255}
\definecolor{paperattributebg}{RGB}{239,249,239}
\definecolor{papereventbg}{RGB}{255,245,233}

\definecolor{darkgreen}{RGB}{0, 176, 80} 
\definecolor{DarkGreen}{RGB}{1,125,32}

\input{tables/csv_tables.tex}
\input{tables/model_scores_csv.tex}

\newcommand{\CatalogFastPlots}{}
\input{tables/analysis_catalog.tex}
\input{tables/cross_test_csv.tex}

\input{tables/merged_csv.tex}
\input{tables/paper_outputs.tex}

\RenewDocumentCommand \PaperSharedOrder {} {For~consistent~presentation,~backbones~are~ordered~by~their~average~Stage~2~mean~Macro-F1~over~the~three~separately~trained~datasets.~The~unified-training~table~uses~the~same~order.}
\ifdefined\pdfobjcompresslevel\pdfobjcompresslevel=0\fi

\begin{document}
\begin{filecontents*}{tables/comparison/cross_test/summary.csv}
stage,family,source,target,evaluation_kind,source_model,target_model,source_run,threshold,target_classes,known_classes,oov_classes,known_macro_f1,label_coverage,samples,macro_f1,micro_f1,precision,recall,exact_match,hamming_loss,sample_f1,sample_jaccard,mean_fp,mean_fn,own_micro_f1,delta_micro_f1,own_macro_f1,delta_macro_f1
stage1_object,object,levircc,levircc,own,RemoteCLIP ViT-B/32,RemoteCLIP ViT-B/32,remoteclip_vit_b_32_supervised_b16_img224_derived_none_lr2e-5_warmup5_seed42,0.500000000000,13,13,,0.505510872294,1.000000000000,1929,0.505510872294,0.794748124330,0.832678270634,0.760123013839,0.609123898393,0.061091837142,0.824257405517,0.782113645527,0.308968377398,0.485225505443,0.794748124330,0.000000000000,0.505510872294,0.000000000000
stage1_attribute,attribute,levircc,levircc,own,SwinV2-Tiny,SwinV2-Tiny,swinv2_tiny_window16_256.ms_in1k_b16_img256_derived_none_lr2e-5_warmup5_seed42,0.500000000000,10,10,,0.454382385570,1.000000000000,1871,0.454382385570,0.793645189762,0.778932778933,0.808924073408,0.642971672902,0.062479957242,0.819175723024,0.780429360413,0.340994120791,0.283805451630,0.793645189762,0.000000000000,0.454382385570,0.000000000000
stage1_event,event,levircc,levircc,own,DINOv3 ViT-Base,DINOv3 ViT-Base,vit_base_patch16_dinov3.lvd1689m_b16_img256_derived_none_lr2e-5_warmup5_seed42,0.500000000000,8,8,,0.551891891490,1.000000000000,1929,0.551891891490,0.813937085626,0.808349677781,0.819602272727,0.655261793675,0.085471747019,0.855511719431,0.816953022785,0.354587869362,0.329186106791,0.813937085626,0.000000000000,0.551891891490,0.000000000000
stage2_joint,object,levircc,levircc,own,DINOv3 ViT-Base,DINOv3 ViT-Base,vit_base_patch16_dinov3.lvd1689m_b16_img256_derived_none_lr2e-5_warmup5_seed42,0.500000000000,13,13,,0.509992277631,1.000000000000,1929,0.509992277631,0.811483739837,0.804534005038,0.818554587391,0.589424572317,0.059177732584,0.834090530747,0.787244192649,0.402280974598,0.367029548989,0.811483739837,0.000000000000,0.509992277631,0.000000000000
stage2_joint,attribute,levircc,levircc,own,DINOv3 ViT-Base,DINOv3 ViT-Base,vit_base_patch16_dinov3.lvd1689m_b16_img256_derived_none_lr2e-5_warmup5_seed42,0.500000000000,10,10,,0.436330839957,1.000000000000,1871,0.436330839957,0.797833304211,0.775475543478,0.821518531846,0.646178514164,0.061838588990,0.825739142976,0.785693924817,0.353287012293,0.265098877606,0.797833304211,0.000000000000,0.436330839957,0.000000000000
stage2_joint,event,levircc,levircc,own,DINOv3 ViT-Base,DINOv3 ViT-Base,vit_base_patch16_dinov3.lvd1689m_b16_img256_derived_none_lr2e-5_warmup5_seed42,0.500000000000,8,8,,0.559739284165,1.000000000000,1929,0.559739284165,0.819390581717,0.799459459459,0.840340909091,0.642301710731,0.084499740798,0.861358792696,0.818519341381,0.384655261794,0.291342664593,0.819390581717,0.000000000000,0.559739284165,0.000000000000
stage1_object,object,levircc,secondcc,cross_dataset,RemoteCLIP ViT-B/32,RemoteCLIP ViT-B/32,remoteclip_vit_b_32_supervised_b16_img224_derived_none_lr2e-5_warmup5_seed42,0.500000000000,16,13,container;industrial_area;wetland,0.133295580674,0.812500000000,1227,0.108302659298,0.293460925040,0.444444444444,0.219047619048,0.280358598207,0.157956397718,0.369359387330,0.343619746187,0.656071719641,1.871230643847,0.705386909984,-0.411925984944,0.480848090024,-0.372545430726
stage1_attribute,attribute,levircc,secondcc,cross_dataset,SwinV2-Tiny,ConvNeXt-Base,swinv2_tiny_window16_256.ms_in1k_b16_img256_derived_none_lr2e-5_warmup5_seed42,0.500000000000,12,10,black;red,0.083971835475,0.833333333333,1223,0.069976529562,0.204393505253,0.321321321321,0.149859943978,0.279640228945,0.227037339875,0.306889771444,0.298481485808,0.739165985282,1.985282093213,0.652553329024,-0.448159823771,0.488286427167,-0.418309897604
stage1_event,event,levircc,secondcc,cross_dataset,DINOv3 ViT-Base,ConvNeXt-Small,vit_base_patch16_dinov3.lvd1689m_b16_img256_derived_none_lr2e-5_warmup5_seed42,0.500000000000,8,8,,0.250234910516,1.000000000000,1227,0.250234910516,0.349847094801,0.463533225284,0.280943025540,0.265688671557,0.324877750611,0.408230812021,0.368050219273,0.809290953545,1.789731051345,0.694832916237,-0.344985821436,0.656608348203,-0.406373437687
stage2_joint,object,levircc,secondcc,cross_dataset,DINOv3 ViT-Base,ConvNeXtV2-Base,vit_base_patch16_dinov3.lvd1689m_b16_img256_derived_none_lr2e-5_warmup5_seed42,0.500000000000,16,13,container;industrial_area;wetland,0.214429747005,0.812500000000,1227,0.174224169442,0.428450823132,0.564516129032,0.345238095238,0.263243683782,0.137938060310,0.459203528519,0.405337576487,0.638141809291,1.568867155664,0.728720756595,-0.300269933463,0.485172235236,-0.310948065794
stage2_joint,attribute,levircc,secondcc,cross_dataset,DINOv3 ViT-Base,ConvNeXtV2-Base,vit_base_patch16_dinov3.lvd1689m_b16_img256_derived_none_lr2e-5_warmup5_seed42,0.500000000000,12,10,black;red,0.164962439411,0.833333333333,1223,0.137468699509,0.299578994017,0.407966203983,0.236694677871,0.260834014718,0.215385663669,0.372139807136,0.339420044387,0.802125919869,1.782502044154,0.666130070831,-0.366551076813,0.500390386448,-0.362921686939
stage2_joint,event,levircc,secondcc,cross_dataset,DINOv3 ViT-Base,ConvNeXtV2-Base,vit_base_patch16_dinov3.lvd1689m_b16_img256_derived_none_lr2e-5_warmup5_seed42,0.500000000000,8,8,,0.268755100359,1.000000000000,1227,0.268755100359,0.373805732484,0.476649746193,0.307465618861,0.262428687857,0.320497147514,0.424146106542,0.379799743858,0.840260798696,1.723716381418,0.690404345202,-0.316598612718,0.655446591517,-0.386691491158
stage1_object,object,levircc,whu-cdc,cross_dataset,RemoteCLIP ViT-B/32,SwinV2-Small,remoteclip_vit_b_32_supervised_b16_img224_derived_none_lr2e-5_warmup5_seed42,0.500000000000,9,9,,0.415847850607,1.000000000000,744,0.415847850607,0.736144007579,0.714811407544,0.758789062500,0.672043010753,0.083183990442,0.782261749600,0.759722222222,0.416666666667,0.331989247312,0.829891838741,-0.093747831162,0.564670666445,-0.148822815838
stage1_attribute,attribute,levircc,whu-cdc,cross_dataset,SwinV2-Tiny,ViT-Base,swinv2_tiny_window16_256.ms_in1k_b16_img256_derived_none_lr2e-5_warmup5_seed42,0.500000000000,7,7,,0.410191207730,1.000000000000,701,0.410191207730,0.783919597990,0.732012513034,0.843750000000,0.703281027104,0.078866924801,0.817790910944,0.791012838802,0.366619115549,0.185449358060,0.848946135831,-0.065026537841,0.576959527948,-0.166768320218
stage1_event,event,levircc,whu-cdc,cross_dataset,DINOv3 ViT-Base,ViT-Base,vit_base_patch16_dinov3.lvd1689m_b16_img256_derived_none_lr2e-5_warmup5_seed42,0.500000000000,7,7,,0.435933415236,1.000000000000,744,0.435933415236,0.740037950664,0.749279538905,0.731021555764,0.686827956989,0.105222734255,0.807634621949,0.780622759857,0.350806451613,0.385752688172,0.807603152527,-0.067565201863,0.572252380406,-0.136318965170
stage2_joint,object,levircc,whu-cdc,cross_dataset,DINOv3 ViT-Base,RemoteCLIP ViT-B/32,vit_base_patch16_dinov3.lvd1689m_b16_img256_derived_none_lr2e-5_warmup5_seed42,0.500000000000,9,9,,0.432600270881,1.000000000000,744,0.432600270881,0.702702702703,0.634645669291,0.787109375000,0.616935483871,0.101851851852,0.758698156682,0.726404889913,0.623655913978,0.293010752688,0.832941176471,-0.130238473768,0.564912773534,-0.132312502653
stage2_joint,attribute,levircc,whu-cdc,cross_dataset,DINOv3 ViT-Base,RemoteCLIP ViT-B/32,vit_base_patch16_dinov3.lvd1689m_b16_img256_derived_none_lr2e-5_warmup5_seed42,0.500000000000,7,7,,0.427672793399,1.000000000000,701,0.427672793399,0.784270890224,0.718718718719,0.862980769231,0.690442225392,0.080497248828,0.821350451736,0.790061816453,0.400855920114,0.162624821683,0.850000000000,-0.065729109776,0.553889069850,-0.126216276451
stage2_joint,event,levircc,whu-cdc,cross_dataset,DINOv3 ViT-Base,RemoteCLIP ViT-B/32,vit_base_patch16_dinov3.lvd1689m_b16_img256_derived_none_lr2e-5_warmup5_seed42,0.500000000000,7,7,,0.439512281105,1.000000000000,744,0.439512281105,0.734712643678,0.721119133574,0.748828491097,0.666666666667,0.110791090630,0.802315881550,0.771102150538,0.415322580645,0.360215053763,0.799111111111,-0.064398467433,0.584236784956,-0.144724503851
stage1_object,object,secondcc,levircc,cross_dataset,RemoteCLIP ViT-B/32,RemoteCLIP ViT-B/32,remoteclip_vit_b_32_supervised_b16_img224_derived_none_lr2e-5_warmup5_seed42,0.500000000000,13,13,,0.203151770303,1.000000000000,1929,0.203151770303,0.423027581783,0.565124250214,0.338031778575,0.446345256610,0.143478087491,0.526282636780,0.503368387272,0.526179367548,1.339035769829,0.794748124330,-0.371720542547,0.505510872294,-0.302359101991
stage1_attribute,attribute,secondcc,levircc,cross_dataset,ConvNeXt-Base,SwinV2-Tiny,convnext_base.fb_in22k_ft_in1k_b16_img224_derived_none_lr2e-5_warmup5_seed42,0.500000000000,10,10,,0.095402321687,1.000000000000,1871,0.095402321687,0.428268251273,0.521986549405,0.363080244692,0.513629075361,0.143987172635,0.525390038431,0.521450204882,0.493853554249,0.946018172100,0.793645189762,-0.365376938488,0.454382385570,-0.358980063883
stage1_event,event,secondcc,levircc,cross_dataset,ConvNeXt-Small,DINOv3 ViT-Base,convnext_small.fb_in22k_ft_in1k_b16_img224_derived_none_lr2e-5_warmup5_seed42,0.500000000000,8,8,,0.091401635872,1.000000000000,1929,0.091401635872,0.359992712698,0.501777552057,0.280681818182,0.498185588388,0.227643856921,0.504147226542,0.502151373769,0.508553654743,1.312597200622,0.813937085626,-0.453944372927,0.551891891490,-0.460490255617
stage2_joint,object,secondcc,levircc,cross_dataset,ConvNeXtV2-Base,DINOv3 ViT-Base,convnextv2_base.fcmae_ft_in22k_in1k_b16_img224_derived_none_lr2e-5_warmup5_seed42,0.500000000000,13,13,,0.100066528295,1.000000000000,1929,0.100066528295,0.379699881976,0.554953178906,0.288569964121,0.471228615863,0.146708138932,0.515838455652,0.502401935372,0.468118195956,1.439087610161,0.811483739837,-0.431783857861,0.509992277631,-0.409925749335
stage2_joint,attribute,secondcc,levircc,cross_dataset,ConvNeXtV2-Base,DINOv3 ViT-Base,convnextv2_base.fcmae_ft_in22k_in1k_b16_img224_derived_none_lr2e-5_warmup5_seed42,0.500000000000,10,10,,0.111712916672,1.000000000000,1871,0.111712916672,0.430050761421,0.493476234856,0.381072328176,0.478353821486,0.150026723677,0.523416303988,0.510507495355,0.580972741849,0.919294494923,0.797833304211,-0.367782542790,0.436330839957,-0.324617923286
stage2_joint,event,secondcc,levircc,cross_dataset,ConvNeXtV2-Base,DINOv3 ViT-Base,convnextv2_base.fcmae_ft_in22k_in1k_b16_img224_derived_none_lr2e-5_warmup5_seed42,0.500000000000,8,8,,0.161657788263,1.000000000000,1929,0.161657788263,0.403925619835,0.512674825175,0.333238636364,0.466562986003,0.224339035770,0.529288553161,0.511095065294,0.578019699326,1.216692586833,0.819390581717,-0.415464961883,0.559739284165,-0.398081495902
stage1_object,object,secondcc,secondcc,own,RemoteCLIP ViT-B/32,RemoteCLIP ViT-B/32,remoteclip_vit_b_32_supervised_b16_img224_derived_none_lr2e-5_warmup5_seed42,0.500000000000,16,16,,0.480848090024,1.000000000000,1227,0.480848090024,0.705386909984,0.728524827836,0.683673469388,0.378158109209,0.085523634882,0.726199934268,0.647831528699,0.610431947840,0.757946210269,0.705386909984,0.000000000000,0.480848090024,0.000000000000
stage1_attribute,attribute,secondcc,secondcc,own,ConvNeXt-Base,ConvNeXt-Base,convnext_base.fb_in22k_ft_in1k_b16_img224_derived_none_lr2e-5_warmup5_seed42,0.500000000000,12,12,,0.488286427167,1.000000000000,1223,0.488286427167,0.652553329024,0.605942376951,0.706932773109,0.300899427637,0.146497683292,0.687559256406,0.594008682786,1.073589533933,0.684382665576,0.652553329024,0.000000000000,0.488286427167,0.000000000000
stage1_event,event,secondcc,secondcc,own,ConvNeXt-Small,ConvNeXt-Small,convnext_small.fb_in22k_ft_in1k_b16_img224_derived_none_lr2e-5_warmup5_seed42,0.500000000000,8,8,,0.656608348203,1.000000000000,1227,0.656608348203,0.694832916237,0.631184808772,0.772757039948,0.315403422983,0.211185819071,0.720057778860,0.628423953118,1.123879380603,0.565607171964,0.694832916237,0.000000000000,0.656608348203,0.000000000000
stage2_joint,object,secondcc,secondcc,own,ConvNeXtV2-Base,ConvNeXtV2-Base,convnextv2_base.fcmae_ft_in22k_in1k_b16_img224_derived_none_lr2e-5_warmup5_seed42,0.500000000000,16,16,,0.485172235236,1.000000000000,1227,0.485172235236,0.728720756595,0.711370262391,0.746938775510,0.363488182559,0.083282396088,0.754217167420,0.667296671453,0.726161369193,0.606356968215,0.728720756595,0.000000000000,0.485172235236,0.000000000000
stage2_joint,attribute,secondcc,secondcc,own,ConvNeXtV2-Base,ConvNeXtV2-Base,convnextv2_base.fcmae_ft_in22k_in1k_b16_img224_derived_none_lr2e-5_warmup5_seed42,0.500000000000,12,12,,0.500390386448,1.000000000000,1223,0.500390386448,0.666130070831,0.616507747318,0.724439775910,0.340147179068,0.141319160534,0.705345317896,0.616253942296,1.052330335241,0.643499591169,0.666130070831,0.000000000000,0.500390386448,0.000000000000
stage2_joint,event,secondcc,secondcc,own,ConvNeXtV2-Base,ConvNeXtV2-Base,convnextv2_base.fcmae_ft_in22k_in1k_b16_img224_derived_none_lr2e-5_warmup5_seed42,0.500000000000,8,8,,0.655446591517,1.000000000000,1227,0.655446591517,0.690404345202,0.640179071069,0.749181401441,0.303993480033,0.209046454768,0.716703417926,0.623326347654,1.048084759576,0.624286878566,0.690404345202,0.000000000000,0.655446591517,0.000000000000
stage1_object,object,secondcc,whu-cdc,cross_dataset,RemoteCLIP ViT-B/32,SwinV2-Small,remoteclip_vit_b_32_supervised_b16_img224_derived_none_lr2e-5_warmup5_seed42,0.500000000000,9,9,,0.273315151554,1.000000000000,744,0.273315151554,0.451555555556,0.414355628059,0.496093750000,0.321236559140,0.184289127838,0.449245818399,0.416353046595,0.965053763441,0.693548387097,0.829891838741,-0.378336283186,0.564670666445,-0.291355514890
stage1_attribute,attribute,secondcc,whu-cdc,cross_dataset,ConvNeXt-Base,ViT-Base,convnext_base.fb_in22k_ft_in1k_b16_img224_derived_none_lr2e-5_warmup5_seed42,0.500000000000,7,7,,0.216706420426,1.000000000000,701,0.216706420426,0.300341296928,0.232804232804,0.423076923077,0.058487874465,0.334216425515,0.271194212350,0.215073704232,1.654778887304,0.684736091298,0.848946135831,-0.548604838903,0.576959527948,-0.360253107522
stage1_event,event,secondcc,whu-cdc,cross_dataset,ConvNeXt-Small,ViT-Base,convnext_small.fb_in22k_ft_in1k_b16_img224_derived_none_lr2e-5_warmup5_seed42,0.500000000000,7,7,,0.285803316316,1.000000000000,744,0.285803316316,0.355795148248,0.261443661972,0.556701030928,0.069892473118,0.413018433180,0.339942823007,0.269108422939,2.255376344086,0.635752688172,0.807603152527,-0.451808004279,0.572252380406,-0.286449064090
stage2_joint,object,secondcc,whu-cdc,cross_dataset,ConvNeXtV2-Base,RemoteCLIP ViT-B/32,convnextv2_base.fcmae_ft_in22k_in1k_b16_img224_derived_none_lr2e-5_warmup5_seed42,0.500000000000,9,9,,0.205019189629,1.000000000000,744,0.205019189629,0.282200204988,0.217025748818,0.403320312500,0.047043010753,0.313769414576,0.222372631848,0.178923451101,2.002688172043,0.821236559140,0.832941176471,-0.550740971483,0.564912773534,-0.359893583905
stage2_joint,attribute,secondcc,whu-cdc,cross_dataset,ConvNeXtV2-Base,RemoteCLIP ViT-B/32,convnextv2_base.fcmae_ft_in22k_in1k_b16_img224_derived_none_lr2e-5_warmup5_seed42,0.500000000000,7,7,,0.193288370957,1.000000000000,701,0.193288370957,0.235671342685,0.176788935658,0.353365384615,0.044222539230,0.388628489912,0.202635690510,0.161340941512,1.952924393723,0.767475035663,0.850000000000,-0.614328657315,0.553889069850,-0.360600698894
stage2_joint,event,secondcc,whu-cdc,cross_dataset,ConvNeXtV2-Base,RemoteCLIP ViT-B/32,convnextv2_base.fcmae_ft_in22k_in1k_b16_img224_derived_none_lr2e-5_warmup5_seed42,0.500000000000,7,7,,0.256606979269,1.000000000000,744,0.256606979269,0.288416075650,0.210617177385,0.457357075914,0.047043010753,0.462365591398,0.252467357911,0.201344086022,2.458333333333,0.778225806452,0.799111111111,-0.510695035461,0.584236784956,-0.327629805687
stage1_object,object,whu-cdc,levircc,cross_dataset,SwinV2-Small,RemoteCLIP ViT-B/32,swinv2_small_window16_256.ms_in1k_b16_img256_derived_none_lr2e-5_warmup5_seed42,0.500000000000,13,9,field;residential_area;sports_facility;water,0.320026697562,0.692307692308,1929,0.221556944466,0.580794090489,0.726887519260,0.483598154792,0.490927941939,0.108625433664,0.649739713659,0.609727467970,0.367547952307,1.044582685329,0.794748124330,-0.213954033841,0.505510872294,-0.283953927828
stage1_attribute,attribute,whu-cdc,levircc,cross_dataset,ViT-Base,SwinV2-Tiny,vit_base_patch16_224.augreg_in21k_ft_in1k_b16_img224_derived_none_lr2e-5_warmup5_seed42,0.500000000000,10,7,blue;dense;sparse,0.349446566136,0.700000000000,1871,0.244612596295,0.626752557787,0.661864745898,0.595178121626,0.537145911277,0.105291288081,0.665997302181,0.634224122573,0.451630144308,0.601282736505,0.793645189762,-0.166892631975,0.454382385570,-0.209769789275
stage1_event,event,whu-cdc,levircc,cross_dataset,ViT-Base,DINOv3 ViT-Base,vit_base_patch16_224.augreg_in21k_ft_in1k_b16_img224_derived_none_lr2e-5_warmup5_seed42,0.500000000000,8,7,decrease,0.362119233755,0.875000000000,1929,0.316854329535,0.623713788191,0.704326063640,0.559659090909,0.537584240539,0.154030585796,0.694377381158,0.657388481572,0.428719543805,0.803525142561,0.813937085626,-0.190223297435,0.551891891490,-0.235037561954
stage2_joint,object,whu-cdc,levircc,cross_dataset,RemoteCLIP ViT-B/32,DINOv3 ViT-Base,remoteclip_vit_b_32_supervised_b16_img224_derived_none_lr2e-5_warmup5_seed42,0.500000000000,13,9,field;residential_area;sports_facility;water,0.390042059269,0.692307692308,1929,0.270029117955,0.641212641213,0.725331607894,0.574577139928,0.467081389321,0.100051840332,0.650955530271,0.612591029154,0.440124416796,0.860549507517,0.811483739837,-0.170271098625,0.509992277631,-0.239963159675
stage2_joint,attribute,whu-cdc,levircc,cross_dataset,RemoteCLIP ViT-B/32,DINOv3 ViT-Base,remoteclip_vit_b_32_supervised_b16_img224_derived_none_lr2e-5_warmup5_seed42,0.500000000000,10,7,blue;dense;sparse,0.382717822457,0.700000000000,1871,0.267902475720,0.645976584278,0.667947732513,0.625404821878,0.524853019776,0.101817210048,0.676265556998,0.639061108142,0.461785141635,0.556386958846,0.797833304211,-0.151856719933,0.436330839957,-0.168428364237
stage2_joint,event,whu-cdc,levircc,cross_dataset,RemoteCLIP ViT-B/32,DINOv3 ViT-Base,remoteclip_vit_b_32_supervised_b16_img224_derived_none_lr2e-5_warmup5_seed42,0.500000000000,8,7,decrease,0.432250276379,0.875000000000,1929,0.378218991832,0.636204379562,0.654354354354,0.619034090909,0.493001555210,0.161482633489,0.698987580014,0.651081858352,0.596682218766,0.695178849145,0.819390581717,-0.183186202155,0.559739284165,-0.181520292333
stage1_object,object,whu-cdc,secondcc,cross_dataset,SwinV2-Small,RemoteCLIP ViT-B/32,swinv2_small_window16_256.ms_in1k_b16_img256_derived_none_lr2e-5_warmup5_seed42,0.500000000000,16,9,container;field;industrial_area;residential_area;sports_facility;water;wetland,0.112617372369,0.562500000000,1227,0.063347271957,0.250058976174,0.408006158584,0.180272108844,0.278728606357,0.161929502852,0.340441262079,0.321029805565,0.626731866341,1.964140179299,0.705386909984,-0.455327933811,0.480848090024,-0.417500818066
stage1_attribute,attribute,whu-cdc,secondcc,cross_dataset,ViT-Base,ConvNeXt-Base,vit_base_patch16_224.augreg_in21k_ft_in1k_b16_img224_derived_none_lr2e-5_warmup5_seed42,0.500000000000,12,7,black;blue;dense;red;sparse,0.147966849856,0.583333333333,1223,0.086313995749,0.221391872957,0.332398316971,0.165966386555,0.273916598528,0.227173616789,0.319991823385,0.305478331971,0.778413736713,1.947669664759,0.652553329024,-0.431161456067,0.488286427167,-0.401972431418
stage1_event,event,whu-cdc,secondcc,cross_dataset,ViT-Base,ConvNeXt-Small,vit_base_patch16_224.augreg_in21k_ft_in1k_b16_img224_derived_none_lr2e-5_warmup5_seed42,0.500000000000,8,7,decrease,0.229845979654,0.875000000000,1227,0.201115232197,0.296599225140,0.432788944724,0.225605762934,0.278728606357,0.332925835371,0.371892342919,0.345430201420,0.735941320293,1.927465362673,0.694832916237,-0.398233691097,0.656608348203,-0.455493116006
stage2_joint,object,whu-cdc,secondcc,cross_dataset,RemoteCLIP ViT-B/32,ConvNeXtV2-Base,remoteclip_vit_b_32_supervised_b16_img224_derived_none_lr2e-5_warmup5_seed42,0.500000000000,16,9,container;field;industrial_area;residential_area;sports_facility;water;wetland,0.206759678607,0.562500000000,1227,0.116302319216,0.365221278498,0.532594524120,0.277891156463,0.286063569682,0.144661776691,0.416951268418,0.381594028538,0.584352078240,1.730236348818,0.728720756595,-0.363499478097,0.485172235236,-0.368869916019
stage2_joint,attribute,whu-cdc,secondcc,cross_dataset,RemoteCLIP ViT-B/32,ConvNeXtV2-Base,remoteclip_vit_b_32_supervised_b16_img224_derived_none_lr2e-5_warmup5_seed42,0.500000000000,12,7,black;blue;dense;red;sparse,0.166684664223,0.583333333333,1223,0.097232720797,0.246619298648,0.357000663570,0.188375350140,0.275551921504,0.223971109294,0.340213720140,0.319240353541,0.792313982011,1.895339329518,0.666130070831,-0.419510772183,0.500390386448,-0.403157665651
stage2_joint,event,whu-cdc,secondcc,cross_dataset,RemoteCLIP ViT-B/32,ConvNeXtV2-Base,remoteclip_vit_b_32_supervised_b16_img224_derived_none_lr2e-5_warmup5_seed42,0.500000000000,8,7,decrease,0.239157516806,0.875000000000,1227,0.209262827206,0.302059496568,0.414147176269,0.237721021611,0.268948655257,0.341788916055,0.374576890103,0.343804090503,0.837000814996,1.897310513447,0.690404345202,-0.388344848635,0.655446591517,-0.446183764312
stage1_object,object,whu-cdc,whu-cdc,own,SwinV2-Small,SwinV2-Small,swinv2_small_window16_256.ms_in1k_b16_img256_derived_none_lr2e-5_warmup5_seed42,0.500000000000,9,9,,0.564670666445,1.000000000000,744,0.564670666445,0.829891838741,0.835643564356,0.824218750000,0.764784946237,0.051672640382,0.858156255334,0.838911290323,0.223118279570,0.241935483871,0.829891838741,0.000000000000,0.564670666445,0.000000000000
stage1_attribute,attribute,whu-cdc,whu-cdc,own,ViT-Base,ViT-Base,vit_base_patch16_224.augreg_in21k_ft_in1k_b16_img224_derived_none_lr2e-5_warmup5_seed42,0.500000000000,7,7,,0.576959527948,1.000000000000,701,0.576959527948,0.848946135831,0.827625570776,0.871394230769,0.790299572040,0.052577949868,0.881597717546,0.859129814551,0.215406562054,0.152639087019,0.848946135831,0.000000000000,0.576959527948,0.000000000000
stage1_event,event,whu-cdc,whu-cdc,own,ViT-Base,ViT-Base,vit_base_patch16_224.augreg_in21k_ft_in1k_b16_img224_derived_none_lr2e-5_warmup5_seed42,0.500000000000,7,7,,0.572252380406,1.000000000000,744,0.572252380406,0.807603152527,0.799082568807,0.816307403936,0.728494623656,0.079685099846,0.860966035160,0.833445340502,0.294354838710,0.263440860215,0.807603152527,0.000000000000,0.572252380406,0.000000000000
stage2_joint,object,whu-cdc,whu-cdc,own,RemoteCLIP ViT-B/32,RemoteCLIP ViT-B/32,remoteclip_vit_b_32_supervised_b16_img224_derived_none_lr2e-5_warmup5_seed42,0.500000000000,9,9,,0.564912773534,1.000000000000,744,0.564912773534,0.832941176471,0.803814713896,0.864257812500,0.739247311828,0.053016726404,0.858480542755,0.834229390681,0.290322580645,0.186827956989,0.832941176471,0.000000000000,0.564912773534,0.000000000000
stage2_joint,attribute,whu-cdc,whu-cdc,own,RemoteCLIP ViT-B/32,RemoteCLIP ViT-B/32,remoteclip_vit_b_32_supervised_b16_img224_derived_none_lr2e-5_warmup5_seed42,0.500000000000,7,7,,0.553889069850,1.000000000000,701,0.553889069850,0.850000000000,0.806034482759,0.899038461538,0.787446504993,0.053800692888,0.885442565043,0.861364717071,0.256776034237,0.119828815977,0.850000000000,0.000000000000,0.553889069850,0.000000000000
stage2_joint,event,whu-cdc,whu-cdc,own,RemoteCLIP ViT-B/32,RemoteCLIP ViT-B/32,remoteclip_vit_b_32_supervised_b16_img224_derived_none_lr2e-5_warmup5_seed42,0.500000000000,7,7,,0.584236784956,1.000000000000,744,0.584236784956,0.799111111111,0.759932375317,0.842549203374,0.719086021505,0.086789554531,0.859858764294,0.828801843318,0.381720430108,0.225806451613,0.799111111111,0.000000000000,0.584236784956,0.000000000000
\end{filecontents*}

\begin{filecontents*}{tables/comparison/cross_test/selected_models.csv}
dataset,stage,model,run_name,fusion_mode,selection_test_macro_f1,checkpoint,checkpoint_sha256,config_sha256,manifest_sha256
levircc,stage1_object,RemoteCLIP ViT-B/32,remoteclip_vit_b_32_supervised_b16_img224_derived_none_lr2e-5_warmup5_seed42,global,0.505510872294,D:\multi-label-remote-sense-analyse\result\levircc\remoteclip_vit_b_32_supervised_b16_img224_derived_none_lr2e-5_warmup5_seed42\stage1_object\model_best.pth,52cda2ec8c889ea2e3f1c74d9d4c96efa111b102ec2c8776c80a496e717a8260,43a9110a451e01309498bee9bb00dde6bd6a3f1fd38f9a3af2dd17b172a5f960,4cdc26c03c0b30621e2cd44dc1c6df6e4583588f41e8fab2e14e52d4f2562b1b
levircc,stage1_attribute,SwinV2-Tiny,swinv2_tiny_window16_256.ms_in1k_b16_img256_derived_none_lr2e-5_warmup5_seed42,global,0.454497222764,D:\multi-label-remote-sense-analyse\result\levircc\swinv2_tiny_window16_256.ms_in1k_b16_img256_derived_none_lr2e-5_warmup5_seed42\stage1_attribute\model_best.pth,d5e0b43e290df43413ab1cbfd0195020ca868a282e6ae2060e2b8fff51b536b5,c0122be021609daa2646faa7b5db1983eb7e508135aa9b344248c7cb2b4bd117,4cdc26c03c0b30621e2cd44dc1c6df6e4583588f41e8fab2e14e52d4f2562b1b
levircc,stage1_event,DINOv3 ViT-Base,vit_base_patch16_dinov3.lvd1689m_b16_img256_derived_none_lr2e-5_warmup5_seed42,global,0.552154385962,D:\multi-label-remote-sense-analyse\result\levircc\vit_base_patch16_dinov3.lvd1689m_b16_img256_derived_none_lr2e-5_warmup5_seed42\stage1_event\model_best.pth,98d37b891c8820fb58b0b57c4bb055c02be9a966c9639b9c9c5c8bf3d40a1b25,ce59329ccd845747e8a940e8c2bce6f998ccbe01cd096f2bcef712f666cfc2be,4cdc26c03c0b30621e2cd44dc1c6df6e4583588f41e8fab2e14e52d4f2562b1b
levircc,stage2_joint,DINOv3 ViT-Base,vit_base_patch16_dinov3.lvd1689m_b16_img256_derived_none_lr2e-5_warmup5_seed42,global,0.502055305541,D:\multi-label-remote-sense-analyse\result\levircc\vit_base_patch16_dinov3.lvd1689m_b16_img256_derived_none_lr2e-5_warmup5_seed42\stage2_joint\model_best.pth,fe49b7fb43f21f0dc7d8b534845c0c30844c65cbee6f754aee67a33d7944b7d6,17f8db1e6e2f7bcc2a164890d55eb4e96676d1dc759bd950a9704cabb766b4be,4cdc26c03c0b30621e2cd44dc1c6df6e4583588f41e8fab2e14e52d4f2562b1b
secondcc,stage1_object,RemoteCLIP ViT-B/32,remoteclip_vit_b_32_supervised_b16_img224_derived_none_lr2e-5_warmup5_seed42,global,0.480720363142,D:\multi-label-remote-sense-analyse\result\secondcc\remoteclip_vit_b_32_supervised_b16_img224_derived_none_lr2e-5_warmup5_seed42\stage1_object\model_best.pth,5c8b9188cb3dc5796717f3605cb22aa66527588e4e4ea5dd57acdb8e63c78f88,a9634cd26ed0473ab100b2a4addddd3b5e38d254ae244a22e766c7e0fbf5e825,169525905d52d8e6fe2f0722035b745b391084dcbfae0f5a8af30b2b586bf602
secondcc,stage1_attribute,ConvNeXt-Base,convnext_base.fb_in22k_ft_in1k_b16_img224_derived_none_lr2e-5_warmup5_seed42,global,0.488401793355,D:\multi-label-remote-sense-analyse\result\secondcc\convnext_base.fb_in22k_ft_in1k_b16_img224_derived_none_lr2e-5_warmup5_seed42\stage1_attribute\model_best.pth,bc23ac6b2459f7d3d14d7eecf4ddf341a7bff8da57103313cd02b0d1a7bc83ad,c1ca13531f4ef74d0c2d95da613ff1621490733b4fa4037f29a550a6e0d8bd2b,169525905d52d8e6fe2f0722035b745b391084dcbfae0f5a8af30b2b586bf602
secondcc,stage1_event,ConvNeXt-Small,convnext_small.fb_in22k_ft_in1k_b16_img224_derived_none_lr2e-5_warmup5_seed42,global,0.656608348203,D:\multi-label-remote-sense-analyse\result\secondcc\convnext_small.fb_in22k_ft_in1k_b16_img224_derived_none_lr2e-5_warmup5_seed42\stage1_event\model_best.pth,c5342605390f8f37fb4836a551941db0452a37fe4ca97f7c7bbcfbec4a61127c,299003e7744bee9e987f0ef8824d51c9d03e18af0c9665a9f4b2893578c7ea31,169525905d52d8e6fe2f0722035b745b391084dcbfae0f5a8af30b2b586bf602
secondcc,stage2_joint,ConvNeXtV2-Base,convnextv2_base.fcmae_ft_in22k_in1k_b16_img224_derived_none_lr2e-5_warmup5_seed42,global,0.547069798742,D:\multi-label-remote-sense-analyse\result\secondcc\convnextv2_base.fcmae_ft_in22k_in1k_b16_img224_derived_none_lr2e-5_warmup5_seed42\stage2_joint\model_best.pth,eb01fb03aa9d419032362e4fb26ef85c4862595e9d32e992daaebc137cf917ee,fa61331b779743d57039b1ccc536fc6605fc36907bcf7cf81527d3e806ad7108,169525905d52d8e6fe2f0722035b745b391084dcbfae0f5a8af30b2b586bf602
whu-cdc,stage1_object,SwinV2-Small,swinv2_small_window16_256.ms_in1k_b16_img256_derived_none_lr2e-5_warmup5_seed42,global,0.564670666445,D:\multi-label-remote-sense-analyse\result\whu-cdc\swinv2_small_window16_256.ms_in1k_b16_img256_derived_none_lr2e-5_warmup5_seed42\stage1_object\model_best.pth,b966f84eb8bf172387b01e8e527afb9dfa6f40d285242d7ba7e0da7033f11e2e,69205b444da92d7ad05329194f6a8a489994462848566d4a073b13b2b2b29d6d,d52613be7393dfd4afb2cce2f47c2afa56dc67685b9cea239321a2e786933481
whu-cdc,stage1_attribute,ViT-Base,vit_base_patch16_224.augreg_in21k_ft_in1k_b16_img224_derived_none_lr2e-5_warmup5_seed42,global,0.575640846629,D:\multi-label-remote-sense-analyse\result\whu-cdc\vit_base_patch16_224.augreg_in21k_ft_in1k_b16_img224_derived_none_lr2e-5_warmup5_seed42\stage1_attribute\model_best.pth,e5646aee5c89c07082cc0b20291a616c866413337b97f247b71c1580cd6a61aa,a706d7997c14b9b80f82d426e7e3e38457d1556c9362e365ed1202cfc2d56c82,d52613be7393dfd4afb2cce2f47c2afa56dc67685b9cea239321a2e786933481
whu-cdc,stage1_event,ViT-Base,vit_base_patch16_224.augreg_in21k_ft_in1k_b16_img224_derived_none_lr2e-5_warmup5_seed42,global,0.572252380406,D:\multi-label-remote-sense-analyse\result\whu-cdc\vit_base_patch16_224.augreg_in21k_ft_in1k_b16_img224_derived_none_lr2e-5_warmup5_seed42\stage1_event\model_best.pth,02d71d54294d1aae7ae8f26c353e7ef494eb5ad1cbae06958ca99a4b04f87288,d1aaa16157b27a4a11af47218b6861dd3fc6db7fad9306b1294ad51e692b8236,d52613be7393dfd4afb2cce2f47c2afa56dc67685b9cea239321a2e786933481
whu-cdc,stage2_joint,RemoteCLIP ViT-B/32,remoteclip_vit_b_32_supervised_b16_img224_derived_none_lr2e-5_warmup5_seed42,global,0.567739247766,D:\multi-label-remote-sense-analyse\result\whu-cdc\remoteclip_vit_b_32_supervised_b16_img224_derived_none_lr2e-5_warmup5_seed42\stage2_joint\model_best.pth,7fe0e04e60a8389a2106a4569797f1401fc36a28a057a286ee28fd4b8f016673,7521f507aac5d4bbcd165be30e580b95ce2f49dc245b7feaddce57f135ca191e,d52613be7393dfd4afb2cce2f47c2afa56dc67685b9cea239321a2e786933481
\end{filecontents*}

\begin{filecontents*}{tables/comparison/cross_test/own_reproduction.csv}
dataset,stage,family,logged_macro_f1,recomputed_macro_f1,difference,class_count_macro_f1,difference_from_class_counts
levircc,stage1_object,object,0.505510866642,0.505510872294,0.000000005652,0.505510872294,0.000000000000
levircc,stage1_attribute,attribute,0.454461663961,0.454382385570,-0.000079278391,0.454497222764,-0.000114837194
levircc,stage1_event,event,0.551756143570,0.551891891490,0.000135747920,0.552154385962,-0.000262494472
levircc,stage2_joint,object,0.510041773319,0.509992277631,-0.000049495689,0.510041768148,-0.000049490518
levircc,stage2_joint,attribute,0.436265826225,0.436330839957,0.000065013732,0.436373094129,-0.000042254171
levircc,stage2_joint,event,0.559884428978,0.559739284165,-0.000145144813,0.559751054347,-0.000011770183
secondcc,stage1_object,object,0.480720371008,0.480848090024,0.000127719016,0.480720363142,0.000127726881
secondcc,stage1_attribute,attribute,0.488271772861,0.488286427167,0.000014654305,0.488401793355,-0.000115366188
secondcc,stage1_event,event,0.655701875687,0.656608348203,0.000906472516,0.656608348203,0.000000000000
secondcc,stage2_joint,object,0.485372424126,0.485172235236,-0.000200188890,0.485372418260,-0.000200183024
secondcc,stage2_joint,attribute,0.500506877899,0.500390386448,-0.000116491451,0.500390386448,0.000000000000
secondcc,stage2_joint,event,0.655523419380,0.655446591517,-0.000076827863,0.655446591517,0.000000000000
whu-cdc,stage1_object,object,0.564670681953,0.564670666445,-0.000000015509,0.564670666445,0.000000000000
whu-cdc,stage1_attribute,attribute,0.576959550381,0.576959527948,-0.000000022433,0.575640846629,0.001318681319
whu-cdc,stage1_event,event,0.571675777435,0.572252380406,0.000576602971,0.572252380406,0.000000000000
whu-cdc,stage2_joint,object,0.564591646194,0.564912773534,0.000321127340,0.564591643155,0.000321130379
whu-cdc,stage2_joint,attribute,0.553889036179,0.553889069850,0.000000033672,0.553889069850,0.000000000000
whu-cdc,stage2_joint,event,0.585087180138,0.584236784956,-0.000850395182,0.584737030292,-0.000500245336
\end{filecontents*}

\begin{filecontents*}{tables/all_merged/models/best_models.csv}
stage,backbone,selection_score,run_name,frozen_backbone,test_macro_f1_object,test_macro_f1_attribute,test_macro_f1_event,best_epoch,val_score_at_best
S1 object,convnextv2_base.fcmae_ft_in22k_in1k,0.526417900328,convnextv2_base.fcmae_ft_in22k_in1k_b16_img224_derived_none_lr2e-5_warmup5_seed42,False,0.526417900328,,,21,0.500849962234
S1 attribute,remoteclip:ViT-B-32,0.503725702393,remoteclip_vit_b_32_supervised_b16_img224_derived_none_lr2e-5_warmup5_seed42,False,,0.503725702393,,26,0.478231817484
S1 event,swinv2_tiny_window16_256.ms_in1k,0.658583202157,swinv2_tiny_window16_256.ms_in1k_b16_img256_derived_none_lr2e-5_warmup5_seed42,False,,,0.658583202157,23,0.651408433914
S2 joint,convnextv2_base.fcmae_ft_in22k_in1k,0.551980278991,convnextv2_base.fcmae_ft_in22k_in1k_b16_img224_derived_none_lr2e-5_warmup5_seed42,False,0.502573802125,0.497875909031,0.655491125817,20,0.524656146765
\end{filecontents*}

\begin{filecontents*}{tables/all_merged/per_dataset/summary.csv}
task,dataset,model,samples,micro_precision,micro_recall,micro_f1,macro_precision,macro_recall,macro_f1,ref_model,ref_micro_f1,ref_macro_f1,delta_micro_f1,delta_macro_f1
S1 object,all,ConvNeXtV2-Base,3900,0.779564446695,0.782735825070,0.781146917026,0.562690643448,0.513217174258,0.526417900328,,,,,
S1 object,levircc,ConvNeXtV2-Base,1929,0.813301911495,0.796002050231,0.804558994949,0.519928318781,0.475110591591,0.474763187683,RemoteCLIP ViT-B/32,0.794748124330,0.505510872294,0.009810870619,-0.030747684611
S1 object,secondcc,ConvNeXtV2-Base,1227,0.717405475880,0.748639455782,0.732689747004,0.538385531926,0.491530407145,0.504438694296,RemoteCLIP ViT-B/32,0.705139449219,0.480720363142,0.027550297785,0.023718331154
S1 object,whucdc,ConvNeXtV2-Base,744,0.840751730959,0.830078125000,0.835380835381,0.636606344812,0.545369189803,0.572673108399,SwinV2-Small,0.829891838741,0.564670666445,0.005488996639,0.008002441954
S1 attribute,all,RemoteCLIP ViT-B/32,3795,0.687030941409,0.806865625483,0.742141942825,0.459509550977,0.561862324024,0.503725702393,,,,,
S1 attribute,levircc,RemoteCLIP ViT-B/32,1871,0.750402576490,0.838431090320,0.791978246091,0.425618554505,0.471493601642,0.444660521668,SwinV2-Tiny,0.793858100953,0.454497222764,-0.001879854862,-0.009836701097
S1 attribute,secondcc,RemoteCLIP ViT-B/32,1223,0.597710776103,0.749649859944,0.665113389251,0.450202344534,0.570342391571,0.501601286107,ConvNeXt-Base,0.652771045403,0.488401793355,0.012342343848,0.013199492751
S1 attribute,whucdc,RemoteCLIP ViT-B/32,701,0.822687224670,0.897836538462,0.858620689655,0.543460824760,0.602834669760,0.569988012636,ViT-Base,0.848449385606,0.575640846629,0.010171304050,-0.005652833993
S1 event,all,SwinV2-Tiny,3900,0.709853810959,0.832482659338,0.766293217685,0.604948593731,0.728398130378,0.658666735112,,,,,
S1 event,levircc,SwinV2-Tiny,1929,0.782180782181,0.857954545455,0.818317301179,0.556920653926,0.594056623207,0.569491959986,DINOv3 ViT-Base,0.813937085626,0.552154385962,0.004380215553,0.017337574024
S1 event,secondcc,SwinV2-Tiny,1227,0.618866970157,0.801244269810,0.698344748858,0.590251352614,0.760076559753,0.661710148186,ConvNeXt-Small,0.694832916237,0.656608348203,0.003511832621,0.005101799983
S1 event,whucdc,SwinV2-Tiny,744,0.780104712042,0.837863167760,0.807953004971,0.559333205316,0.583469989954,0.569108758472,ViT-Base,0.807603152527,0.572252380406,0.000349852444,-0.003143621934
S2 object,all,ConvNeXtV2-Base,3900,0.734426981760,0.813882532418,0.772116022433,0.525216376160,0.510252271457,0.502663485133,,,,,
S2 object,levircc,ConvNeXtV2-Base,1929,0.761580061133,0.830087134803,0.794359288780,0.498707760033,0.505717348151,0.480656216657,DINOv3 ViT-Base,0.811586837759,0.510041768148,-0.017227548979,-0.029385551491
S2 object,secondcc,ConvNeXtV2-Base,1227,0.682652457075,0.784353741497,0.729977841089,0.496214708483,0.491584093899,0.481311481668,ConvNeXtV2-Base,0.728841686027,0.485372418260,0.001136155062,-0.004060936592
S2 object,whucdc,ConvNeXtV2-Base,744,0.789134438306,0.836914062500,0.812322274882,0.544935922236,0.581097895348,0.557349054290,RemoteCLIP ViT-B/32,0.832549388523,0.564591643155,-0.020227113642,-0.007242588865
S2 attribute,all,ConvNeXtV2-Base,3795,0.677170418006,0.814133292098,0.739362449094,0.444516142881,0.574261962987,0.497942849303,,,,,
S2 attribute,levircc,ConvNeXtV2-Base,1871,0.759423139954,0.833753148615,0.794854202401,0.445518896854,0.435611223675,0.417026809290,DINOv3 ViT-Base,0.797903930131,0.436373094129,-0.003049727730,-0.019346284838
S2 attribute,secondcc,ConvNeXtV2-Base,1223,0.579805416776,0.772058823529,0.662261600841,0.441264311349,0.599863218098,0.502941626022,ConvNeXtV2-Base,0.666130070831,0.500390386448,-0.003868469990,0.002551239574
S2 attribute,whucdc,ConvNeXtV2-Base,701,0.806731813246,0.893028846154,0.847689674843,0.546446211524,0.638024145393,0.586736245458,RemoteCLIP ViT-B/32,0.850000000000,0.553889069850,-0.002310325157,0.032847175607
S2 event,all,ConvNeXtV2-Base,3900,0.708994122214,0.836670592854,0.767559130748,0.599416477794,0.728861618000,0.655619094694,,,,,
S2 event,levircc,ConvNeXtV2-Base,1929,0.794673768309,0.847727272727,0.820343642612,0.545332129552,0.565301934715,0.551522453329,DINOv3 ViT-Base,0.819390581717,0.559751054347,0.000953060894,-0.008228601018
S2 event,secondcc,ConvNeXtV2-Base,1227,0.613987730061,0.819253438114,0.701921728153,0.587673653994,0.770169093485,0.662137252909,ConvNeXtV2-Base,0.690404345202,0.655446591517,0.011517382950,0.006690661392
S2 event,whucdc,ConvNeXtV2-Base,744,0.764111204718,0.850046860356,0.804791481810,0.595056232734,0.617980736195,0.586245824300,RemoteCLIP ViT-B/32,0.799644602399,0.584737030292,0.005146879411,0.001508794009
\end{filecontents*}

\bstctlcite{IEEEexample:BSTcontrol}
\title{\added{From Change Captions to Semantic Tags: Multi-Task Change Understanding in Remote Sensing}}
\author{Asim Kaymak, Enes Ozelbas, and Ali Can Karaca,~\IEEEmembership{Senior Member,~IEEE}%
\thanks{This work has been submitted to the \mbox{IEEE} for possible
publication. Copyright may be transferred without notice, after which
this version may no longer be accessible.Asim Kaymak, Enes Ozelbas, and Ali Can Karaca are with the Department of Computer Engineering, Yildiz Technical University, 34220 Istanbul, T\"urkiye. They are also associated with the Multimodal Systems for Artificial Intelligence and Computation (MOSAIC) Research Group, Yildiz Technical University (e-mail: asim.kaymak@std.yildiz.edu.tr; enes.ozelbas@yildiz.edu.tr; ackaraca@yildiz.edu.tr). (Corresponding author: Asim Kaymak.)}}
\markboth{}%
{Kaymak \MakeLowercase{\textit{et al.}}: From Change Captions to Semantic Tags}
\maketitle

\begin{abstract}
Remote sensing change captions describe temporal differences in natural language, but variations in terminology make their semantic content difficult to compare across datasets. We develop a language-model-assisted caption-to-tag procedure that extracts evidence from reference captions and applies two taxonomy mappings to produce multi-label targets for objects, attributes, and events, with masks for unavailable attributes. The resulting LEVIR-C2T, SECOND-C2T, and WHU-C2T datasets are combined into a unified dataset (LSW-C2T) while preserving their original data splits. Across 15 pretrained visual backbones, we compare independent classifiers with a shared multi-task model that predicts tags directly from image pairs without captions at inference. Task sharing yielded average Macro-F1 gains of 0.56--0.83 percentage points on the individual datasets but no average gain on LSW-C2T. Cross-dataset transfer incurred substantial losses, and unified training improved 9 of 18 task--dataset comparisons. The findings are subject to limitations arising from automatically derived targets, test-based model selection, and single-seed evaluation. The derived datasets provide a common basis for evaluating semantic change tagging, and the unified dataset extends label coverage across the included sources. The dataset and source code will be made publicly available upon journal publication at \url{https://github.com/ChangeCapsInRS/LSW-C2T}.
\end{abstract}

\begin{IEEEkeywords}
Change captioning, multi-label classification, multi-task learning, remote sensing, semantic change tagging.
\end{IEEEkeywords}

\section{Introduction}

Bitemporal remote sensing imagery supports the study of how land cover and built environments evolve. Binary change detection identifies changed regions but does not describe the nature of the transition. Semantic change detection extends this representation by assigning land-cover categories to the earlier and later observations, making transitions such as vegetation-to-building distinguishable in the resulting maps~\cite{SECOND2,ding2024joint}. Producing such spatial labels requires an annotation process that resolves both the changed regions and their semantic identities. Remote sensing image change captioning (RSICC) offers a different form of interpretation: a natural-language description of the changes visible between two acquisitions~\cite{DUBAI-CC,RSICCformer-LEVIR-CC}. Captions can express affected objects, their properties, and change events without requiring a pixelwise label for every described concept. Their linguistic flexibility, however, also makes it difficult to compare the semantic content expressed across independently developed datasets.

RSICC methods have explored dual-branch temporal representations~\cite{RSICCformer-LEVIR-CC}, attentive change encoding~\cite{CHG2CAP}, symmetric difference learning~\cite{symmetric}, state-space modeling~\cite{RSCaMa}, and language-model-guided decoding~\cite{PromptCC2023,semanticcc}. Captioning benchmarks span different acquisition and annotation settings~\cite{MosaicSen2CC2025,MosaicSen12CC2026}. LEVIR-CC provides a widely used high-resolution optical benchmark~\cite{RSICCformer-LEVIR-CC}, Dubai-CC extends the set of captioned scenes~\cite{DUBAI-CC}, and SECOND-CC introduces diverse conditions together with semantic information~\cite{Karaca_2025}. WHU-CDC couples change descriptions with change-detection annotations~\cite{multitask}.

Cross-domain transfer in RSICC remains challenging, motivating multi-source domain adaptation~\cite{OzgeKaraca2026}. Ground sampling distance, sensing modality, registration quality, scene composition, and the prevalence of no-change pairs can alter the visual evidence available to a classifier~\cite{Karaca_2025,MosaicSen12CC2026}. Caption authors may also describe similar changes using different objects, attribute terms, or event expressions. Such differences matter even when datasets share the same label names, as identical labels do not guarantee identical visual or textual distributions. Consequently, within-dataset scores alone do not establish whether the semantics learned from one caption collection transfer to another.

This variability raises a natural question: \emph{can the semantics expressed in reference captions be converted into standardized labels and predicted consistently from image pairs across datasets?} Structured intermediate representations offer one way to probe this question. Zhou \emph{et al.}~\cite{WeCap2026} used weakly paired tags representing changed objects and associated actions as an intermediate signal for change-caption generation. While this demonstrates tag-level perception inside a generation framework, it does not quantify, under an independent evaluation protocol, how well object, attribute, and event classifiers transfer across captioning datasets. Here, the direction of the study is from existing reference captions to explicit supervision for visual prediction. A language-model-assisted procedure extracts caption evidence, proposes and revises dataset-specific taxonomies, and applies the resulting label mappings deterministically. Objects describe affected entities, attributes describe stated or policy-derived properties, and events indicate the types of change. The distinction allows each family to be evaluated separately, while acknowledging that the derived targets are not independently verified visual ground truth.

\begin{figure*}[!t]\centering
\includegraphics[width=1.0\textwidth]{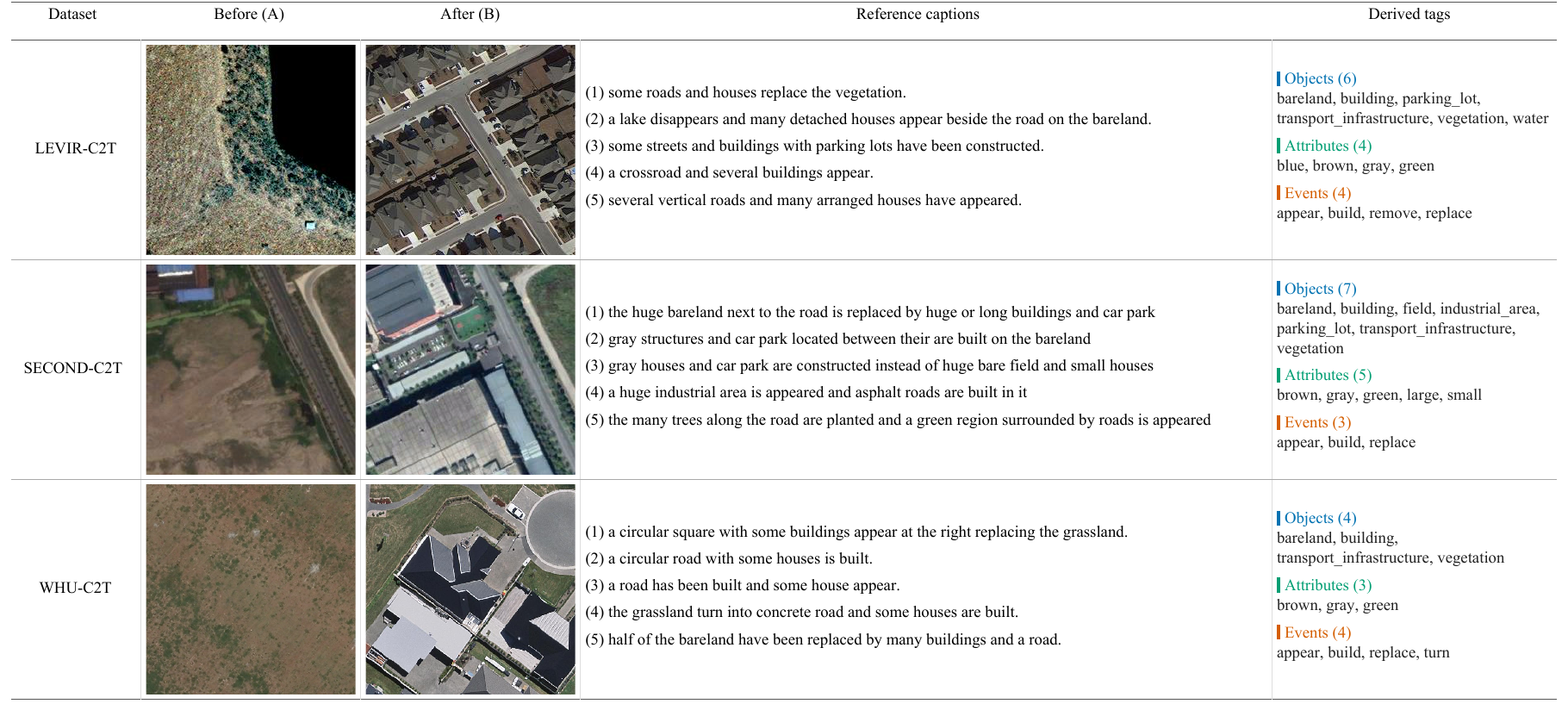}
\caption{Caption-derived annotation examples from \LevirDataset{}, \SecondDataset{}, and \WhuDataset{}. The earlier (A) and later (B) images, five reference captions, and derived object, attribute, and event labels are shown for each pair.}
\label{fig:caption-to-tag-example}
\end{figure*}

The resulting LEVIR-C2T, SECOND-C2T, and WHU-C2T datasets support image-pair-level multi-label tagging without using captions as network inputs (see Fig.~\ref{fig:caption-to-tag-example}). Their split-preserving union, LSW-C2T, additionally permits training on all three sources. The study compares independent models for each label family with a model sharing a visual encoder and temporal-fusion module across families. It then examines backbone selection, global and spatial fusion, transfer without target training, and unified-dataset training under the same caption-derived label construction policy. We evaluate cross-dataset prediction explicitly and analyze how performance varies with the dataset, task-sharing configuration, and training source.

The main contributions of this work are as follows:
\begin{itemize}
    \item We present a traceable caption-to-tag procedure that derives standardized multi-label object, attribute, and event targets from RSICC reference captions by mapping heterogeneous caption phrasings to a shared taxonomy, retaining caption evidence, taxonomy mappings, supervision masks, and label-support records. Using this procedure, we construct the LEVIR-C2T, SECOND-C2T, and WHU-C2T datasets, together with their split-preserving union LSW-C2T.
    \item We formulate semantic change tagging as image-pair-level multi-label prediction without using captions as network inputs, and we compare independent and shared-representation (multi-task) models under a matched-backbone protocol across 15 pretrained visual backbones.
    \item We quantify the stability of caption-derived semantic tagging across data sources via cross-dataset transfer and unified-training analyses, explicitly evaluating how performance varies with the dataset, task-sharing configuration, and training source.
\end{itemize}

\section{Related Works}
\label{sec:related_works}
The present study draws on change-captioning research for its annotation sources, semantic change analysis for its target representation, and multi-task visual learning for its prediction models. These strands address related questions but differ in what is supplied as supervision and what the model is expected to output.

\subsection{Remote Sensing Change Captioning}
Early RSICC systems established the use of paired visual representations and sequence decoders to describe changes as sentences. The dual-branch Transformer framework associated with LEVIR-CC~\cite{RSICCformer-LEVIR-CC} models bitemporal features for caption generation, while the Dubai-CC study~\cite{DUBAI-CC} presented another benchmark and an image-to-text formulation of multitemporal interpretation. Chg2Cap~\cite{CHG2CAP} introduced attentive encoding for representations of changed content. Subsequent approaches refined the temporal visual representation through intertemporal interaction and symmetric difference learning~\cite{symmetric}, multiscale feature fusion~\cite{Scalewise}, state-space components~\cite{RSCaMa}, and RemoteCLIP-guided semantic change masking~\cite{ReMaskCC2026}. These developments focus on how visual differences are conveyed to a caption decoder, with sentence-level caption quality as the primary outcome.

The available corpora also reflect different annotation objectives. SECOND-CC was designed to account for challenging visual conditions and includes semantic context alongside natural-language descriptions~\cite{Karaca_2025}. Shi \emph{et al.}~\cite{multitask} introduced LEVIR-CDC and WHU-CDC for joint detection and captioning, whereas MOSAIC-SEN2-CC~\cite{MosaicSen2CC2025} and MOSAIC-SEN12-CC~\cite{MosaicSen12CC2026} investigate captioning with additional spectral or radar information. These datasets are not interchangeable evaluation environments: image properties and the descriptions selected by annotators may both differ. As a result, captioning scores alone do not establish whether caption semantics can be normalized into a shared label space and predicted consistently across sources; the present study evaluates this question using the caption collections of LEVIR-CC, SECOND-CC, and WHU-CDC.

\subsection{Multi-Label Change Classification}
Semantic change detection is typically formulated as dense spatial prediction of land-cover classes at two dates or their corresponding transitions, and it relies on annotated semantic maps~\cite{SECOND2,ding2024joint}. In contrast, we study image-pair-level multi-label semantic change tagging, where each pair receives a set of object, attribute, and event tags without spatial masks or an explicit from--to map. Because multiple tags can co-occur, the target is inherently multi-label rather than a single mutually exclusive change class. Remote sensing multi-label classification has also been explored for scene understanding in benchmarks such as BigEarthNet~\cite{8900532}, but those labels describe image contents rather than changes between acquisitions.

Tag-level representations have also appeared within captioning systems. Weakly paired RSICC~\cite{WeCap2026} uses object and action tags to connect temporal visual perception with language generation. This establishes a related role for structured change cues, while leaving a different evaluation question from the one pursued here. The label inventory used in the present study includes a separate attribute family and is derived from all available reference captions for each image pair. Some attributes follow explicit object--attribute rules when a caption omits the property, and missing attribute evidence is distinguished from a known negative label. Because these targets arise from caption interpretation and normalization, their agreement with visual content cannot be inferred from classification scores alone.

\subsection{Multi-Task Learning and Feature Fusion}
Multi-task learning (MTL) shares representations across related objectives~\cite{Caruana1997}. While loss weighting~\cite{Kendall2018} and task grouping~\cite{Standley2020} can be varied, the present study uses equal task weights and one fixed grouping to isolate the effect of representation sharing. Shared visual systems in remote sensing couple change detection with language outputs~\cite{multitask,Liu_2024}, while X-Change~\cite{XChange2026} jointly predicts captions, change masks, and spectral-index masks from RGB inputs. Semantic-CC~\cite{semanticcc} and PromptCC~\cite{PromptCC2023} further integrate semantic guidance or prompt learning within captioning architectures. These works motivate shared change representations, but they do not evaluate image-pair-level object, attribute, and event tagging as separately scored prediction tasks.

For image-pair tagging, temporal information must be integrated before labels are predicted. Global pooling yields a compact change representation, whereas spatial processing retains feature-map structure for attention and learned fusion. Squeeze-and-excitation~\cite{senet} and the convolutional block attention module~\cite{cbam} provide established mechanisms for recalibrating such representations. The experiments reported here compare complete global- and spatial-fusion configurations, and they contrast three independent classifiers with a model that shares a backbone across semantic heads. Accordingly, task sharing is treated as a system-level comparison and its effects are reported by label family and dataset.

\begin{figure*}[!htbp]\centering
\includegraphics[width=0.8\textwidth]{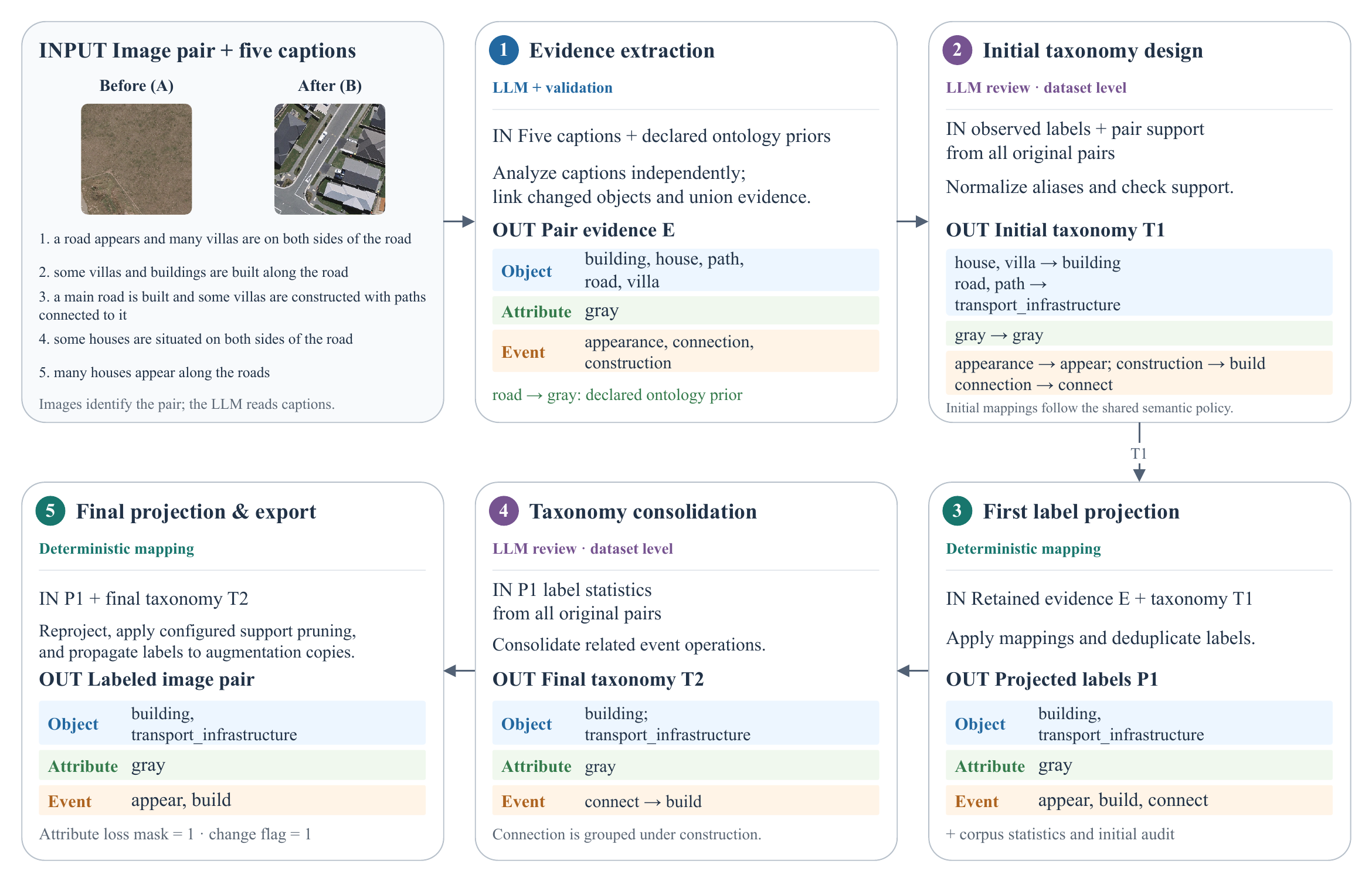}
\caption{Caption-to-tag annotation procedure. The displayed mappings illustrate the annotation policy for one image pair. Caption evidence is mapped through initial and final taxonomies, with label statistics used for the final taxonomy review.}
\label{fig:caption-to-tag-pipeline}
\end{figure*}
\section{Caption-Derived Semantic Change Tags}
\label{sec:semantic-labels}
The reference captions of LEVIR-CC~\cite{RSICCformer-LEVIR-CC}, SECOND-CC~\cite{Karaca_2025}, and WHU-CDC~\cite{multitask} provide the basis for deriving object, attribute, and event tags at the image-pair level. Because caption phrasing differs across datasets, we normalize heterogeneous expressions into a shared taxonomy and export standardized multi-label targets with explicit masks for missing attribute evidence. The resulting tag datasets are denoted \LevirDataset{}, \SecondDataset{}, and \WhuDataset{}, with their split-preserving union denoted \CombinedDataset{}. \DatasetNamingNote{} The same extraction, normalization, and review policy is applied throughout, while each dataset retains its own label vocabulary. Fig.~\ref{fig:caption-to-tag-pipeline} summarizes the procedure from caption evidence through two taxonomy mappings to the final export, and Algorithm~\ref{alg:caption-to-tags} specifies its operations.

\subsection{Caption-to-Tag Annotation Pipeline}
\label{subsec:annotation-pipeline}
For each original image pair, the large language model (LLM) received all available reference captions in a single request, extracted evidence from each caption separately, and then aggregated the evidence at the pair level. Augmented copies were excluded from extraction and class-support calculations to avoid counting the same original pair more than once. Tag-dataset construction proceeds in five phases: (i) caption evidence extraction, (ii) initial taxonomy design, (iii) first deterministic label mapping, (iv) final taxonomy review informed by label statistics, and (v) final mapping and dataset export. The taxonomy mappings are automatically checked against the configured support and coverage rules and then applied deterministically. Fig.~\ref{fig:caption-to-tag-example} relates the original image pairs and captions to their derived tags.

Algorithm~\ref{alg:caption-to-tags} denotes the LLM by $\mathcal M$, pair-level caption evidence by $E$, the initial and revised taxonomies by $T_1$ and $T_2$, and the first mapped labels by $P_1$. The declared ontology priors in Fig.~\ref{fig:caption-to-tag-pipeline} correspond to the configured semantic relations $\Omega$ in the algorithm. The first label projection (step 3) maps $E$ to $P_1$ deterministically, whereas taxonomy consolidation (step 4) denotes the LLM-assisted review that proposes $T_2$. The final projection and export (step 5) then applies $T_2$ to $P_1$ deterministically.

\begin{algorithm*}[!t]
\caption{Caption-to-tag (C2T) pipeline: evidence extraction, taxonomy mapping, and dataset export}
\label{alg:caption-to-tags}
\small
\begin{algorithmic}[1]
\REQUIRE Dataset $\mathcal D$ with image-pair captions; language model $\mathcal M$; configured semantic attribute relations $\Omega$; normalization and support policy $\Pi$.
\ENSURE Final object, attribute, and event labels; vocabularies; attribute-supervision masks; evidence and audit records.
\STATE Identify original pairs $U$; initialize $E\gets\emptyset$.
\STATE \textbf{Phase 1: Caption evidence extraction}
\FOR{each canonical pair $i\in U$}
    \STATE Use $\mathcal M$ to record change status, object/event labels, attributes, and object roles separately for each caption.
    \STATE Apply $\Omega$ to objects involved in change; give explicit conflicting attributes precedence and retain unsupported terms as metadata.
    \STATE Form $E_i$ by the union of evidence from changed captions; require object and event labels whenever change is reported.
    \STATE Assign \texttt{none} to all families if every caption indicates no change; otherwise mark unavailable attributes as \texttt{unknown}.
    \STATE Check and store $E_i$ with its caption sources; add $E_i$ to $E$.
\ENDFOR
\STATE Compute split-level support statistics from original pairs.
\STATE \textbf{Phase 2: Initial taxonomy design}
\STATE Use $\mathcal M$ to propose $T_1$ from observed terms and support statistics under $\Pi$; assign each term a mapping or an attribute deferral.
\STATE \textbf{Phase 3: First label mapping}
\STATE Apply $T_1$ to $E$ deterministically to obtain $P_1$; recompute label statistics and check mapping coverage.
\STATE \textbf{Phase 4: Final taxonomy review}
\STATE Use $\mathcal M$ to review $T_1$ against the mapped label statistics and propose $T_2$; check mappings, attribute deferrals, and support under $\Pi$.
\STATE \textbf{Phase 5: Final mapping and dataset export}
\STATE Apply $T_2$ to $P_1$ deterministically; remove classes supported by at most 5 unique test pairs from every split, retaining pairs and removal records.
\STATE Copy original-pair labels to augmentation entries; preserve source splits and image associations.
\STATE Export \texttt{unknown} attributes as empty targets with loss mask $0$; retain mask $1$ for observed and no-change targets.
\STATE Export final labels, vocabularies, supervision masks, evidence/mappings, support statistics, and the final audit.
\end{algorithmic}
\end{algorithm*}

\subsubsection{Caption Evidence Extraction}
The initial extraction preserves what each caption says about change status, affected objects, attributes, and events before the descriptions are combined. Where a caption omits an attribute, the configured semantic object--attribute relations can supply one for an object involved in the change. An explicitly stated conflicting color takes precedence over such an inferred association. This distinction matters because the resulting attribute labels may reflect the configured relations as well as the caption text.

Because reference captions can describe different aspects of one image pair, their evidence is combined by taking the union of the extracted labels. No-change captions contribute no positive labels, and the original binary change flags are not used to infer semantic classes. Evidence records retain caption provenance and object roles so that individual assignments can be traced during taxonomy review. Malformed language-model responses are rejected without substituting fallback labels.

\subsubsection{Initial Taxonomy Design}
The LLM-proposed initial taxonomy $T_1$ consolidates the terms extracted from captions into a vocabulary that can be applied consistently across image pairs. Term support is calculated over the dataset splits, while configured mappings normalize equivalent expressions and group selected terms into broader classes. Attributes outside the active taxonomy remain as metadata rather than being discarded. Active attributes require support from at least 25 training pairs and, when validation support is available, 5 validation pairs. These rules define the vocabulary used for the first deterministic mapping.
\begin{figure*}[!b]
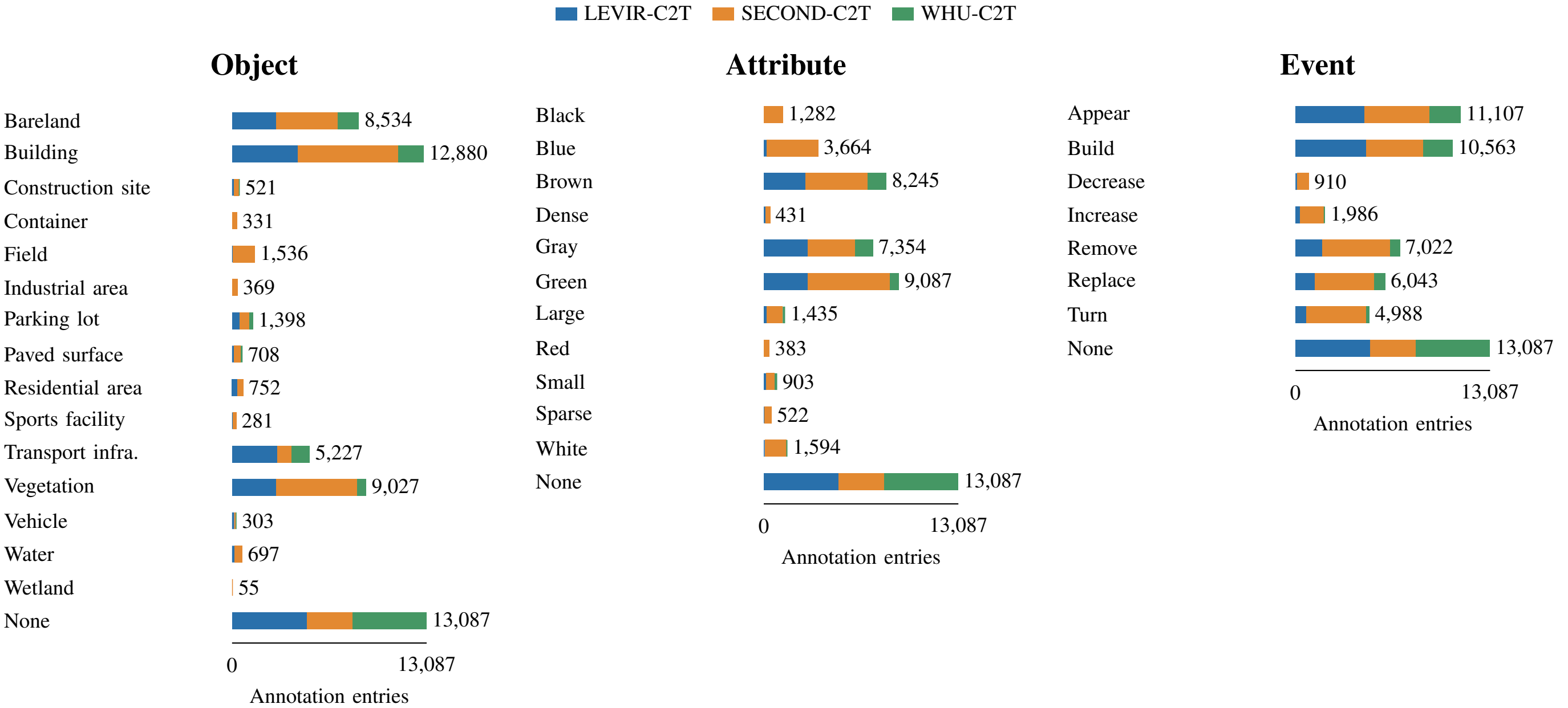
\centering
{\scriptsize\textcolor{paperlevir}{\rule{1em}{.6em}} \LevirDataset{}\quad
\textcolor{papersecond}{\rule{1em}{.6em}} \SecondDataset{}\quad
\textcolor{paperwhu}{\rule{1em}{.6em}} \WhuDataset{}}\\[.6em]
\begin{minipage}[t]{.32\textwidth}\centering\textbf{Object}\\[.4em]\PaperClassFrequencyPlot{object}\end{minipage}\hfill
\begin{minipage}[t]{.32\textwidth}\centering\textbf{Attribute}\\[.4em]\PaperClassFrequencyPlot{attribute}\end{minipage}\hfill
\begin{minipage}[t]{.32\textwidth}\centering\textbf{Event}\\[.4em]\PaperClassFrequencyPlot{event}\end{minipage}
\caption{Class frequencies in the caption-derived object, attribute, and event inventories. Stacks separate the three source datasets; numbers at bar ends give the total count across datasets. Counts include all exported partitions and augmented \SecondDataset{} entries; labels are not mutually exclusive. Each panel uses its own horizontal scale. The no-change indicator \texttt{none} is shown separately and excluded from the class counts reported in the text.}
\label{fig:derived-class-frequencies}
\end{figure*}
\subsubsection{First Deterministic Label Mapping}
Applying $T_1$ to the caption evidence $E$ yields the preliminary labels $P_1$. Their frequencies expose terms not adequately covered by the initial taxonomy and permit a check of label assignments against no-change decisions. The underlying caption evidence remains attached to these intermediate records, allowing the mapping to be inspected without another language-model extraction.

\subsubsection{Final Taxonomy Review}
The first mapping provides the label statistics needed to review $T_1$ before export. The LLM reviews the initial mapping statistics and proposes a revised taxonomy $T_2$ with updated label groupings and deferred attributes. Each projected term is assigned either a final mapping or an explicit attribute deferral. Mapping coverage and attribute support are then checked under the revised taxonomy.

\subsubsection{Final Mapping and Dataset Export}
The final mapping applies $T_2$ deterministically to $P_1$. Classes supported by five or fewer unique test pairs are excluded from all splits, while the image pairs and records of removed classes are retained. Augmented entries receive the labels of their original pairs without further language-model inference. The exported datasets contain the resulting targets, vocabularies, attribute-supervision masks, evidence and mapping records, and support statistics.

\subsection{Object, Attribute, and Event Taxonomy}
\label{subsec:taxonomy}
Object, attribute, and event labels describe different aspects of the change expressed in a caption. Objects identify affected entities or land-cover types, including the source and resulting states, but omit landmarks mentioned only to locate an event. Events instead identify the temporal operation, such as \texttt{build}, \texttt{remove}, or \texttt{replace}, independently of which objects or attributes appear.

Attributes capture color, scale, and density. Where the caption leaves an attribute unstated, inference is limited to the semantic relations specified in the annotation configuration, including road--gray, vegetation--green, bare soil--brown, and water--blue. An explicit conflicting description takes precedence, as noted above. Expressions outside the active attribute dimensions are retained as metadata.

Pairs consistently described as unchanged received \texttt{none} in all three label families. For changed pairs, \texttt{unknown} was assigned to the attribute family only when no active attribute remained after caption aggregation, taxonomy mapping, and class filtering. Such cases were exported with an empty attribute target and a zero attribute-loss mask, avoiding supervision on an unavailable attribute. Observed attributes and known no-change targets received a mask of one.

The dataset-specific contributions to the derived vocabularies can be seen in Fig.~\ref{fig:derived-class-frequencies}. Because the \SecondDataset{} frequencies include augmented entries, the figure describes the exported label inventory rather than the number of unique original pairs supporting each class.

\subsection{Dataset Statistics and Annotation Checks}
\label{subsec:annotation-statistics}
The retained vocabularies contained 12 object, 9 attribute, and 7 event classes for \LevirDataset{}, 15 object, 11 attribute, and 7 event classes for \SecondDataset{}, and 8 object, 6 attribute, and 6 event classes for \WhuDataset{}. These counts exclude the reserved values \texttt{none} and \texttt{unknown}. The reported counts use the final exported label vocabularies.

Automated checks covered language-model response format, term-to-class mapping, and the consistency between no-change decisions and the absence of positive labels. The final audit found two \WhuDataset{} pairs whose object labels were all removed by class filtering although event labels remained. Both pairs were retained and the inconsistencies were recorded in the export. The labels were not independently checked against the images, and the retained vocabularies also depend partly on test annotations because final class filtering uses test-split support.

\section{Methodology}
\label{sec:methodology}
\begin{figure*}[!t]\centering
\subfloat[Stage 1: single-task learning.\label{fig:stage1-architecture}]{%
\includegraphics[trim=0bp 45bp 0bp 0bp,clip,width=0.95\textwidth]{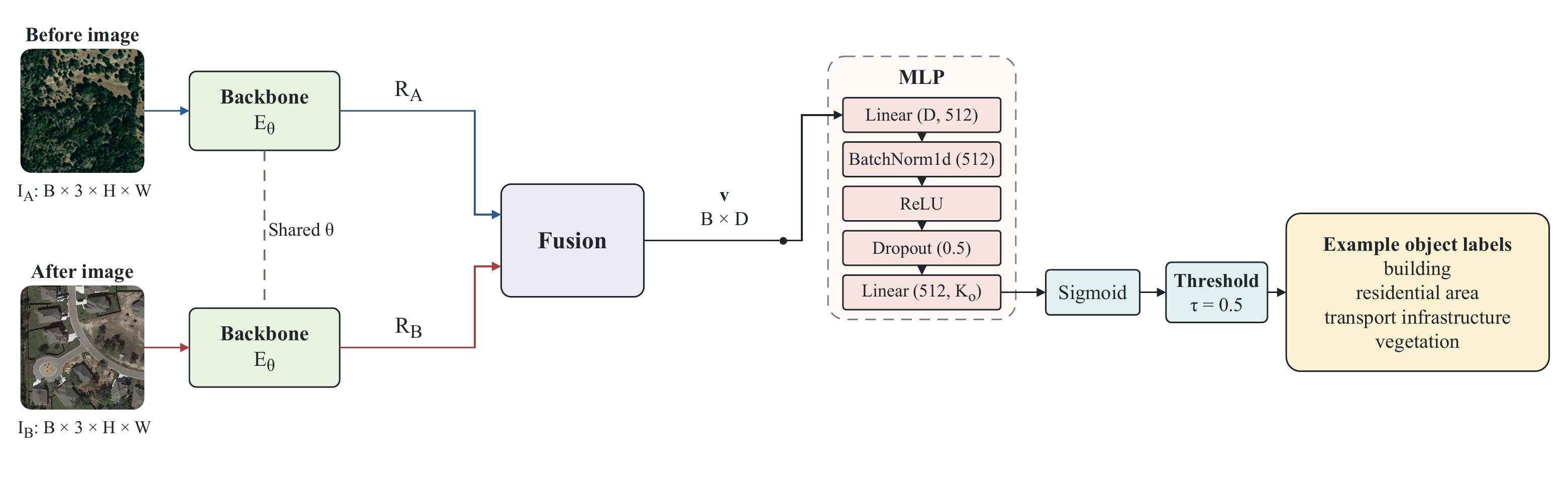}}\\[1em]
\subfloat[Stage 2: multi-task learning.\label{fig:stage2-architecture}]{%
\includegraphics[width=0.95\textwidth]{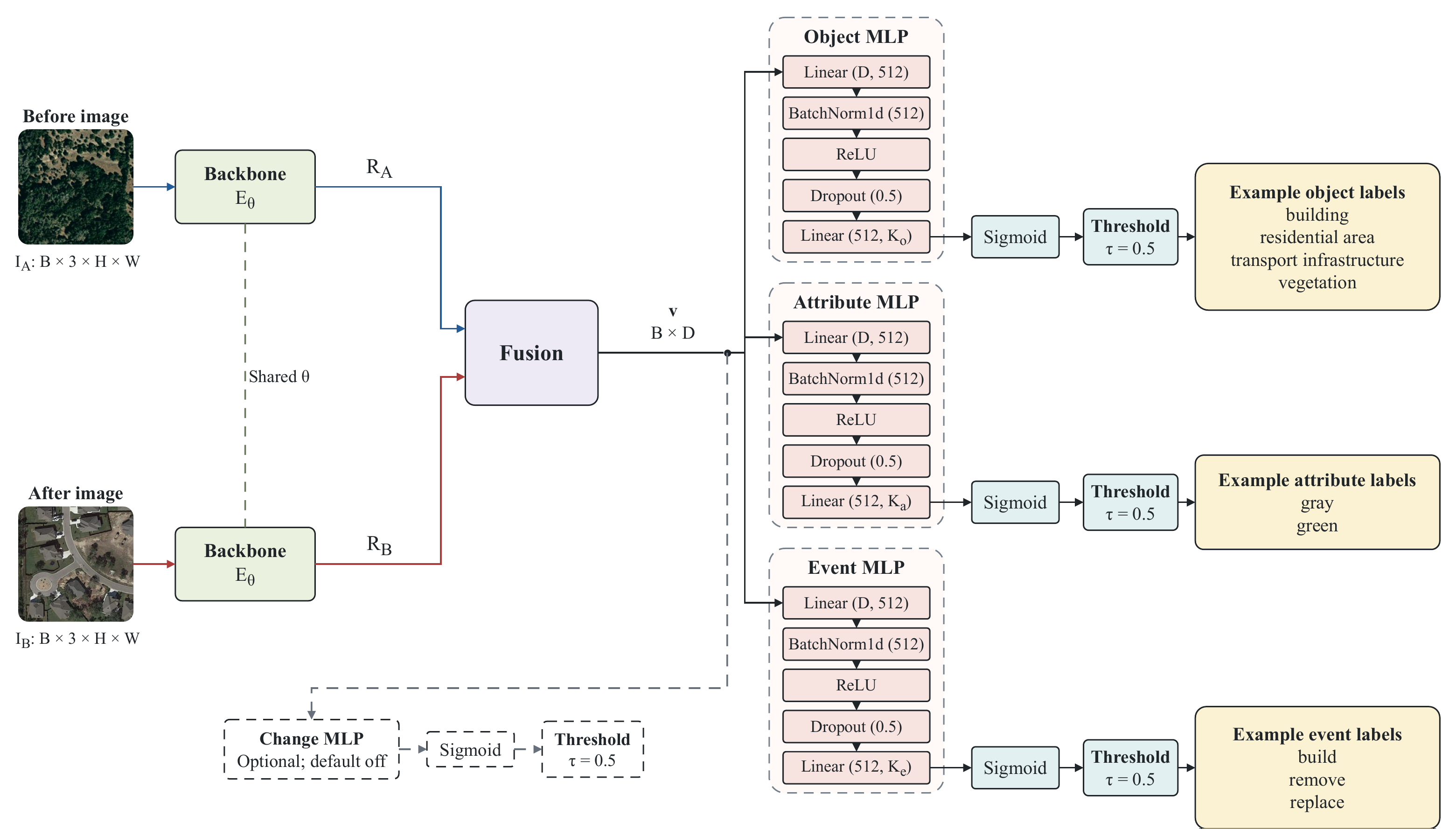}}
\caption{Single-task and multi-task architectures. (a) A separate backbone, fusion module, and classifier are trained for each label family in Stage 1. (b) The backbone and fusion module are shared by three classifiers in Stage 2. Encoder weights are shared between the two dates within every model. The dashed binary change branch was disabled in the reported experiments. The fusion block can be instantiated by either module in Fig.~\ref{fig:fusion-submodules}.}
\label{fig:stage-architectures}
\end{figure*}

The derived targets turn an image pair into three related multi-label prediction tasks, corresponding to the object, attribute, and event label families (referred to as tasks). A shared-weight visual encoder first represents the two acquisition dates, and temporal fusion combines their features for semantic change tagging. We compare two alternative learning settings (not sequential training stages): Stage 1 trains an independent model for each label family, whereas Stage 2 shares the representation across the three families and retains separate classification heads. The architectures are shown in Fig.~\ref{fig:stage-architectures}.

\subsection{Problem Formulation}
\label{subsec:problem-definition}
Let $\mathcal D=\{(I_i^A,I_i^B,\mathbf y_i^{(\mathrm{o})},\mathbf y_i^{(\mathrm{a})},\mathbf y_i^{(\mathrm{e})})\}_{i=1}^{N}$ denote earlier and later RGB image pairs with the caption-derived semantic tags defined in Section~\ref{sec:semantic-labels}. For each label family $f\in\mathcal F=\{\mathrm{o},\mathrm{a},\mathrm{e}\}$, the binary vector $\mathbf y_i^{(f)}\in\{0,1\}^{K_f}$ indicates which of its classes occur in the pair, allowing multiple tags from the same family. Predictions are made at the image-pair level, so the model does not require pixel-level change masks.

The visual model receives only the two images during training and inference; captions are used only to construct the supervisory targets. Attribute supervision is masked when an attribute is unavailable ($m_i^{(\mathrm{a})}=0$) and retained for observed attributes and known no-change examples ($m_i^{(\mathrm{a})}=1$). Object and event targets always contribute to their respective losses, with $m_i^{(\mathrm{o})}=m_i^{(\mathrm{e})}=1$. The reserved value \texttt{unknown} is not predicted by the network. Section~\ref{subsec:label-decisions} specifies how probabilities are converted to binary tags.

\subsection{Image Encoding and Temporal Fusion}
\label{subsec:temporal-fusion}
\subsubsection{Shared Image Encoding}
A single encoder $E_\theta$ processes both acquisition dates, and its global readout $\mathcal R$ yields one descriptor per image:
\begin{equation}
\mathbf v^t=\mathcal R\!\left(E_\theta(I^t)\right)\in\mathbb R^{C_f},
\qquad t\in\{A,B\}.
\label{eq:paired-encoding}
\end{equation}
The descriptor dimension $C_f$ follows the fusion diagrams. The architectural diagrams use $D$ for the input width of the classifier, with $D=3C_f$ for global fusion and $D=C_f$ for spatial fusion; this scalar is distinct from the dataset $\mathcal D$.

\subsubsection{Global Fusion}
Global fusion represents each image pair through the two date descriptors and the magnitude of their difference:
\begin{equation}
\mathbf z=[\mathbf v^A;\mathbf v^B;|\mathbf v^A-\mathbf v^B|]
\in\mathbb R^{3C_f}.
\label{eq:global-concat}
\end{equation}
The absolute-difference term summarizes feature-change magnitude, and the ordered descriptors retain information about both temporal states. To reweight this combined representation, the model uses a channel gate based on the squeeze-and-excitation mechanism~\cite{senet}:
\begin{equation}
\mathbf g=\sigma\!\left(W_2\,\operatorname{ReLU}(W_1\mathbf z)\right),
\qquad \mathbf h_{\mathrm g}=\mathbf g\odot\mathbf z.
\label{eq:channel-fusion}
\end{equation}
Here, $\sigma$ is the sigmoid activation and $\odot$ denotes elementwise multiplication. The gate consists of two bias-free linear layers with a hidden width of $\max(\lfloor3C_f/16\rfloor,32)$, producing a fused descriptor of width $3C_f$.

\subsubsection{Spatial Fusion}
\begin{figure*}[!t]\centering
\subfloat[Global fusion.]{%
\includegraphics[trim=0bp 45bp 0bp 0bp,clip,width=\textwidth]{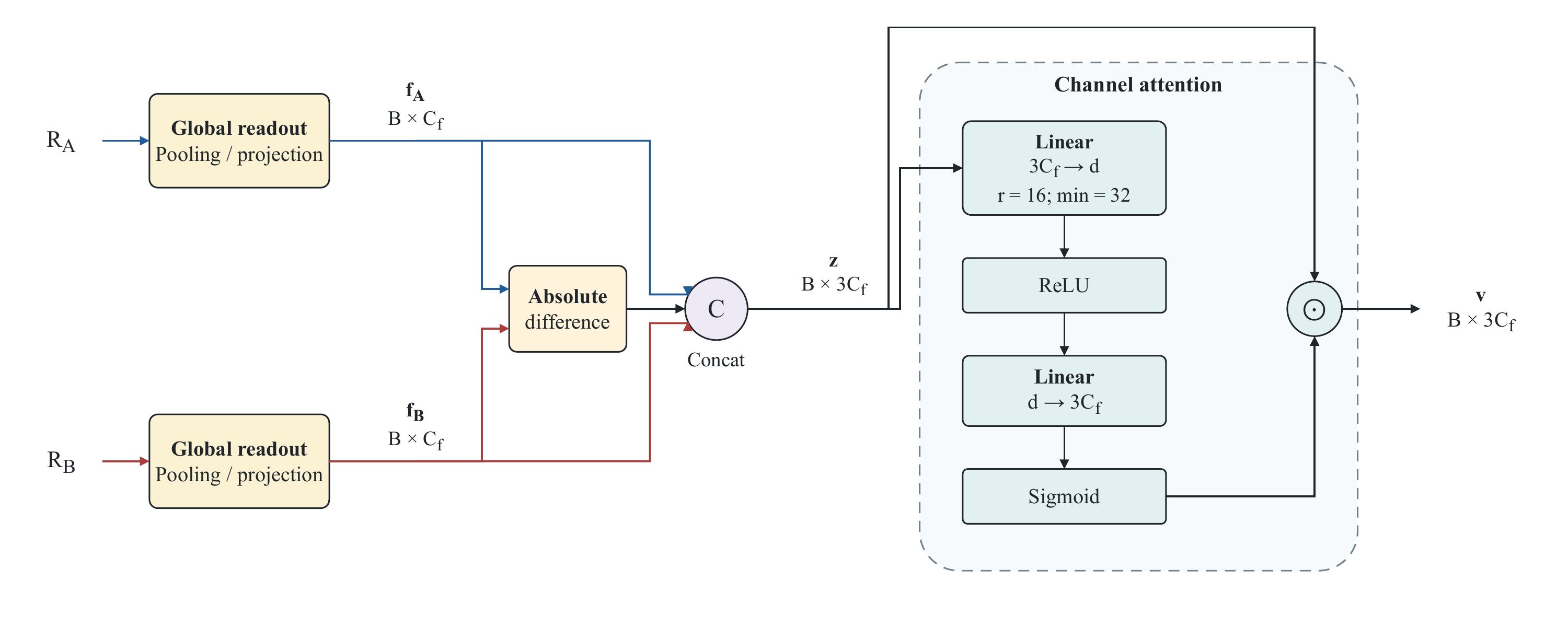}}\\[1em]
\subfloat[Spatial fusion.]{%
\includegraphics[trim=0bp 60bp 0bp 0bp,clip,width=\textwidth]{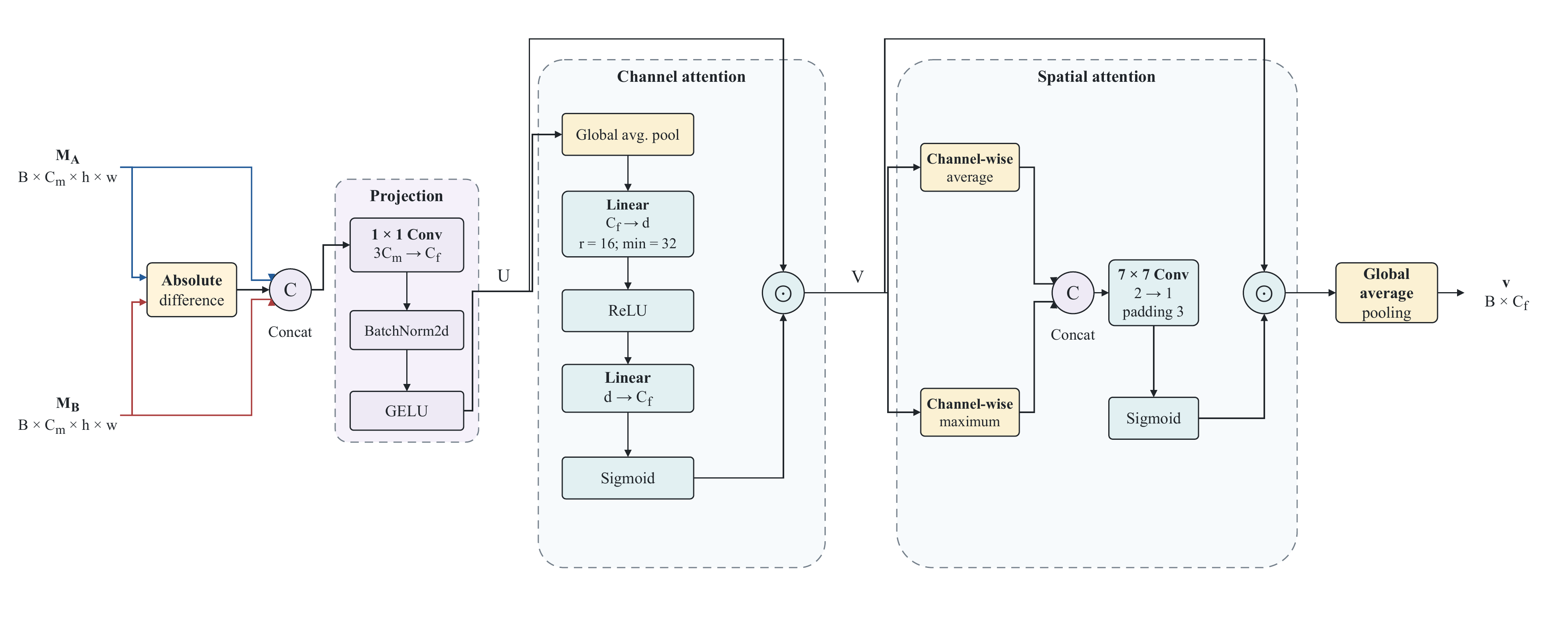}}
\caption{Temporal fusion modules. (a) Global descriptors from the two dates and their absolute difference are concatenated and reweighted by channel attention. (b) Spatial maps are combined before pooling, projected by a $1\times1$ convolution, and processed by channel and spatial attention. The classifier input has width $3C_f$ for global fusion and $C_f$ for spatial fusion.}
\label{fig:fusion-submodules}
\end{figure*}

Spatial fusion instead combines the temporal information while the feature maps retain their spatial organization. Let $F^A,F^B\in\mathbb R^{C_m\times H'\times W'}$ denote the two maps, labeled $M_A$ and $M_B$ in Fig.~\ref{fig:fusion-submodules}. For transformer backbones, patch tokens are reshaped into a grid after removing prefix tokens. The fusion operation is defined as
\begin{equation}
\begin{aligned}
M&=\operatorname{GELU}\!\left(\operatorname{BN}\!\left(
\operatorname{Conv}_{1\times1}([F^A;F^B;|F^A-F^B|])\right)\right),\\
\mathbf h_{\mathrm s}&=\operatorname{GAP}\!\left(\mathcal A_{\mathrm s}
\left(\mathcal A_{\mathrm c}(M)\right)\right).
\end{aligned}
\label{eq:spatial-fusion}
\end{equation}
The $1\times1$ projection maps the concatenated $3C_m$ channels to $C_f$ channels. Channel attention $\mathcal A_{\mathrm c}$ uses the spatial mean of $M$ and the same excitation structure, with a reduction factor of 16 and minimum hidden width of 32. Spatial attention $\mathcal A_{\mathrm s}$ uses channelwise average and maximum maps followed by a $7\times7$ convolution and sigmoid activation, following the spatial branch of CBAM~\cite{cbam}. Global averaging of the attended map yields $\mathbf h_{\mathrm s}\in\mathbb R^{C_f}$.

The distinction between the fusion modules is illustrated in Fig.~\ref{fig:fusion-submodules}. Global fusion combines pooled descriptors, whereas spatial fusion retains the feature grid through the attention operations. Spatial fusion additionally introduces a learned projection and reduces the classifier input width from $3C_f$ to $C_f$. The experiments therefore compare complete fusion architectures, not the effect of spatial pooling alone.

\subsection{Single-Task and Multi-Task Prediction}
\label{subsec:learning-settings}
\subsubsection{Stage 1: Independent Task Models}
In Stage 1, each label family has its own encoder, fusion module, and classification head, yielding three independently trained models for a backbone. Each head contains a linear layer with 512 hidden units, batch normalization, ReLU activation, dropout, and a final linear layer. For the fused descriptor $\mathbf h$, class predictions are obtained as
\begin{equation}
\boldsymbol\ell^{(f)}=H_f(\mathbf h),
\qquad \mathbf p^{(f)}=\sigma(\boldsymbol\ell^{(f)}),
\label{eq:task-heads}
\end{equation}
where $H_f$ is the classification head for family $f$. Sigmoid outputs allow several classes from that family to be predicted for the same image pair.

\subsubsection{Stage 2: Shared Multi-Task Model}
Stage 2 uses one encoder and one temporal-fusion module for all three label families, followed by separate heads $H_{\mathrm o}$, $H_{\mathrm a}$, and $H_{\mathrm e}$ with the same architecture as in Stage 1. Training gradients from the three tasks update the shared representation, which is computed only once per date for each pair.

The two stages are independently trained alternatives, not consecutive fine-tuning steps. Each starts from its pretrained visual backbone, and Stage 2 does not reuse Stage 1 checkpoints. The auxiliary binary change branch shown in Fig.~\ref{fig:stage-architectures} was disabled in all reported experiments.

\subsection{Learning Objective and Attribute Supervision}
\label{subsec:learning-objective}
To account for the imbalance of positive and negative labels, each task uses asymmetric loss~\cite{asl}. For predicted probability $p$ and binary target $y$, the clipped negative probability is $q=\min(1,1-p+\mu)$, giving the per-label loss
\begin{equation}
\ell_{\mathrm{ASL}}(p,y)=
-y(1-p)^{\gamma_+}\log p
-(1-y)(1-q)^{\gamma_-}\log q.
\label{eq:asl}
\end{equation}
The positive and negative terms are controlled by separate focusing factors $\gamma_+$ and $\gamma_-$. The margin $\mu$ reduces the contribution of negative examples when the predicted positive probability is already low. Logarithm arguments are clamped to at least $10^{-5}$ for numerical stability, and focusing factors are treated as constants during gradient computation.

For a mini-batch $\mathcal B$, each family loss was normalized over its supervised entries:
\begin{equation}
\mathcal L_f=
\frac{\displaystyle\sum_{i\in\mathcal B}m_i^{(f)}
\sum_{k=1}^{K_f}\ell_{\mathrm{ASL}}(p_{ik}^{(f)},y_{ik}^{(f)})}
{\displaystyle\max\!\left(1,K_f\sum_{i\in\mathcal B}m_i^{(f)}\right)}.
\label{eq:masked-loss}
\end{equation}
This masking prevents missing attributes from contributing either positive or negative loss. A mini-batch containing no supervised attribute targets therefore has zero attribute loss, while known no-change pairs remain supervised through the explicit \texttt{none} class.

Stage 1 minimized the loss of its selected family. For Stage 2, the objective was
\begin{equation}
\mathcal L_{\mathrm{joint}}=
\lambda_{\mathrm o}\mathcal L_{\mathrm o}+
\lambda_{\mathrm a}\mathcal L_{\mathrm a}+
\lambda_{\mathrm e}\mathcal L_{\mathrm e},
\label{eq:joint-loss}
\end{equation}
with equal task weights $\lambda_{\mathrm o}=\lambda_{\mathrm a}=\lambda_{\mathrm e}=1$. Normalizing each family loss before summation avoids giving a family greater weight solely because its vocabulary contains more output classes.

\subsection{Label Decisions}
\label{subsec:label-decisions}
Predicted probabilities are converted to binary tags using a fixed threshold $\tau=0.5$. Each label family is decoded independently, without enforcing cross-family consistency constraints.

\section{Experimental Setup}
\label{sec:experimental-setup}
The evaluation distinguishes models trained on individual datasets, models tested across datasets without target training, and models trained on \CombinedDataset{}. Global fusion is used for the full backbone comparison, transfer evaluation, and separate-versus-combined training analyses. The spatial-fusion experiment is limited to matched backbone subsets, including a subset trained on \CombinedDataset{}, and is interpreted within that scope.

\subsection{Data Partitions and Preprocessing}
\label{subsec:data-protocol}
The derived datasets \LevirDataset{}, \SecondDataset{}, and \WhuDataset{} preserve the training, validation, and test partitions of their source captioning datasets. Each dataset's output vocabulary is fixed after the final class filtering step and is held constant across its partitions. Training images update the model parameters, and validation performance selects the checkpoint epoch within each run.

Input images were resized according to the selected backbone. Training augmentation preserved pairwise spatial correspondence: horizontal flipping was applied to both dates with probability 0.5, and a shared rotation sampled from $[-15^\circ,15^\circ]$ was applied with probability 0.5. Color jitter, by contrast, was sampled independently for each date with probability 0.5, using brightness and contrast amplitudes of 0.2 and hue amplitude of 0.1. Independent photometric perturbations may reduce sensitivity to acquisition-related appearance differences, but they can also create artificial inter-date color differences and alter cues relevant to the color-attribute labels. This augmentation was not separately ablated. Validation and test preprocessing used resizing without random augmentation.

Images were normalized with the ImageNet RGB mean $(0.485,0.456,0.406)$ and standard deviation $(0.229,0.224,0.225)$. The RemoteCLIP visual wrapper converted these normalized inputs to the distribution expected by its pretrained encoder. For a given backbone, both learning settings used the same preprocessing.

\subsection{Backbones and Optimization}
\label{subsec:training-settings}
The evaluation covered fifteen pretrained visual backbones: ResNet-34 and ResNet-50~\cite{resnet,Wightman2021}, EfficientNetV2-S~\cite{efficientnetv2}, EfficientNetV2-B3, ConvNeXt-Small and ConvNeXt-Base~\cite{convnext2022}, ConvNeXtV2-Tiny and ConvNeXtV2-Base~\cite{convnext}, ViT-Small and ViT-Base~\cite{vit}, SwinV2-Tiny and SwinV2-Small~\cite{swinv2}, DINOv3 ViT-Small and ViT-Base~\cite{dinov3}, and the RemoteCLIP ViT-B/32 visual encoder~\cite{remoteclip}. RemoteCLIP contributed only its visual tower, without a text encoder in the tagging network.

Table~\ref{tab:backbone-checkpoints} lists the pretrained weight identifiers and input sizes, including the separately distributed RemoteCLIP ViT-B/32 checkpoint. Images were resized to $224\times224$ pixels for ResNet, ConvNeXt, ConvNeXtV2, ViT, and RemoteCLIP, $256\times256$ for SwinV2 and DINOv3, $300\times300$ for EfficientNetV2-S, and $240\times240$ for EfficientNetV2-B3. Accordingly, the comparison reflects each selected pretrained checkpoint and its recorded input resolution. It does not separately estimate the effects of architecture, pretraining, and image size.

\begin{table*}[!t]\centering\footnotesize
\caption{Pretrained visual checkpoints and input sizes used in the backbone experiments. Identifiers follow timm conventions, except for the RemoteCLIP visual encoder.}\label{tab:backbone-checkpoints}
\setlength{\tabcolsep}{4pt}
\begin{tabular*}{\textwidth}{@{\extracolsep{\fill}}llr@{}}\toprule
Backbone & Pretrained checkpoint identifier & Input size (pixels)\\\midrule
ResNet-50 & \texttt{resnet50.a1\_in1k} & 224$\times$224\\
ResNet-34 & \texttt{resnet34.a1\_in1k} & 224$\times$224\\
RemoteCLIP ViT-B/32 & \makecell[l]{\texttt{chendelong/RemoteCLIP}\\\texttt{RemoteCLIP-ViT-B-32.pt}} & 224$\times$224\\
DINOv3 ViT-Base & \texttt{vit\_base\_patch16\_dinov3.lvd1689m} & 256$\times$256\\
DINOv3 ViT-Small & \texttt{vit\_small\_patch16\_dinov3.lvd1689m} & 256$\times$256\\
SwinV2-Small & \texttt{swinv2\_small\_window16\_256.ms\_in1k} & 256$\times$256\\
SwinV2-Tiny & \texttt{swinv2\_tiny\_window16\_256.ms\_in1k} & 256$\times$256\\
ConvNeXt-Base & \texttt{convnext\_base.fb\_in22k\_ft\_in1k} & 224$\times$224\\
ConvNeXt-Small & \texttt{convnext\_small.fb\_in22k\_ft\_in1k} & 224$\times$224\\
ConvNeXtV2-Base & \texttt{convnextv2\_base.fcmae\_ft\_in22k\_in1k} & 224$\times$224\\
ConvNeXtV2-Tiny & \texttt{convnextv2\_tiny.fcmae\_ft\_in22k\_in1k} & 224$\times$224\\
ViT-Base & \texttt{vit\_base\_patch16\_224.augreg\_in21k\_ft\_in1k} & 224$\times$224\\
ViT-Small & \texttt{vit\_small\_patch16\_224.augreg\_in21k\_ft\_in1k} & 224$\times$224\\
EfficientNetV2-S & \texttt{tf\_efficientnetv2\_s.in21k\_ft\_in1k} & 300$\times$300\\
EfficientNetV2-B3 & \texttt{tf\_efficientnetv2\_b3.in21k\_ft\_in1k} & 240$\times$240\\
\bottomrule\end{tabular*}
\end{table*}

Every run used 40 training epochs, batch size 16, and seed 42. Optimization employed AdamW~\cite{adamw} with weight decay 0.02, a backbone learning rate of $2\times10^{-5}$, and a rate of $10^{-4}$ for the fusion module and classifiers. During a five-epoch linear warmup, each rate increased from 10\% of its initial target value to the full rate, followed by cosine decay over 35 epochs to a minimum of $10^{-6}$. The backbone remained trainable from the first epoch, and early stopping was disabled.

Classification heads used dropout 0.5, and asymmetric loss used $\gamma_+=1$, $\gamma_-=3$, and $\mu=0.05$. Gradients were clipped to norm 5. Training used FP16 mixed precision with gradient scaling, while an exponential moving average of model parameters was maintained with decay 0.9999. The moving-average model provided the validation and final-evaluation predictions. Each backbone and data setting required four runs, comprising three independent Stage 1 tasks and one Stage 2 joint model. Across the three individual datasets and their combined version, the global-fusion experiments comprised 240 runs.

\subsection{Evaluation Protocols}
\label{subsec:evaluation-protocols}
\subsubsection{Separate-Dataset Training}
In the separate-dataset experiments, each model was trained and evaluated using the partitions of one dataset. Within a given backbone, Stage 1 and Stage 2 used the same resolution, augmentation, optimizer settings, and decision threshold. The later class-level comparison selects the best Stage 1 checkpoint for each task and the best Stage 2 joint checkpoint independently, so its backbones need not match.

\subsubsection{Global versus Spatial Fusion}
The spatial-fusion subset was fixed retrospectively using the originally recorded global Stage 2 mean test Macro-F1 rankings in each data setting. For each dataset setting, we selected the three highest-ranked backbones and evaluated all four task configurations (the three Stage 1 tasks and Stage 2) for each selected backbone, yielding 48 spatial-fusion runs. Optimizer settings, input resolutions, seed, supervision masks, and test-class support matched the corresponding global-fusion runs.

\subsubsection{Cross-Dataset Transfer}
Cross-dataset evaluation starts from selected models trained on a single source. For each source, the Stage 1 checkpoint with the highest test Macro-F1 was chosen separately for objects, attributes, and events. The Stage 2 checkpoint was selected by the highest mean test Macro-F1 across its three families. Each checkpoint was then evaluated on the two other datasets without additional training.

Transfer preserved the source model's preprocessing, label vocabulary, and decision threshold, with no target-domain fine-tuning. Outputs were matched to the full target vocabulary by class name. A target class absent from the source vocabulary could never receive a positive prediction and was therefore counted as a false negative when present, whereas source-only classes were ignored. Attribute evaluation used the target dataset's supervision masks.

Each selected source checkpoint was also tested on its own source dataset. Transfer scores were compared with independently selected target-dataset reference models, and these control scores were recomputed using the transfer-evaluation pipeline.

\subsubsection{Training on \CombinedDataset{}}
To evaluate joint training across the included datasets, the training partitions of \LevirDataset{}, \SecondDataset{}, and \WhuDataset{} were concatenated, with validation and test partitions combined in the same manner. Original split membership was preserved for every pair. The resulting \CombinedDataset{} had 21,200 training, 3,266 validation, and 3,900 test entries, with a shared vocabulary formed from the union of retained class names. No dataset-balancing sampling weights were applied. Models trained on \CombinedDataset{} were evaluated on the complete combined test split and, separately, on each source subset using vocabulary alignment and the corresponding attribute-supervision mask.

\subsection{Metrics and Model Selection}
\label{subsec:metrics-selection}
Object, attribute, and event predictions were evaluated separately using Micro-F1 and Macro-F1. With $\mathrm{TP}_k$, $\mathrm{FP}_k$, and $\mathrm{FN}_k$ denoting the counts for class $k$, the metrics are
\begin{equation}
\begin{aligned}
\mathrm{Micro\mbox{-}F1}&=\frac{2\sum_k\mathrm{TP}_k}
{2\sum_k\mathrm{TP}_k+\sum_k\mathrm{FP}_k+\sum_k\mathrm{FN}_k},\\
\mathrm{Macro\mbox{-}F1}&=\frac{1}{K}\sum_{k=1}^{K}
\frac{2\mathrm{TP}_k}{2\mathrm{TP}_k+\mathrm{FP}_k+\mathrm{FN}_k}.
\end{aligned}
\label{eq:f1-metrics}
\end{equation}
Undefined per-class F1 values were set to zero. Evaluation vocabularies included \texttt{none} but excluded \texttt{unknown}, and attribute metrics used only pairs with available attribute supervision. The Stage 2 mean Macro-F1 was the unweighted average of the three family scores.

Validation Macro-F1 selected the checkpoint epoch within each Stage 1 run, while validation mean Macro-F1 served the same role for Stage 2. Backbone-level comparisons additionally report retrospectively selected test-best checkpoints (test Macro-F1 for Stage 1 and test mean Macro-F1 for Stage 2), which can yield optimistic best-model scores. A fixed probability threshold of 0.5 was used throughout.

\subsection{Implementation and Qualitative Analysis}
\label{subsec:implementation-details}
The visual classifiers were implemented in PyTorch with pretrained encoders obtained through timm and the RemoteCLIP wrapper. The reported experiments ran on an NVIDIA GeForce RTX 5070 Ti with 16~GB VRAM, an AMD Ryzen 5 5600 CPU, and 32~GB RAM. Dataset annotation used the Qwen3.8-27B \texttt{UD-IQ3\_XXS} GGUF checkpoint distributed by Unsloth~\cite{Qwen38Model,UnslothQwen38GGUF} through llama.cpp build \texttt{b9436} (commit \texttt{d6588daa8})~\cite{llamacpp}. Decoding was greedy, with temperature 0, top-$k$ 1, seed 42, and thinking disabled. The language model generated annotation evidence and taxonomy proposals but was not used by the trained visual classifier. The project repository is available at \url{https://github.com/ChangeCapsInRS/LSW-C2T}.

Grad-CAM~\cite{gradcam} provided qualitative views of the spatial evidence contributing to selected class logits. Maps were computed from the final per-date backbone features and overlaid on the corresponding images, using one normalization scale across both dates for a given model and target class. Examples were matched by image pair and class across separate and unified training. Because intensities were not calibrated between models, the maps were interpreted as attribution visualizations rather than pixel-level change predictions.

To compare global and spatial fusion, gradients were propagated from the target-class logit through the respective fusion modules, while holding the backbone, training dataset, test pair, target classes, and attribution stage fixed.

\input{tables/model_stage_scores.tex}
\section{Experimental Results and Discussion}
\label{sec:results}
The separate-dataset global-fusion results first establish how backbone choice and task sharing affect semantic change tagging on each dataset. They provide a reference for assessing the spatial-fusion variants, transfer to other datasets, and training on \CombinedDataset{}. Results from selected backbones are interpreted under the retrospective selection protocol defined in Section~\ref{subsec:metrics-selection}.

\subsection{Backbone Comparison}
\label{subsec:backbone-results}

Table~\ref{tab:model-stage-scores} shows that backbone rankings depend on the dataset. The highest Stage 2 mean Macro-F1 reached 50.21\% with DINOv3 ViT-Base on \LevirDataset{}, 54.71\% with ConvNeXtV2-Base on \SecondDataset{}, and 56.77\% with RemoteCLIP ViT-B/32 on \WhuDataset{}. Because vocabularies and class distributions differ across datasets, within-dataset comparisons are more informative than direct comparisons of scores across sources.

Backbone rankings also differed across label families. For \LevirDataset{}, Stage 1 selected RemoteCLIP for objects (50.55\% Macro-F1), SwinV2-Tiny for attributes (45.45\%), and DINOv3 ViT-Base for events (55.22\%). Stage 2 selects a single checkpoint by the average across all three families, so its best mean score need not coincide with the best score for an individual family.

The selected Stage 2 checkpoints generally achieved higher Micro-F1 than Macro-F1, indicating that aggregate label-level performance differs from the mean of per-class scores. On \LevirDataset{}, for example, DINOv3 ViT-Base achieved 81.16\% Micro-F1 and 51.00\% Macro-F1 for objects. This disparity motivates the class-level examination in the next subsection. \PaperSharedOrder

\begin{figure*}[!t]\centering
\includegraphics[width=1\textwidth]{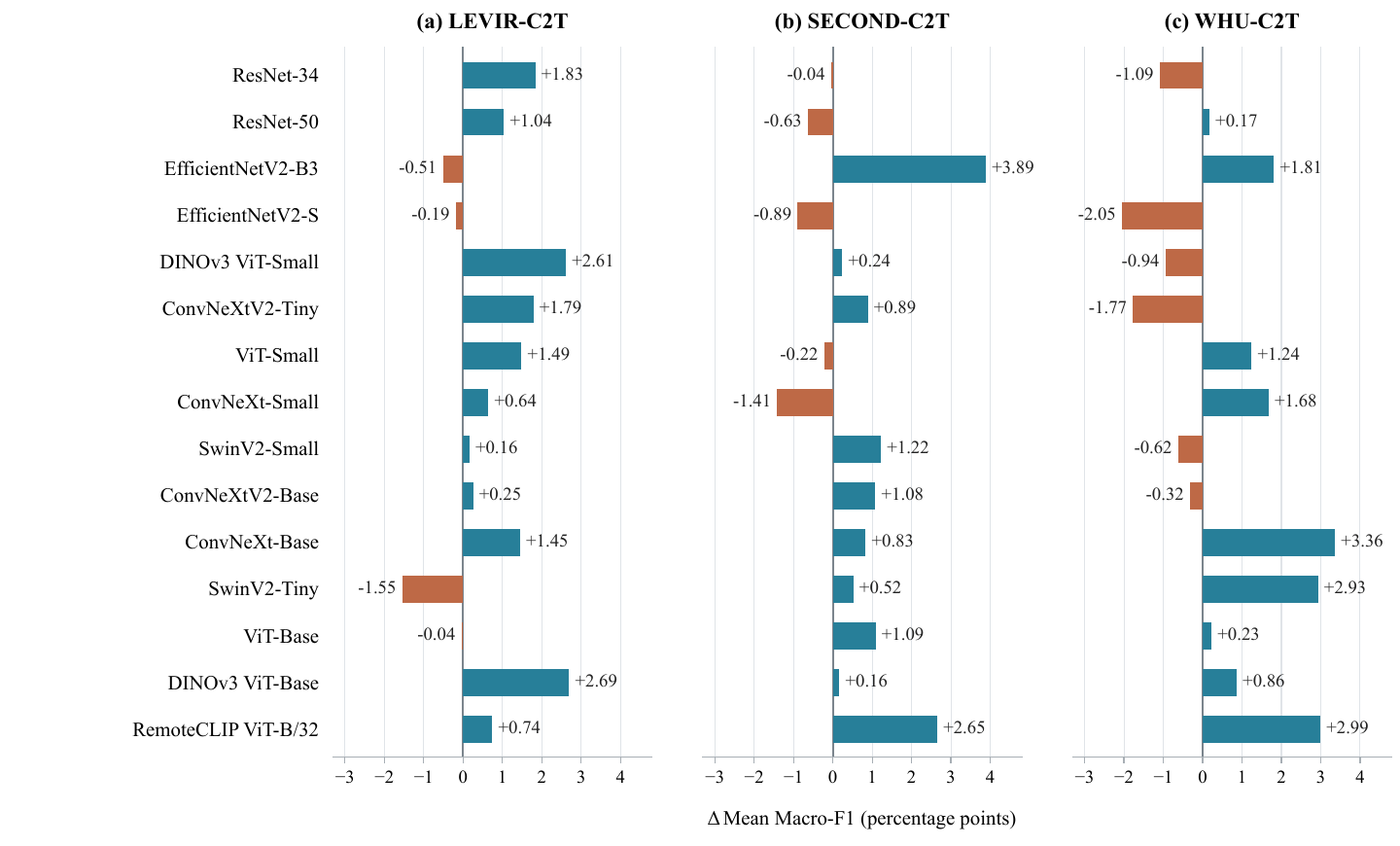}
\caption{Stage 2 minus Stage 1 mean Macro-F1 in percentage points, with the backbone held fixed, for (a) \LevirDataset{}, (b) \SecondDataset{}, and (c) \WhuDataset{}. Mean Macro-F1 averages object, attribute, and event scores. Positive values indicate higher scores for multi-task learning. All comparisons in this figure use global fusion.}
\label{fig:paper-stage-gains}
\end{figure*}

\subsection{Single-Task versus Multi-Task Learning}
\label{subsec:task-sharing-results}
With a fixed backbone, Stage 2 produced modest average gains in the separate-dataset experiments. Mean Macro-F1 increased for 11 of 15 backbones on \LevirDataset{}, 10 of 15 on \SecondDataset{}, and 9 of 15 on \WhuDataset{}, with average changes of +0.83, +0.62, and +0.56 percentage points, respectively (Fig.~\ref{fig:paper-stage-gains}). The remaining backbones performed better when the label families were trained separately, so the average gain does not describe every configuration.

The range of outcomes is evident in individual backbones. On \LevirDataset{}, Stage 2 increased DINOv3 ViT-Base mean Macro-F1 by 2.69 percentage points but reduced SwinV2-Tiny by 1.55 points. EfficientNetV2-B3 gained 3.89 points on \SecondDataset{}, while ConvNeXt-Small lost 1.41 points. The same task-sharing configuration therefore yielded both gains and declines across the evaluated backbones.

\PaperClassScores

The aggregate scores also conceal substantial class-level variation (Table~\ref{tab:paper-class-scores}). For \LevirDataset{} Stage 2, building reached 91.57\% F1 with 874 positive test pairs, whereas construction site had zero F1 with 45 positives. Construction site likewise had zero F1 on \WhuDataset{} with seven positives, although low support did not invariably imply failure: wetland reached 50.00\% F1 on \SecondDataset{} with nine positives. Class frequency, visual appearance, and confusion among labels were not independently controlled, so these examples document the variation without identifying its cause.

Performance varied within the attribute family as well. On \SecondDataset{}, the selected Stage 2 model scored 81.88\% F1 for green, compared with 18.92\% for small and 13.64\% for sparse. The comparison reflects differences among the derived color, scale, and density targets. The selected Stage 1 and Stage 2 checkpoints in Table~\ref{tab:paper-class-scores} may use different backbones, whereas Fig.~\ref{fig:paper-stage-gains} isolates task sharing within a fixed backbone.

\newpage 
\subsection{Global versus Spatial Fusion}
\label{subsec:fusion-results}
Table~\ref{tab:fusion-ablation} compares spatial fusion with the corresponding global-fusion model for each selected backbone. Spatial fusion did not consistently improve Macro-F1. With RemoteCLIP on \LevirDataset{}, it increased mean Macro-F1 by 1.93 percentage points in Stage 1 and 1.32 points in Stage 2, and the corresponding gains on \WhuDataset{} were 3.60 and 1.42 points. On \SecondDataset{}, however, the same backbone lost 5.51 and 3.57 points. The table reports object, attribute, and event scores with differences from global fusion in parentheses, using the subset defined in Section~\ref{subsec:evaluation-protocols}.


Fusion effects also depended on the learning stage. On \WhuDataset{}, SwinV2-Tiny gained 3.73 points with spatial fusion in Stage 1 but lost 2.27 points in Stage 2, while ViT-Base declined in both stages. On \CombinedDataset{}, the three spatial Stage 2 models scored 0.14 to 0.52 percentage points below their global-fusion counterparts. These comparisons cover complete modules with different projections, attention operations, and classifier widths, so they cannot attribute the observed differences to spatial pooling alone.

\FloatBarrier
\input{tables/fusion_ablation.tex}

Task-level changes were not always aligned with the overall result. For DINOv3 ViT-Base trained on \CombinedDataset{}, spatial fusion raised Stage 1 object Macro-F1 by 1.33 points while lowering event Macro-F1 by 0.27 points. In Stage 2, object, attribute, and event Macro-F1 fell by 1.07, 0.43, and 0.07 points, respectively. A favorable result in one label family therefore did not necessarily translate into a higher average score.

\newpage 
Fig.~\ref{fig:global-spatial-gradcam} shows the global- and spatial-fusion Stage 2 DINOv3 ViT-Base models on the same \LevirDataset{} image pair from the \CombinedDataset{} test split. The earlier image shows a field, and the later image shows buildings and surrounding roads, with building, gray, and build as the positive targets. Both models associate building with later roofs and gray with parts of the later road network. Their build attributions differ: the global model responds more strongly to the earlier field, and the spatial model emphasizes the later buildings. Both predict all three targets as positive. These maps illustrate differences in the evidence attributed to each prediction.



\FloatBarrier
\subsection{Cross-Dataset Generalization}
\label{subsec:transfer-results}
\begin{figure*}[!t]\centering
\includegraphics[width=0.95\textwidth,height=0.48\textheight,keepaspectratio]{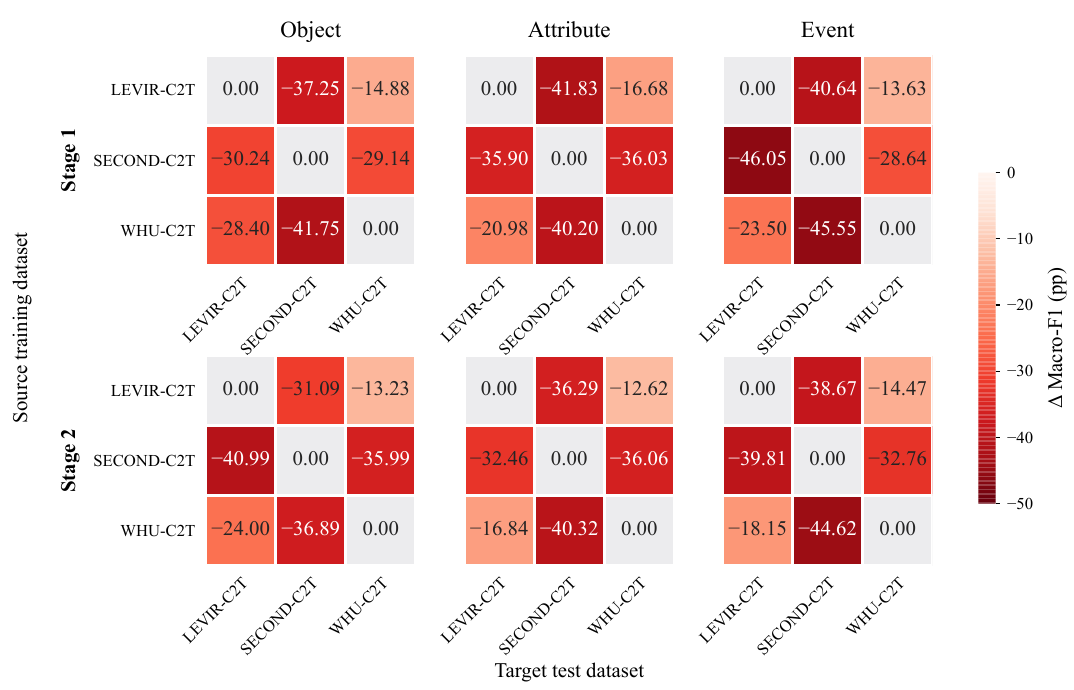}
\caption{Cross-dataset Macro-F1 differences for Stage 1 (top) and Stage 2 (bottom), using global fusion and selected source checkpoints. Columns show object, attribute, and event tasks. Matrix rows denote source training datasets and columns denote target test datasets. Values are percentage-point differences from the target's own-dataset control. Target-only labels count as false negatives, source-only labels are ignored, and unobserved attribute rows are excluded.}
\label{fig:combined-delta-macro-f1}
\end{figure*}

Transferring selected single-source models to another dataset reduced Macro-F1 in every evaluated configuration. Across the 36 transfers in Fig.~\ref{fig:combined-delta-macro-f1}, the deficits ranged from 12.62 to 46.05 percentage points relative to the corresponding target-dataset reference models. The smallest deficit occurred for Stage 2 attributes from \LevirDataset{} to \WhuDataset{}, and the largest for Stage 1 events from \SecondDataset{} to \LevirDataset{}. The pattern indicates a substantial limitation of the selected systems under cross-dataset evaluation.

Label-vocabulary coverage is one identifiable source of transfer difficulty. The \WhuDataset{} object vocabulary covers only 56.25\% of the \SecondDataset{} evaluation vocabulary, including the no-change class, so missing target labels cannot receive positive predictions. Yet full coverage is not sufficient for strong transfer: Stage 1 event vocabularies coincide between \SecondDataset{} and \LevirDataset{}, but the former-to-latter transfer still lost 46.05 Macro-F1 points. Differences in visual data or annotation distributions may therefore also contribute, although their separate effects were not measured.

Multi-task learning did not remove these cross-dataset deficits. For events transferred from \SecondDataset{} to \LevirDataset{}, the deficit narrowed from 46.05 points in Stage 1 to 39.81 points in Stage 2. The object task for the same transfer direction moved in the opposite direction, from a 30.24-point deficit to 40.99 points, and object transfer from \SecondDataset{} to \WhuDataset{} worsened from 29.14 to 35.99 points. Thus, a smaller deficit in one label family did not imply a general transfer benefit. Because the selected source and reference models may use different backbones, such comparisons describe selected systems rather than a controlled effect of parameter sharing.


\subsection{Training on \CombinedDataset{}}
\label{subsec:unified-results}
\CatalogPrepareMergedScores
\begin{table*}[!t]\centering\scriptsize\setlength{\tabcolsep}{2pt}
\caption{Global-fusion models trained on \CombinedDataset{}: scores derived from archived class-level counts on the \CombinedDataset{} test set. Task pairs are Micro-F1 / Macro-F1 (\%). Stage 1 task pairs with the highest Macro-F1 are bold. For Stage 2, the task pairs and mean Macro-F1 of the model with the highest mean Macro-F1 are bold. The model order from Table~\ref{tab:model-stage-scores} is retained.}
\label{tab:paper-merged-models}
\begin{tabular*}{\textwidth}{@{\extracolsep{\fill}}l*{7}{r}@{}}\toprule
&\multicolumn{3}{c}{Stage 1}&\multicolumn{4}{c}{Stage 2}\\
\cmidrule(lr){2-4}\cmidrule(lr){5-8}
Model&Object&Attribute&Event&Object&Attribute&Event&Mean Macro-F1\\\midrule
\CatalogMergedRows\bottomrule\end{tabular*}
\end{table*}

\begin{table*}[!t]
\PaperMergedSubsetsContent
\end{table*}

The pooled \CombinedDataset{} test results in Table~\ref{tab:paper-merged-models} differ from the pattern seen with separate-dataset training. ConvNeXtV2-Base had the highest Stage 2 mean Macro-F1 at 55.20\%, narrowly ahead of DINOv3 ViT-Base (55.18\%). The unrounded difference was approximately 0.022 percentage points; given one training seed, this ordering reflects the reported selection procedure rather than evidence of meaningful superiority.

\noindent The best Stage 1 checkpoints were ConvNeXtV2-Base for objects (52.64\% Macro-F1), RemoteCLIP for attributes (50.37\%), and SwinV2-Tiny for events (65.86\%). When the backbone was held fixed, Stage 2 improved mean Macro-F1 for only 2 of 15 models and reduced it by 0.54 percentage points on average. Thus, the modest average benefit of task sharing on the individual datasets was not reproduced when models were trained on \CombinedDataset{}.

\begin{figure*}[!t]
\centering
\includegraphics[width=\textwidth]{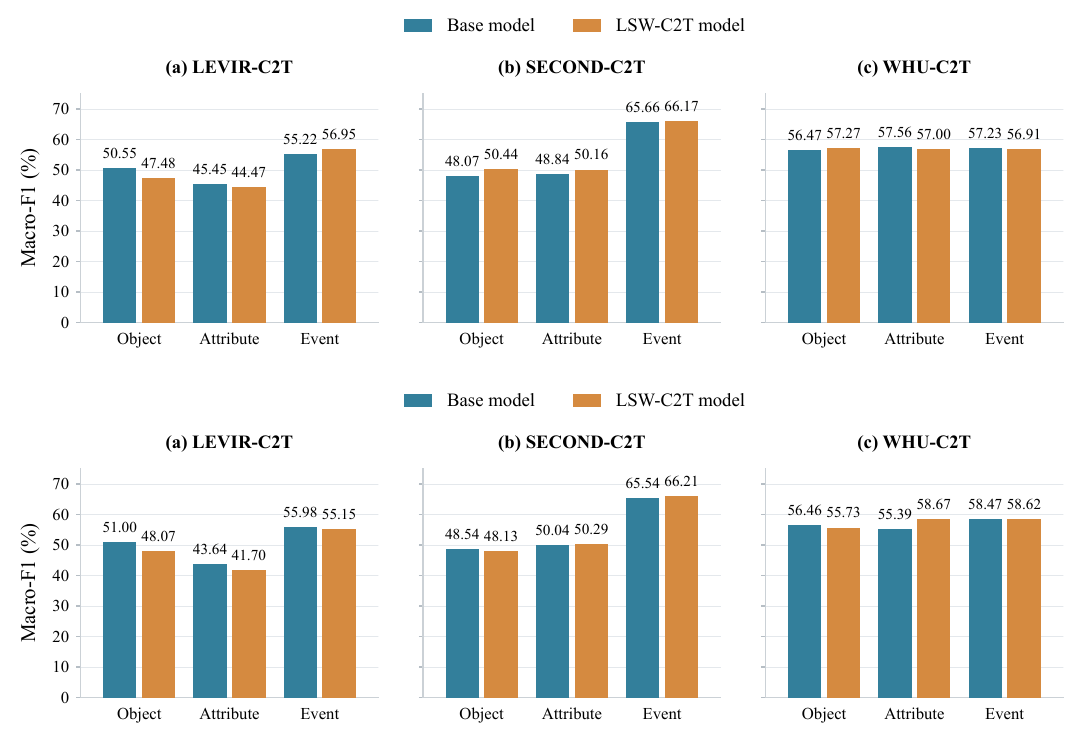}
\caption{Macro-F1 (\%) for separate-dataset training (Base model) and unified training (\CombinedDataset{} model) on (a) \LevirDataset{}, (b) \SecondDataset{}, and (c) \WhuDataset{}. The top and bottom rows show Stage 1 and Stage 2 for object, attribute, and event tasks. References are selected separately trained models; backbones may differ between settings. These evaluations use global fusion.}
\label{fig:merged-reference-vs-unified-macro-f1}
\end{figure*}

Evaluating the \CombinedDataset{} models on each constituent test subset shows where the selected unified models performed better or worse than the separate-dataset references. Table~\ref{tab:paper-merged-subsets} and Fig.~\ref{fig:merged-reference-vs-unified-macro-f1} show positive Macro-F1 differences in 9 of 18 task--dataset comparisons. For the joint ConvNeXtV2-Base model, \WhuDataset{} attribute Macro-F1 improved by 3.28 points relative to the selected separate-dataset reference, while \LevirDataset{} object Macro-F1 decreased by 2.94 points. In Stage 1, the selected object model gained 2.37 points on \SecondDataset{} and lost 3.07 points on \LevirDataset{}.

The benefits of pooled training depended on the dataset and label family. The separate-dataset references were selected independently for each task and may have different backbones from the unified-training models, so the comparisons assess selected systems rather than the isolated effect of additional training data. Scores for these subsets were recomputed from the selected checkpoints. The complete-test comparison in Table~\ref{tab:paper-merged-models} uses archived class-level confusion counts, so its evaluation record is distinct from the recomputed subset results.


\subsection{Qualitative Analysis and Remaining Errors}
\label{subsec:qualitative-results}

\begin{figure*}[!t]
\centering
\includegraphics[width=\textwidth,height=0.69\textheight,keepaspectratio]{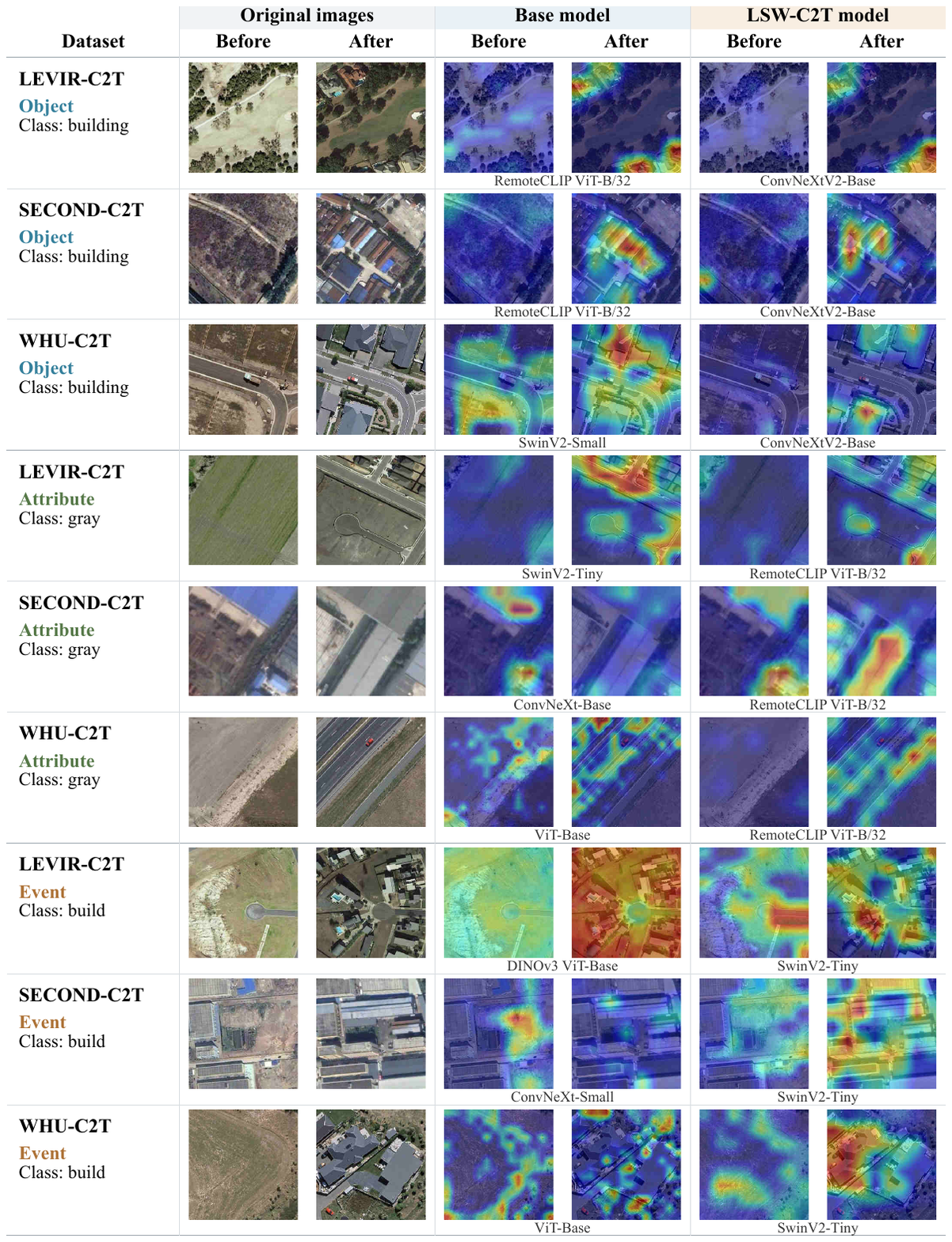}
\caption{Stage 1 Grad-CAM comparison for separate-dataset training (Base model) and unified training (\CombinedDataset{} model). Examples from \LevirDataset{}, \SecondDataset{}, and \WhuDataset{} are shown for building, gray, and build. Original earlier/later images and their Grad-CAM overlays are displayed for the same pairs. Models are selected for each dataset, task, and training setting by test Macro-F1. Map intensities are normalized within each model, class, and image pair.}
\label{fig:merged-stage1-gradcam}
\end{figure*}

Fig.~\ref{fig:merged-stage1-gradcam} compares the spatial evidence for the building, gray, and build targets under separately trained and unified Stage 1 models. For each image pair, earlier and later views appear alongside their class-specific Grad-CAM overlays. This arrangement shows where each model draws evidence for a positive logit, although the map intensities use model-specific normalization and cannot be compared directly across models. Predicted labels and quantitative scores are therefore needed when interpreting differences between the overlays.

The highlighted regions should not be interpreted as verified change localization. Supervision is provided at the image-pair level, and a correct class prediction may depend on contextual features outside the annotated change. Independent decoding of the three label families also permits inconsistent object, attribute, and event predictions. Grad-CAM can expose these attribution patterns, but it cannot by itself establish the spatial cause of a classification error.

\begin{figure*}[!t]
\centering
\includegraphics[width=\textwidth,height=0.69\textheight,keepaspectratio]{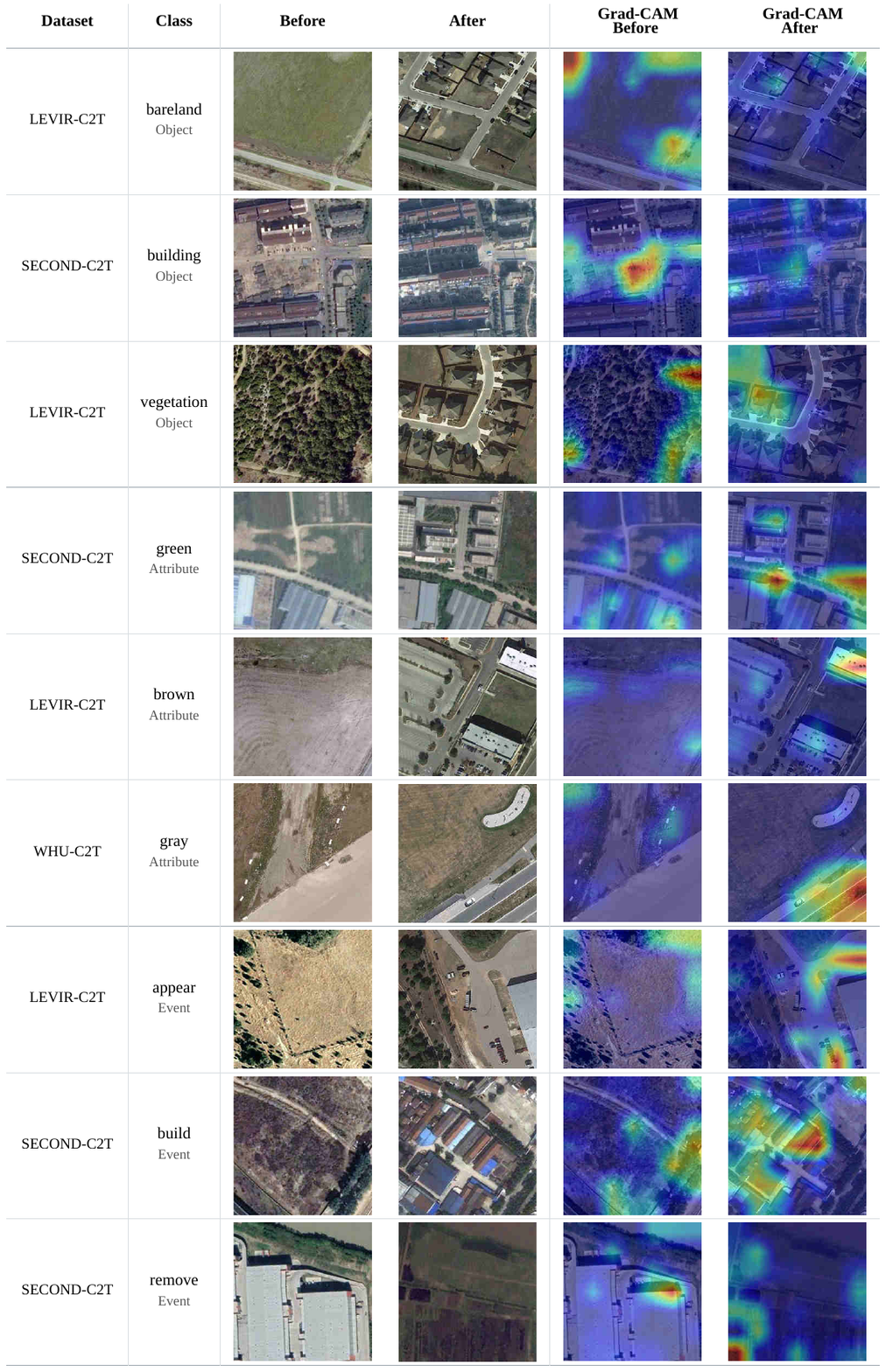}
\caption{Grad-CAM examples from the global-fusion ConvNeXtV2-Base Stage 2 model trained on \CombinedDataset{}, selected by mean test Macro-F1. The three most frequent classes in each family, excluding the no-change class, are illustrated by one true-positive target prediction each. Rows are grouped as object, attribute, and event; the Dataset column identifies the source of each test pair. Columns show the original earlier/later images and their Grad-CAM overlays. Maps show positive evidence for the target-class logit and share one normalization scale across both dates within each row; intensities are not calibrated across rows.}
\label{fig:merged-stage2-gradcam}
\end{figure*}

Fig.~\ref{fig:merged-stage2-gradcam} presents nine true-positive predictions from the ConvNeXtV2-Base Stage 2 checkpoint trained on \CombinedDataset{}, which had the highest mean test Macro-F1 among the joint models. The examples correspond to the three most frequent retained labels in each family after excluding the no-change class. Object examples cover bareland, building, and vegetation, attributes cover green, brown, and gray, and events cover appear, build, and remove. Each row identifies the originating dataset and target class, with all nine predictions made by the same checkpoint.

In the build example, the strongest attribution appears around structures in the later image. For remove, responses appear over the earlier building and parts of the later scene, showing that both acquisition dates can contribute to the logit. As selected true-positive examples, the overlays illustrate attribution patterns but offer no estimate of localization accuracy or performance on infrequent classes.

\FloatBarrier
\subsection{Limitations of the Evaluation}
\label{subsec:evaluation-limitations}
The single-seed design leaves run-to-run variability unmeasured, and the experiments use a fixed decision threshold. Statistical significance and the repeatability of small differences therefore cannot be established. Further limitations arise from selecting the best backbones using test scores and selecting the spatial-fusion subset from global-fusion test rankings, which may favor the reported configurations. The class vocabularies themselves also depend partly on test support, as described in Section~\ref{sec:semantic-labels}.

Caption-derived supervisory targets are also subject to extraction and interpretation errors. The language model combined caption evidence with configured semantic relations, and the resulting targets were not independently validated against the images. Errors or omissions can therefore affect both training targets and the labels against which the classifiers are evaluated.

Inferred object--attribute associations contribute to some color targets, and samples without known attributes are excluded from the attribute loss and metrics through supervision masks. Attribute performance consequently measures agreement with the available derived targets rather than independent visual correctness. This limitation applies to both separately trained models and those trained on \CombinedDataset{}.

\FloatBarrier

\section{Conclusion}
The caption-derived datasets enabled a comparison between independently trained semantic classifiers and a model sharing its visual representation across object, attribute, and event prediction. Across 15 backbones, multi-task learning produced modest mean improvements on the separately trained datasets, although individual backbones differed. The advantage did not carry over consistently to training on \CombinedDataset{}, and spatial fusion likewise offered no uniform benefit. In cross-dataset evaluation, all 36 transfer Macro-F1 scores fell 12.62--46.05 percentage points below their target-dataset references, including cases with complete target-vocabulary coverage. The selected single-source systems thus showed limited generalization to the other included datasets.

Joint training on \CombinedDataset{} provided examples from all three sources and avoided testing single-source models on an unseen target without adaptation. Relative to separately selected references, the unified models improved 9 of 18 task--dataset comparisons, with the remaining differences reflecting uneven effects across semantic tasks and datasets. The \CombinedDataset{} evaluation concerns the included data sources and does not establish performance on an unseen domain. Its interpretation is further limited by derived targets, retrospective backbone selection, and one seed per configuration.

The derived datasets \LevirDataset{}, \SecondDataset{}, \WhuDataset{}, and \CombinedDataset{} may also serve as auxiliary supervision for future remote-sensing change-captioning systems. Object, attribute, and event targets could support checks of semantic consistency in generated descriptions, but their effects on caption accuracy and unsupported content have not yet been evaluated.

\bibliographystyle{IEEEtran}
\bibliography{bibtex/bib/references,bibtex/bib/methods}
\end{document}

%% file: tables/model_scores_csv.tex
\ExplSyntaxOn
\prop_new:N \g__ctscore_values_prop
\prop_new:N \g__ctscore_maxima_prop
\prop_new:N \g__ctscore_seen_prop
\seq_new:N \g__ctscore_models_seq
\tl_new:N \g__ctscore_secondcc_rows_tl
\tl_new:N \g__ctscore_levircc_rows_tl
\tl_new:N \g__ctscore_whucdc_rows_tl

\cs_new_protected:Npn \ctscore_store:nnnnnn #1#2#3#4#5#6
  {
    \tl_if_blank:nF {#6}
      {
        \prop_gput:Nnn \g__ctscore_values_prop {#1/#2/#3/#4/#5} {#6}
        \prop_if_in:NnTF \g__ctscore_maxima_prop {#1/#2/#4/#5}
          {
            \fp_compare:nNnT {#6} >
              {\prop_item:Nn \g__ctscore_maxima_prop {#1/#2/#4/#5}}
              {\prop_gput:Nnn \g__ctscore_maxima_prop {#1/#2/#4/#5} {#6}}
          }
          {\prop_gput:Nnn \g__ctscore_maxima_prop {#1/#2/#4/#5} {#6}}
      }
  }
\cs_generate_variant:Nn \ctscore_store:nnnnnn { nnVnnV }

\cs_new_protected:Npn \ctscore_read:nn #1#2
  {
    \csvreader[respect~all]
      {tables/#1/models/stage#2_results.csv}
      {1=\CsvScoreModel,
       2=\CsvObjectMicro,3=\CsvObjectMacro,
       4=\CsvAttributeMicro,5=\CsvAttributeMacro,
       6=\CsvEventMicro,7=\CsvEventMacro,8=\CsvMeanMacro}
      {
        \str_if_eq:eeF {\CsvScoreModel}{RemoteCLIP~ViT-B/32~(frozen)}
        {
        \prop_if_in:NxTF \g__ctscore_seen_prop {#1/#2/\CsvScoreModel}
          {\PackageError{model-scores}{Duplicate~model~in~#1/stage#2_results.csv}
            {Keep~one~row~per~Model~in~each~stage~CSV.}}
          {\prop_gput:Nxx \g__ctscore_seen_prop {#1/#2/\CsvScoreModel} {1}}
        \seq_if_in:NVF \g__ctscore_models_seq \CsvScoreModel
          {\seq_gput_right:NV \g__ctscore_models_seq \CsvScoreModel}
        \ctscore_store:nnVnnV {#1}{#2}\CsvScoreModel {object}{micro}\CsvObjectMicro
        \ctscore_store:nnVnnV {#1}{#2}\CsvScoreModel {object}{macro}\CsvObjectMacro
        \ctscore_store:nnVnnV {#1}{#2}\CsvScoreModel {attribute}{micro}\CsvAttributeMicro
        \ctscore_store:nnVnnV {#1}{#2}\CsvScoreModel {attribute}{macro}\CsvAttributeMacro
        \ctscore_store:nnVnnV {#1}{#2}\CsvScoreModel {event}{micro}\CsvEventMicro
        \ctscore_store:nnVnnV {#1}{#2}\CsvScoreModel {event}{macro}\CsvEventMacro
        \ctscore_store:nnVnnV {#1}{#2}\CsvScoreModel {mean}{macro}\CsvMeanMacro
        }
      }
  }
\cs_generate_variant:Nn \prop_if_in:NnTF { Nx }

\cs_new_protected:Npn \ctscore_number:n #1
  {
    \num[mode=text,detect-weight=true,round-mode=places,
         round-precision=2,round-pad=true]{\fp_eval:n {100*(#1)}}
  }

\cs_new_protected:Npn \ctscore_bold_winner:nn #1#2
  {
    \prop_if_in:NnT \g__ctscore_values_prop {#1/2/#2/mean/macro}
      {
        \fp_compare:nNnT
          {\prop_item:Nn \g__ctscore_values_prop {#1/2/#2/mean/macro}} =
          {\prop_item:Nn \g__ctscore_maxima_prop {#1/2/mean/macro}}
          {\bfseries}
      }
  }

\cs_new_protected:Npn \ctscore_value:nnnnn #1#2#3#4#5
  {
    \prop_if_in:NnTF \g__ctscore_values_prop {#1/#2/#3/#4/#5}
      {\ctscore_number:n {\prop_item:Nn \g__ctscore_values_prop {#1/#2/#3/#4/#5}}}
      {\textemdash}
  }

\cs_new_protected:Npn \ctscore_pair:nnnn #1#2#3#4
  {
    \group_begin:
    \int_compare:nNnTF {#2} = {2}
      {\ctscore_bold_winner:nn {#1}{#3}}
      {
        \prop_if_in:NnT \g__ctscore_values_prop {#1/#2/#3/#4/macro}
          {
            \fp_compare:nNnT
              {\prop_item:Nn \g__ctscore_values_prop {#1/#2/#3/#4/macro}} =
              {\prop_item:Nn \g__ctscore_maxima_prop {#1/#2/#4/macro}}
              {\bfseries}
          }
      }
    \ctscore_value:nnnnn {#1}{#2}{#3}{#4}{micro}\,/\,
    \ctscore_value:nnnnn {#1}{#2}{#3}{#4}{macro}
    \group_end:
  }

\cs_new_protected:Npn \ctscore_model:nn #1#2
  {
    \group_begin:
    \ctcsv_text:n {#2}
    \group_end:
  }

\cs_new_protected:Npn \ctscore_mean:nn #1#2
  {
    \group_begin:
    \ctscore_bold_winner:nn {#1}{#2}
    \ctscore_value:nnnnn {#1}{2}{#2}{mean}{macro}
    \group_end:
  }

\cs_new_protected:Npn \ctscore_prepare_dataset:n #1
  {
    \tl_gclear:c {g__ctscore_#1_rows_tl}
    \seq_map_inline:Nn \g__ctscore_models_seq
      {
        \tl_gput_right:cn {g__ctscore_#1_rows_tl}
          {
            \ctscore_model:nn {#1}{##1}
            & \ctscore_pair:nnnn {#1}{1}{##1}{object}
            & \ctscore_pair:nnnn {#1}{1}{##1}{attribute}
            & \ctscore_pair:nnnn {#1}{1}{##1}{event}
            & \ctscore_pair:nnnn {#1}{2}{##1}{object}
            & \ctscore_pair:nnnn {#1}{2}{##1}{attribute}
            & \ctscore_pair:nnnn {#1}{2}{##1}{event}
            & \ctscore_mean:nn {#1}{##1} \\
          }
      }
  }
\NewDocumentCommand \PaperPrepareCombinedModelRows {}
  {
    \ctscore_prepare_dataset:n {secondcc}
    \ctscore_prepare_dataset:n {levircc}
    \ctscore_prepare_dataset:n {whucdc}
  }
\NewDocumentCommand \PaperModelScoreRows {m}
  {\tl_use:c {g__ctscore_#1_rows_tl}}

\NewDocumentCommand \PaperLoadModelScores {}
  {
    \clist_map_inline:nn {secondcc,levircc,whucdc}
      {\ctscore_read:nn {##1}{1}\ctscore_read:nn {##1}{2}}
    \seq_sort:Nn \g__ctscore_models_seq
      {
        \str_compare:nNnTF {##1} > {##2}
          {\sort_return_swapped:} {\sort_return_same:}
      }
  }
\ExplSyntaxOff
\PaperLoadModelScores

%% file: tables/cross_test_csv.tex
\ExplSyntaxOn
\tl_new:N \g__ctcross_rows_tl
\tl_new:N \l__ctcross_oov_tl
\clist_const:Nn \c__ctcross_datasets_clist {levircc,secondcc,whu-cdc}

\cs_new:Npn \ctcross_dataset:n #1
  {\str_case:nnF {#1}{{levircc}{\LevirDataset{}}{secondcc}{\SecondDataset{}}{whu-cdc}{\WhuDataset{}}{whucdc}{\WhuDataset{}}}{#1}}
\cs_new:Npn \ctcross_stage:nn #1#2
  {\str_if_eq:nnTF {#1}{1}{stage1_#2}{stage2_joint}}
\cs_new:Npn \ctcross_stage_label:n #1
  {\str_case:nnF {#1}{{stage1_object}{Stage~1~object}{stage1_attribute}{Stage~1~attribute}{stage1_event}{Stage~1~event}{stage2_joint}{Stage~2~joint}}{#1}}
\cs_new:Npn \ctcross_item:nnnnn #1#2#3#4#5
  {\use:c {g__ctcross_#1/#2/#3/#4/#5}}
\cs_new_protected:Npn \ctcross_store:nn #1#2
  {\cs_gset:cpx {g__ctcross_\CrossStage/\CrossFamily/\CrossSource/\CrossTarget/#1}{#2}}
\cs_new_protected:Npn \ctcross_read_summary:
  {
    \csvreader[respect~all]{tables/comparison/cross_test/summary.csv}
      {1=\CrossStage,2=\CrossFamily,3=\CrossSource,4=\CrossTarget,
       9=\CrossThreshold,10=\CrossClasses,11=\CrossKnown,12=\CrossOov,
       13=\CrossKnownMacro,14=\CrossCoverage,15=\CrossSamples,
       16=\CrossMacro,17=\CrossMicro,18=\CrossPrecision,19=\CrossRecall,
       20=\CrossExact,21=\CrossHamming,22=\CrossSampleFone,23=\CrossJaccard,
       24=\CrossFp,25=\CrossFn,26=\CrossOwnMicro,27=\CrossDeltaMicro,
       28=\CrossOwnMacro,29=\CrossDeltaMacro}
      {
        \cs_if_exist:cT {g__ctcross_\CrossStage/\CrossFamily/\CrossSource/\CrossTarget/macro}
          {\PackageError{cross-test}{Duplicate~evaluation~key~in~summary.csv}{Keep~one~row~per~stage/family/source/target.}}
        \ctcross_store:nn {macro}{\CrossMacro}
        \ctcross_store:nn {micro}{\CrossMicro}
        \ctcross_store:nn {delta_macro}{\CrossDeltaMacro}
        \ctcross_store:nn {delta_micro}{\CrossDeltaMicro}
        \ctcross_store:nn {own_macro}{\CrossOwnMacro}
        \ctcross_store:nn {own_micro}{\CrossOwnMicro}
        \ctcross_store:nn {precision}{\CrossPrecision}
        \ctcross_store:nn {recall}{\CrossRecall}
        \ctcross_store:nn {exact}{\CrossExact}
        \ctcross_store:nn {hamming}{\CrossHamming}
        \ctcross_store:nn {sample_f1}{\CrossSampleFone}
        \ctcross_store:nn {jaccard}{\CrossJaccard}
        \ctcross_store:nn {fp}{\CrossFp}
        \ctcross_store:nn {fn}{\CrossFn}
        \ctcross_store:nn {threshold}{\CrossThreshold}
        \ctcross_store:nn {classes}{\CrossClasses}
        \ctcross_store:nn {known}{\CrossKnown}
        \ctcross_store:nn {oov}{\CrossOov}
        \ctcross_store:nn {known_macro}{\CrossKnownMacro}
        \ctcross_store:nn {coverage}{\CrossCoverage}
        \ctcross_store:nn {samples}{\CrossSamples}
        \str_if_eq:eeF {\CrossSource}{\CrossTarget}
          {
            \cs_if_exist:cTF {g__ctcross_max_\CrossStage/\CrossFamily/\CrossTarget}
              {
                \fp_compare:nNnT {\CrossMacro}>
                  {\use:c{g__ctcross_max_\CrossStage/\CrossFamily/\CrossTarget}}
                  {\cs_gset:cpx {g__ctcross_max_\CrossStage/\CrossFamily/\CrossTarget}{\CrossMacro}}
              }
              {\cs_gset:cpx {g__ctcross_max_\CrossStage/\CrossFamily/\CrossTarget}{\CrossMacro}}
          }
      }
    \csvreader[respect~all]{tables/comparison/cross_test/selected_models.csv}
      {1=\CrossDataset,2=\CrossStage,3=\CrossModel,5=\CrossFusion,6=\CrossSelection}
      {
        \cs_gset:cpx {g__ctcross_selected_\CrossDataset/\CrossStage/model}{\CrossModel}
        \cs_gset:cpx {g__ctcross_selected_\CrossDataset/\CrossStage/fusion}{\CrossFusion}
        \cs_gset:cpx {g__ctcross_selected_\CrossDataset/\CrossStage/score}{\CrossSelection}
      }
  }
\NewDocumentCommand \CatalogLoadCrossTests {} {\ctcross_read_summary:}
\NewDocumentCommand \CatalogCrossRows {} {\tl_use:N \g__ctcross_rows_tl}
\cs_new_protected:Npn \ctcross_percent:nnnnn #1#2#3#4#5
  {
    \cs_if_exist:cTF {g__ctcross_#1/#2/#3/#4/#5}
      {\ctscore_number:n{\ctcross_item:nnnnn{#1}{#2}{#3}{#4}{#5}}}
      {\textemdash}
  }
\cs_new_protected:Npn \ctcross_decimal:nnnnn #1#2#3#4#5
  {
    \cs_if_exist:cTF {g__ctcross_#1/#2/#3/#4/#5}
      {\CatalogDecimal{\ctcross_item:nnnnn{#1}{#2}{#3}{#4}{#5}}}
      {\textemdash}
  }
\cs_new_protected:Npn \ctcross_count:nnnnn #1#2#3#4#5
  {
    \cs_if_exist:cTF {g__ctcross_#1/#2/#3/#4/#5}
      {\ctcsv_number:n{\ctcross_item:nnnnn{#1}{#2}{#3}{#4}{#5}}}
      {\textemdash}
  }
\cs_new_protected:Npn \ctcross_pair:nnnn #1#2#3#4
  {
    \group_begin:
    \str_if_eq:nnTF {#3}{#4}
      {\cellcolor{black!7}}
      {
        \cs_if_exist:cT {g__ctcross_#1/#2/#3/#4/macro}
          {
            \fp_compare:nNnT {\ctcross_item:nnnnn{#1}{#2}{#3}{#4}{macro}}=
              {\use:c{g__ctcross_max_#1/#2/#4}}{\bfseries}
          }
      }
    \ctcross_percent:nnnnn{#1}{#2}{#3}{#4}{micro}\,/\,
    \ctcross_percent:nnnnn{#1}{#2}{#3}{#4}{macro}
    \group_end:
  }
\cs_new_protected:Npn \ctcross_delta:nnnn #1#2#3#4
  {
    \str_if_eq:nnTF {#3}{#4}
      {\cellcolor{black!7}\ctcross_percent:nnnnn{#1}{#2}{#3}{#4}{delta_macro}}
      {\ctcross_percent:nnnnn{#1}{#2}{#3}{#4}{delta_macro}}
  }
\NewDocumentCommand \CatalogPrepareCrossMatrix {mm}
  {
    \tl_gclear:N \g__ctcross_rows_tl
    \clist_map_inline:Nn \c__ctcross_datasets_clist
      {
        \tl_gput_right:Nn \g__ctcross_rows_tl {\ctcross_dataset:n{##1}}
        \clist_map_inline:Nn \c__ctcross_datasets_clist
          {
            \tl_gput_right:Nx \g__ctcross_rows_tl
              {&\exp_not:N\ctcross_pair:nnnn{\ctcross_stage:nn{#1}{#2}}{#2}{##1}{####1}
               &\exp_not:N\ctcross_delta:nnnn{\ctcross_stage:nn{#1}{#2}}{#2}{##1}{####1}}
          }
        \tl_gput_right:Nn \g__ctcross_rows_tl {\\}
      }
  }
\cs_new_protected:Npn \ctcross_details_row:nnnn #1#2#3#4
  {
    \ctcross_dataset:n{#3}&\ctcross_dataset:n{#4}
    &\ctcross_percent:nnnnn{#1}{#2}{#3}{#4}{precision}
    &\ctcross_percent:nnnnn{#1}{#2}{#3}{#4}{recall}
    &\ctcross_percent:nnnnn{#1}{#2}{#3}{#4}{exact}
    &\ctcross_percent:nnnnn{#1}{#2}{#3}{#4}{hamming}
    &\ctcross_percent:nnnnn{#1}{#2}{#3}{#4}{sample_f1}
    &\ctcross_percent:nnnnn{#1}{#2}{#3}{#4}{jaccard}
    &\ctcross_decimal:nnnnn{#1}{#2}{#3}{#4}{fp}
    &\ctcross_decimal:nnnnn{#1}{#2}{#3}{#4}{fn}
    &\ctcross_percent:nnnnn{#1}{#2}{#3}{#4}{delta_micro}\\
  }
\cs_new_protected:Npn \ctcross_oov:nnnn #1#2#3#4
  {
    \tl_set:Nx \l__ctcross_oov_tl {\ctcross_item:nnnnn{#1}{#2}{#3}{#4}{oov}}
    \tl_if_blank:VTF \l__ctcross_oov_tl {\textemdash}
      {
        \tl_replace_all:Nnn \l__ctcross_oov_tl {;}{,~}
        \exp_args:NV \ctcsv_label:n \l__ctcross_oov_tl
      }
  }
\cs_new_protected:Npn \ctcross_coverage_row:nnnn #1#2#3#4
  {
    \ctcross_dataset:n{#3}&\ctcross_dataset:n{#4}
    &\ctcross_count:nnnnn{#1}{#2}{#3}{#4}{samples}
    &\ctcross_decimal:nnnnn{#1}{#2}{#3}{#4}{threshold}
    &\ctcross_count:nnnnn{#1}{#2}{#3}{#4}{known}\,/\,\ctcross_count:nnnnn{#1}{#2}{#3}{#4}{classes}
    &\ctcross_percent:nnnnn{#1}{#2}{#3}{#4}{coverage}
    &\ctcross_percent:nnnnn{#1}{#2}{#3}{#4}{known_macro}
    &\ctcross_oov:nnnn{#1}{#2}{#3}{#4}\\
  }
\NewDocumentCommand \CatalogPrepareCrossDetails {mmm}
  {
    \tl_gclear:N \g__ctcross_rows_tl
    \clist_map_inline:Nn \c__ctcross_datasets_clist
      {
        \clist_map_inline:Nn \c__ctcross_datasets_clist
          {
            \str_if_eq:nnF {##1}{####1}
              {
                \tl_gput_right:Nx \g__ctcross_rows_tl
                  {\exp_not:c{ctcross_#3_row:nnnn}{\ctcross_stage:nn{#1}{#2}}{#2}{##1}{####1}}
              }
          }
      }
  }
\NewDocumentCommand \CatalogPrepareCrossModels {}
  {
    \tl_gclear:N \g__ctcross_rows_tl
    \clist_map_inline:Nn \c__ctcross_datasets_clist
      {
        \clist_map_inline:nn {stage1_object,stage1_attribute,stage1_event,stage2_joint}
          {
            \tl_gput_right:Nn \g__ctcross_rows_tl
              {
                \ctcross_dataset:n{##1}&\ctcross_stage_label:n{####1}
                &\exp_args:Nx\ctcsv_text:n{\use:c{g__ctcross_selected_##1/####1/model}}
                &\use:c{g__ctcross_selected_##1/####1/fusion}
                &\ctscore_number:n{\use:c{g__ctcross_selected_##1/####1/score}}\\
              }
          }
      }
  }
\NewDocumentCommand \CatalogCrossFine {m}
  {\num[round-mode=places,round-precision=4,round-pad=true,group-digits=integer]{\fp_eval:n{100*(#1)}}}
\NewDocumentCommand \CatalogPrepareCrossReproduction {}
  {
    \tl_gclear:N \g__ctcross_rows_tl
    \csvreader[respect~all]{tables/comparison/cross_test/own_reproduction.csv}
      {1=\CrossDataset,2=\CrossStage,3=\CrossFamily,4=\CrossLogged,5=\CrossRecomputed,6=\CrossDifference}
      {
        \tl_gput_right:Nx \g__ctcross_rows_tl
          {
            \exp_not:N\ctcross_dataset:n{\CrossDataset}
            &\str_if_eq:eeTF{\CrossStage}{stage2_joint}{Stage~2}{Stage~1}
            &\exp_not:N\ctcsv_label:n{\CrossFamily}
            &\exp_not:N\CatalogCrossFine{\CrossLogged}
            &\exp_not:N\CatalogCrossFine{\CrossRecomputed}
            &\exp_not:N\CatalogCrossFine{\CrossDifference}\exp_not:N\\
          }
      }
  }
\ExplSyntaxOff
\CatalogLoadCrossTests

%% file: tables/merged_csv.tex
\ExplSyntaxOn
\seq_new:N \g__ctmerged_models_seq
\tl_new:N \g__ctmerged_rows_tl
\cs_new:Npn \ctmerged_get:n #1 {\use:c{g__ctmerged_#1}}
\cs_new_protected:Npn \ctmerged_put:nn #1#2
  {\cs_gset:cpx {g__ctmerged_#1}{#2}}
\cs_new_protected:Npn \ctmerged_score_store:nnn #1#2#3
  {
    \ctmerged_put:nn{score/#1/\MergedModel/#2}{#3}
    \cs_if_exist:cTF {g__ctmerged_max/#1/#2}
      {\fp_compare:nNnT {#3}>{\ctmerged_get:n{max/#1/#2}}
        {\ctmerged_put:nn{max/#1/#2}{#3}}}
      {\ctmerged_put:nn{max/#1/#2}{#3}}
  }
\cs_new_protected:Npn \ctmerged_read_scores:n #1
  {
    \csvreader[respect~all]{tables/all_merged/models/stage#1_results.csv}
      {1=\MergedModel,2=\MergedOMicro,3=\MergedOMacro,
       4=\MergedAMicro,5=\MergedAMacro,6=\MergedEMicro,7=\MergedEMacro,8=\MergedMean}
      {
        \str_if_eq:eeF {\MergedModel}{RemoteCLIP~ViT-B/32~(frozen)}
        {
        \cs_if_exist:cT {g__ctmerged_score/#1/\MergedModel/mean}
          {\PackageError{merged-results}{Duplicate~model~in~stage#1_results.csv}{Keep~one~row~per~model.}}
        \seq_if_in:NVF \g__ctmerged_models_seq \MergedModel
          {\seq_gput_right:NV \g__ctmerged_models_seq \MergedModel}
        \ctmerged_score_store:nnn{#1}{object/micro}{\MergedOMicro}
        \ctmerged_score_store:nnn{#1}{object/macro}{\MergedOMacro}
        \ctmerged_score_store:nnn{#1}{attribute/micro}{\MergedAMicro}
        \ctmerged_score_store:nnn{#1}{attribute/macro}{\MergedAMacro}
        \ctmerged_score_store:nnn{#1}{event/micro}{\MergedEMicro}
        \ctmerged_score_store:nnn{#1}{event/macro}{\MergedEMacro}
        \ctmerged_score_store:nnn{#1}{mean}{\MergedMean}
        }
      }
  }
\cs_new_protected:Npn \ctmerged_read:
  {
    \ctmerged_read_scores:n{1}\ctmerged_read_scores:n{2}
    \seq_gsort:Nn \g__ctmerged_models_seq
      {\str_compare:nNnTF{##1}>{##2}{\sort_return_swapped:}{\sort_return_same:}}
    \csvreader[respect~all]{tables/all_merged/models/best_models.csv}
      {1=\MergedTask,2=\MergedBackbone,3=\MergedSelection,9=\MergedEpoch,10=\MergedVal}
      {
        \ctmerged_put:nn{best/\MergedTask/model}{\MergedBackbone}
        \ctmerged_put:nn{best/\MergedTask/score}{\MergedSelection}
        \ctmerged_put:nn{best/\MergedTask/epoch}{\MergedEpoch}
        \ctmerged_put:nn{best/\MergedTask/val}{\MergedVal}
      }
    \csvreader[respect~all]{tables/all_merged/per_dataset/summary.csv}
      {1=\MergedTask,2=\MergedDataset,3=\MergedModel,4=\MergedSamples,
       5=\MergedPMicro,6=\MergedRMicro,7=\MergedFMicro,
       8=\MergedPMacro,9=\MergedRMacro,10=\MergedFMacro,
       11=\MergedRef,12=\MergedRefMicro,13=\MergedRefMacro,
       14=\MergedDeltaMicro,15=\MergedDeltaMacro}
      {
        \cs_if_exist:cT {g__ctmerged_test/\MergedTask/\MergedDataset/fmacro}
          {\PackageError{merged-results}{Duplicate~task/dataset~in~summary.csv}{Keep~one~row~per~task/dataset.}}
        \ctmerged_put:nn{test/\MergedTask/\MergedDataset/model}{\MergedModel}
        \ctmerged_put:nn{test/\MergedTask/\MergedDataset/samples}{\MergedSamples}
        \ctmerged_put:nn{test/\MergedTask/\MergedDataset/pmicro}{\MergedPMicro}
        \ctmerged_put:nn{test/\MergedTask/\MergedDataset/pmacro}{\MergedPMacro}
        \ctmerged_put:nn{test/\MergedTask/\MergedDataset/rmicro}{\MergedRMicro}
        \ctmerged_put:nn{test/\MergedTask/\MergedDataset/rmacro}{\MergedRMacro}
        \ctmerged_put:nn{test/\MergedTask/\MergedDataset/fmicro}{\MergedFMicro}
        \ctmerged_put:nn{test/\MergedTask/\MergedDataset/fmacro}{\MergedFMacro}
        \ctmerged_put:nn{test/\MergedTask/\MergedDataset/ref}{\MergedRef}
        \ctmerged_put:nn{test/\MergedTask/\MergedDataset/refmicro}{\MergedRefMicro}
        \ctmerged_put:nn{test/\MergedTask/\MergedDataset/refmacro}{\MergedRefMacro}
        \ctmerged_put:nn{test/\MergedTask/\MergedDataset/dmicro}{\MergedDeltaMicro}
        \ctmerged_put:nn{test/\MergedTask/\MergedDataset/dmacro}{\MergedDeltaMacro}
      }
  }
\NewDocumentCommand \CatalogLoadMerged {} {\ctmerged_read:}
\NewDocumentCommand \CatalogMergedRows {} {\tl_use:N \g__ctmerged_rows_tl}
\cs_new_protected:Npn \ctmerged_percent:n #1
  {
    \cs_if_exist:cTF{g__ctmerged_#1}
      {\exp_args:Ne \tl_if_blank:nTF{\ctmerged_get:n{#1}}
        {\textemdash}{\ctscore_number:n{\ctmerged_get:n{#1}}}}
      {\textemdash}
  }
\cs_new_protected:Npn \ctmerged_difference:n #1
  {
    \fp_compare:nNnT {#1}>{0.000049999}{+}
    \ctscore_number:n{#1}
  }
\cs_new_protected:Npn \ctmerged_delta:n #1
  {
    \cs_if_exist:cTF{g__ctmerged_#1}
      {\exp_args:Ne \tl_if_blank:nTF{\ctmerged_get:n{#1}}
        {\textemdash}{\ctmerged_difference:n{\ctmerged_get:n{#1}}}}
      {\textemdash}
  }
\cs_new_protected:Npn \ctmerged_precise_difference:n #1
  {
    \fp_compare:nNnT{#1}>{0.0000005}{+}
    \num[mode=text,round-mode=places,round-precision=4,round-pad=true]
      {\fp_eval:n{100*(#1)}}
  }
\cs_new_protected:Npn \ctmerged_winner:n #1
  {\cs_if_exist:cT{g__ctmerged_score/2/#1/mean}
    {\fp_compare:nNnT{\ctmerged_get:n{score/2/#1/mean}}=
      {\ctmerged_get:n{max/2/mean}}{\bfseries}}}
\cs_new_protected:Npn \ctmerged_pair:nnn #1#2#3
  {
    \group_begin:
    \int_compare:nNnTF {#1} = {2}
      {\ctmerged_winner:n{#2}}
      {\cs_if_exist:cT{g__ctmerged_score/#1/#2/#3/macro}
        {\fp_compare:nNnT{\ctmerged_get:n{score/#1/#2/#3/macro}}=
          {\ctmerged_get:n{max/#1/#3/macro}}{\bfseries}}}
    \ctmerged_percent:n{score/#1/#2/#3/micro}~/~\ctmerged_percent:n{score/#1/#2/#3/macro}
    \group_end:
  }
\cs_new_protected:Npn \ctmerged_display_model:n #1
  {#1}
\NewDocumentCommand \CatalogPrepareMergedScores {}
  {
    \tl_gclear:N \g__ctmerged_rows_tl
    \seq_map_inline:Nn \g__ctmerged_models_seq
      {\tl_gput_right:Nn \g__ctmerged_rows_tl
        {\ctmerged_display_model:n {##1}
         &\ctmerged_pair:nnn{1}{##1}{object}&\ctmerged_pair:nnn{1}{##1}{attribute}&\ctmerged_pair:nnn{1}{##1}{event}
         &\ctmerged_pair:nnn{2}{##1}{object}&\ctmerged_pair:nnn{2}{##1}{attribute}&\ctmerged_pair:nnn{2}{##1}{event}
         &{\ctmerged_winner:n{##1}\ctmerged_percent:n{score/2/##1/mean}}\\}}
  }
\cs_new_protected:Npn \ctmerged_gain:nn #1#2
  {
    \cs_if_exist:cTF{g__ctmerged_score/1/#1/#2}
      {\cs_if_exist:cTF{g__ctmerged_score/2/#1/#2}
        {\ctmerged_difference:n{\ctmerged_get:n{score/2/#1/#2}-\ctmerged_get:n{score/1/#1/#2}}}
        {\textemdash}}
      {\textemdash}
  }
\NewDocumentCommand \CatalogPrepareMergedGains {}
  {
    \tl_gclear:N \g__ctmerged_rows_tl
    \seq_map_inline:Nn \g__ctmerged_models_seq
      {\tl_gput_right:Nn \g__ctmerged_rows_tl
        {##1&\ctmerged_gain:nn{##1}{object/micro}&\ctmerged_gain:nn{##1}{object/macro}
         &\ctmerged_gain:nn{##1}{attribute/micro}&\ctmerged_gain:nn{##1}{attribute/macro}
         &\ctmerged_gain:nn{##1}{event/micro}&\ctmerged_gain:nn{##1}{event/macro}&\ctmerged_gain:nn{##1}{mean}\\}}
  }
\NewDocumentCommand \CatalogPrepareMergedSelected {}
  {
    \tl_gclear:N \g__ctmerged_rows_tl
    \clist_map_inline:nn{S1~object,S1~attribute,S1~event,S2~joint}
      {\tl_gput_right:Nn \g__ctmerged_rows_tl
        {##1&\exp_args:Ne\catalog_model:n{\ctmerged_get:n{best/##1/model}}
         &\ctmerged_percent:n{best/##1/score}&\ctcsv_number:n{\ctmerged_get:n{best/##1/epoch}}
         &\ctmerged_percent:n{best/##1/val}\\}}
  }
\NewDocumentCommand \CatalogPrepareMergedConsistency {}
  {
    \tl_gclear:N \g__ctmerged_rows_tl
    \clist_map_inline:nn{1,2}
      {\clist_map_inline:nn{object,attribute,event}
        {\tl_gput_right:Nn \g__ctmerged_rows_tl
          {S##1~####1&\ctmerged_get:n{test/S##1~####1/all/model}
           &\ctmerged_percent:n{score/##1/\ctmerged_get:n{test/S##1~####1/all/model}/####1/micro}
           &\ctmerged_percent:n{score/##1/\ctmerged_get:n{test/S##1~####1/all/model}/####1/macro}
           &\ctmerged_percent:n{test/S##1~####1/all/fmicro}&\ctmerged_percent:n{test/S##1~####1/all/fmacro}
           &\ctmerged_precise_difference:n{\ctmerged_get:n{test/S##1~####1/all/fmacro}-\ctmerged_get:n{score/##1/\ctmerged_get:n{test/S##1~####1/all/model}/####1/macro}}\\}}}
  }
\cs_new_protected:Npn \ctmerged_test_pair:nn #1#2
  {\ctmerged_percent:n{test/#1/#2micro}~/~\ctmerged_percent:n{test/#1/#2macro}}
\NewDocumentCommand \CatalogPrepareMergedMetrics {mm}
  {
    \tl_gclear:N \g__ctmerged_rows_tl
    \clist_map_inline:nn{all,levircc,secondcc,whucdc}
      {\tl_gput_right:Nn \g__ctmerged_rows_tl
        {\str_if_eq:nnTF{##1}{all}{\CombinedDataset{}}{\ctcross_dataset:n{##1}}
         &\ctcsv_number:n{\ctmerged_get:n{test/S#1~#2/##1/samples}}
         &\ctmerged_test_pair:nn{S#1~#2/##1}{p}&\ctmerged_test_pair:nn{S#1~#2/##1}{r}
         &\ctmerged_test_pair:nn{S#1~#2/##1}{f}\\}}
  }
\NewDocumentCommand \CatalogMergedModel {mm}
  {\ctmerged_get:n{test/S#1~#2/all/model}}

\NewDocumentCommand \CatalogPrepareMergedReference {m}
  {
    \tl_gclear:N \g__ctmerged_rows_tl
    \clist_map_inline:nn{levircc,secondcc,whucdc}
      {\clist_map_inline:nn{object,attribute,event}
        {\tl_gput_right:Nn \g__ctmerged_rows_tl
          {\ctcross_dataset:n{##1}&####1&\ctmerged_get:n{test/S#1~####1/##1/model}
           &\ctmerged_get:n{test/S#1~####1/##1/ref}
           &\ctmerged_test_pair:nn{S#1~####1/##1}{f}&\ctmerged_test_pair:nn{S#1~####1/##1}{ref}
           &\ctmerged_delta:n{test/S#1~####1/##1/dmicro}~/~\ctmerged_delta:n{test/S#1~####1/##1/dmacro}\\}}}
  }

\NewDocumentCommand \CatalogPrepareMergedStageChanges {}
  {
    \tl_gclear:N \g__ctmerged_rows_tl
    \clist_map_inline:nn{all,levircc,secondcc,whucdc}
      {\clist_map_inline:nn{object,attribute,event}
        {\tl_gput_right:Nn \g__ctmerged_rows_tl
          {\str_if_eq:nnTF{##1}{all}{\CombinedDataset{}}{\ctcross_dataset:n{##1}}&####1
           &\ctmerged_test_pair:nn{S1~####1/##1}{f}&\ctmerged_test_pair:nn{S2~####1/##1}{f}
           &\ctmerged_difference:n{\ctmerged_get:n{test/S2~####1/##1/fmicro}-\ctmerged_get:n{test/S1~####1/##1/fmicro}}
           &\ctmerged_difference:n{\ctmerged_get:n{test/S2~####1/##1/fmacro}-\ctmerged_get:n{test/S1~####1/##1/fmacro}}\\}}}
  }
\cs_new_protected:Npn \ctmerged_class_cell:nn #1#2
  {\tl_if_blank:nTF{#1}{\textemdash}{\ctscore_number:n{#1}}
   &\tl_if_blank:nTF{#2}{\textemdash}{\ctscore_number:n{#2}}
   &\tl_if_blank:nTF{#1}{\textemdash}
     {\tl_if_blank:nTF{#2}{\textemdash}{\ctmerged_difference:n{(#1)-(#2)}}}}
\NewDocumentCommand \CatalogPrepareMergedClasses {mm}
  {
    \tl_gclear:N \g__ctmerged_rows_tl
    \csvreader[respect~all]{tables/all_merged/per_dataset/per_class_S#1_#2.csv}
      {1=\MergedClass,3=\MergedAllF,
       5=\MergedLF,6=\MergedLR,8=\MergedSF,9=\MergedSR,11=\MergedWF,12=\MergedWR}
      {\tl_gput_right:Nx \g__ctmerged_rows_tl
        {\exp_not:N\ctcsv_label:n{\MergedClass}&\exp_not:N\ctscore_number:n{\MergedAllF}
         &\exp_not:N\ctmerged_class_cell:nn{\MergedLF}{\MergedLR}
         &\exp_not:N\ctmerged_class_cell:nn{\MergedSF}{\MergedSR}
         &\exp_not:N\ctmerged_class_cell:nn{\MergedWF}{\MergedWR}\exp_not:N\\}}
  }

\ExplSyntaxOff
\CatalogLoadMerged

%% file: tables/paper_outputs.tex
\definecolor{paperlevir}{RGB}{41,112,171}
\definecolor{papersecond}{RGB}{227,137,49}
\definecolor{paperwhu}{RGB}{69,151,100}
\ExplSyntaxOn
\tl_new:N \g__paper_rows_tl
\seq_new:N \l__paper_classes_seq
\prop_new:N \l__paper_class_values_prop
\fp_new:N \l__paper_max_fp
\fp_new:N \l__paper_sum_fp
\fp_new:N \l__paper_offset_fp
\fp_new:N \l__paper_y_fp
\int_new:N \l__paper_index_int

\seq_map_inline:Nn \g__ctscore_models_seq
  {\cs_gset:cpx{g__paper_rank_#1}
    {\fp_eval:n{(\catalog_fast_score:n{levircc/2/#1/mean/macro}
      +\catalog_fast_score:n{secondcc/2/#1/mean/macro}
      +\catalog_fast_score:n{whucdc/2/#1/mean/macro})/3}}}
\cs_new_protected:Npn \paper_sort:N #1
  {\seq_sort:Nn #1
    {\fp_compare:nNnTF{\use:c{g__paper_rank_##1}}>{\use:c{g__paper_rank_##2}}
      {\sort_return_swapped:}
      {\fp_compare:nNnTF{\use:c{g__paper_rank_##1}}<{\use:c{g__paper_rank_##2}}
        {\sort_return_same:}
        {\str_compare:nNnTF{##1}>{##2}{\sort_return_swapped:}{\sort_return_same:}}}}}
\paper_sort:N \g__ctscore_models_seq
\cs_set_eq:cc {g__paper_rank_ResNet34}{g__paper_rank_ResNet-34}
\cs_set_eq:cc {g__paper_rank_ResNet50-A1}{g__paper_rank_ResNet-50}
\paper_sort:N \g__ctmerged_models_seq
\NewExpandableDocumentCommand \PaperOutputRows {} {\tl_use:N \g__paper_rows_tl}
\NewDocumentCommand \PaperSharedOrder {} {Models~follow~one~ascending~order~defined~by~the~mean~Stage~2~mean~Macro-F1~across~the~three~separately~trained~datasets;~the~same~order~is~retained~in~the~unified-training~tables.}
\NewDocumentCommand \PaperDatasetPartitions {mm}
  {#2:~\ctcsv_number:n{\ctcsv_value:n{#1/split/train}}/
   \ctcsv_number:n{\ctcsv_value:n{#1/split/val}}/
   \ctcsv_number:n{\ctcsv_value:n{#1/split/test}}}
\NewDocumentCommand \PaperSupervisionBrief {mm}
  {#2~contains~\ctcsv_number:n{\ctcsv_value:n{#1/supervision/negative}}~no-change~pairs~and~
   \ctcsv_number:n{\ctcsv_value:n{#1/flag/changed}}~change~pairs,~of~which~
   \ctcsv_number:n{\ctcsv_value:n{#1/supervision/unobserved}}~have~no~attribute~labels}

\cs_new:Npn \paper_count:nnn #1#2#3
  {\prop_if_in:NnTF\g__ctcsv_data_prop{#1/#2/#3}
    {\ctcsv_value:n{#1/#2/#3}}{0}}
\cs_new_protected:Npn \paper_short_label:n #1
  {\str_case:nnF{#1}
    {{transport_infrastructure}{Transport~infra.}{residential_area}{Residential~area}
     {construction_site}{Construction~site}{industrial_area}{Industrial~area}}
    {\ctcsv_label:n{#1}}}
\NewDocumentCommand \PaperClassFrequencyPlot {m}
  {
    \group_begin:\scriptsize
    \seq_set_eq:Nc \l__paper_classes_seq {g__ctcsv_#1_seq}
    \seq_put_right:Nn \l__paper_classes_seq {none}
    \fp_zero:N \l__paper_max_fp
    \seq_map_inline:Nn \l__paper_classes_seq
      {\fp_set:Nn \l__paper_sum_fp
        {\paper_count:nnn{levircc}{#1}{##1}+\paper_count:nnn{secondcc}{#1}{##1}+\paper_count:nnn{whucdc}{#1}{##1}}
       \fp_set:Nn \l__paper_max_fp {max(\l__paper_max_fp,\l__paper_sum_fp)}}
    \setlength{\unitlength}{\dim_eval:n{\linewidth/180}}
    \begin{picture}(180,\int_eval:n{26+12*\seq_count:N\l__paper_classes_seq})
    \int_zero:N \l__paper_index_int
    \seq_map_inline:Nn \l__paper_classes_seq
      {
        \fp_set:Nn \l__paper_y_fp{22+12*(\seq_count:N\l__paper_classes_seq-\l__paper_index_int-.5)}
        \catalog_fast_text:nnnn{0}{\l__paper_y_fp}{l}{\paper_short_label:n{##1}}
        \fp_zero:N \l__paper_offset_fp
        \clist_map_inline:nn{levircc,secondcc,whucdc}
          {
            \catalog_fast_bar:nnnnn{82+\l__paper_offset_fp}{\l__paper_y_fp-3}
              {70*\paper_count:nnn{####1}{#1}{##1}/\l__paper_max_fp}{6}
              {\str_case:nn{####1}{{levircc}{paperlevir}{secondcc}{papersecond}{whucdc}{paperwhu}}}
            \fp_add:Nn\l__paper_offset_fp{70*\paper_count:nnn{####1}{#1}{##1}/\l__paper_max_fp}
          }
        \fp_set:Nn \l__paper_sum_fp
          {\paper_count:nnn{levircc}{#1}{##1}+\paper_count:nnn{secondcc}{#1}{##1}+\paper_count:nnn{whucdc}{#1}{##1}}
        \catalog_fast_text:nnnn{84+\l__paper_offset_fp}{\l__paper_y_fp}{l}{\ctcsv_number:n{\l__paper_sum_fp}}
        \int_incr:N \l__paper_index_int
      }
    \catalog_fast_line:nnnn{82}{20}{152}{20}
    \catalog_fast_text:nnnn{82}{12}{c}{0}
    \catalog_fast_text:nnnn{152}{12}{c}{\ctcsv_number:n{\l__paper_max_fp}}
    \catalog_fast_text:nnnn{117}{1}{c}{Annotation~entries}
    \end{picture}\group_end:
  }

\NewDocumentCommand \PaperPrepareSelectedModels {}
  {
    \tl_gclear:N \g__paper_rows_tl
    \clist_map_inline:nn{levircc,secondcc,whucdc}
      {\csvreader[respect~all]{tables/##1/models/best_models.csv}
        {1=\PaperStage,2=\PaperBackbone,3=\PaperSelection,8=\PaperEpoch,9=\PaperValidation}
        {\tl_gput_right:Nx\g__paper_rows_tl
          {\exp_not:N\ctcross_dataset:n{##1}&\PaperStage
           &\exp_not:N\catalog_model:n{\PaperBackbone}
           &\exp_not:N\ctscore_number:n{\PaperSelection}&\PaperEpoch
           &\exp_not:N\ctscore_number:n{\PaperValidation}\exp_not:N\\}}}
  }
\NewDocumentCommand \PaperPrepareStageGains {}
  {
    \tl_gclear:N \g__paper_rows_tl
    \seq_map_inline:Nn\g__ctscore_models_seq
      {\tl_gput_right:Nn\g__paper_rows_tl{##1}
       \clist_map_inline:nn{levircc,secondcc,whucdc}
         {\clist_map_inline:nn{object,attribute,event,mean}
           {\tl_gput_right:Nn\g__paper_rows_tl
             {&\ctmerged_difference:n{\catalog_fast_score:n{####1/2/##1/########1/macro}-\catalog_fast_score:n{####1/1/##1/########1/macro}}}}}
       \tl_gput_right:Nn\g__paper_rows_tl{\\}}
  }
\cs_new_protected:Npn \paper_load_class_dataset:nn #1#2
  {
    \CatalogLoadClasses{#2}{#1}
    \seq_map_inline:Nn \g__catalog_classes_seq
      {\seq_if_in:NnF \l__paper_classes_seq {##1}
        {\seq_put_right:Nn \l__paper_classes_seq {##1}}}
    \prop_map_inline:Nn \g__catalog_class_prop
      {\prop_put:Nnn \l__paper_class_values_prop {#2/##1}{##2}}
  }
\cs_new_protected:Npn \paper_append_class_cells:nn #1#2
  {
    \prop_if_in:NnTF \l__paper_class_values_prop {#1/1/#2/support}
      {\tl_gput_right:Nx \g__paper_rows_tl
        {&\exp_not:N\ctcsv_number:n
            {\prop_item:Nn \l__paper_class_values_prop {#1/1/#2/support}}
         &\exp_not:N\ctscore_number:n
            {\prop_item:Nn \l__paper_class_values_prop {#1/1/#2/f1}}
         &\exp_not:N\ctscore_number:n
            {\prop_item:Nn \l__paper_class_values_prop {#1/2/#2/f1}}}}
      {\tl_gput_right:Nn \g__paper_rows_tl
        {&\textemdash&\textemdash&\textemdash}}
  }
\cs_new_protected:Npn \paper_append_class_family:n #1
  {
    \prop_clear:N \l__paper_class_values_prop
    \seq_clear:N \l__paper_classes_seq
    \clist_map_inline:nn {levircc,secondcc,whucdc}
      {\paper_load_class_dataset:nn {#1}{##1}}
    \seq_sort:Nn \l__paper_classes_seq
      {\str_compare:nNnTF {##1}>{##2}
        {\sort_return_swapped:}{\sort_return_same:}}
    \tl_gput_right:Nx \g__paper_rows_tl
      {\exp_not:N\rowcolor{paper#1bg}
       \exp_not:N\multicolumn{10}{@{}l@{}}
         {\exp_not:N\textbf{\str_case:nn{#1}{{object}{OBJECT}{attribute}{ATTRIBUTE}{event}{EVENT}}}}
       \exp_not:N\\}
    \seq_map_inline:Nn \l__paper_classes_seq
      {
        \tl_gput_right:Nx \g__paper_rows_tl
          {\exp_not:N\rowcolor{paper#1bg}}
        \tl_gput_right:Nn \g__paper_rows_tl {\ctcsv_label:n{##1}}
        \clist_map_inline:nn {levircc,secondcc,whucdc}
          {\paper_append_class_cells:nn {####1}{##1}}
        \tl_gput_right:Nn \g__paper_rows_tl {\\}
      }
    \str_if_eq:nnF {#1}{event}
      {\tl_gput_right:Nn \g__paper_rows_tl {\midrule[0.6pt]}}
  }
\NewDocumentCommand \PaperPrepareClassScores {}
  {
    \tl_gclear:N\g__paper_rows_tl
    \clist_map_inline:nn {object,attribute,event}
      {\paper_append_class_family:n {##1}}
  }
\NewDocumentCommand \PaperPrepareCrossScores {m}
  {
    \tl_gclear:N\g__paper_rows_tl
    \clist_map_inline:nn{levircc,secondcc,whu-cdc}
      {\clist_map_inline:nn{levircc,secondcc,whu-cdc}
        {\tl_gput_right:Nn\g__paper_rows_tl{\ctcross_dataset:n{##1}&\ctcross_dataset:n{####1}}
         \clist_map_inline:nn{object,attribute,event}
           {\tl_gput_right:Nx\g__paper_rows_tl
             {&\exp_not:N\ctcross_pair:nnnn{\ctcross_stage:nn{#1}{########1}}{########1}{##1}{####1}
              &\exp_not:N\ctcross_delta:nnnn{\ctcross_stage:nn{#1}{########1}}{########1}{##1}{####1}}}
         \tl_gput_right:Nn\g__paper_rows_tl{\\}}}
  }
\cs_new:Npn \paper_merged_mean:nn #1#2
  {(\ctmerged_get:n{test/S#1~object/#2/fmacro}
    +\ctmerged_get:n{test/S#1~attribute/#2/fmacro}
    +\ctmerged_get:n{test/S#1~event/#2/fmacro})/3}
\NewDocumentCommand \PaperPrepareMergedSubsets {}
  {
    \tl_gclear:N\g__paper_rows_tl
    \clist_map_inline:nn{levircc,secondcc,whucdc,all}
      {
        \clist_map_inline:nn{1,2}
          {
            \int_compare:nNnTF{####1}={1}
              {\tl_gput_right:Nn\g__paper_rows_tl{&&}}
              {\tl_gput_right:Nn\g__paper_rows_tl
                {\multirow{-2}{*}{\str_if_eq:nnTF{##1}{all}{\CombinedDataset{}}{\ctcross_dataset:n{##1}}}
                 &\multirow{-2}{*}{\ctcsv_number:n{\ctmerged_get:n{test/S1~object/##1/samples}}~/~\ctcsv_number:n{\ctmerged_get:n{test/S1~attribute/##1/samples}}}&}}
            \tl_gput_right:Nn\g__paper_rows_tl
              {S####1&\ctmerged_test_pair:nn{S####1~object/##1}{f}
               &\ctmerged_test_pair:nn{S####1~attribute/##1}{f}
               &\ctmerged_test_pair:nn{S####1~event/##1}{f}
               &\ctscore_number:n{\paper_merged_mean:nn{####1}{##1}}\\}
          }
        \str_if_eq:nnF{##1}{all}
          {\tl_gput_right:Nn\g__paper_rows_tl{\midrule}}
      }
  }
\ExplSyntaxOff

\newcommand{\PaperClassScores}{%
\PaperPrepareClassScores
\begin{table*}[!tbp]\centering\normalfont\footnotesize\setlength{\tabcolsep}{4pt}
\renewcommand{\arraystretch}{1.08}
\caption{Class-wise comparison of selected Stage 1 and Stage 2 models. $N$ is positive test support; S1 F1 and S2 F1 are class-wise F1 scores (\%) for Stage 1 and Stage 2. Dashes indicate classes absent from a dataset. Stage 1 selects a task-specific model; Stage 2 selects one joint model by mean Macro-F1, so backbones may differ.}
\label{tab:paper-class-scores}
\begin{tabular}{@{}p{.23\textwidth}*{9}{w{r}{\dimexpr(\textwidth-.23\textwidth-18\tabcolsep)/9\relax}}@{}}\toprule
&\multicolumn{3}{c}{\LevirDataset{}}&\multicolumn{3}{c}{\SecondDataset{}}&\multicolumn{3}{c}{\WhuDataset{}}\\
\cmidrule(lr){2-4}\cmidrule(lr){5-7}\cmidrule(lr){8-10}
Class&$N$&S1 F1&S2 F1&$N$&S1 F1&S2 F1&$N$&S1 F1&S2 F1\\\midrule
\PaperOutputRows\bottomrule\end{tabular}\end{table*}}

\makeatletter
\newcommand{\PaperFigureCaption}[2]{%
  \begingroup\def\@captype{figure}\caption{#1}\label{#2}\endgroup}

\makeatother

\newcommand{\PaperMergedSubsetsContent}{%
\PaperPrepareMergedSubsets
\centering\normalfont\scriptsize
\setlength{\tabcolsep}{4pt}\renewcommand{\arraystretch}{1.08}
\caption{Unified training: selected-checkpoint test results for Stage 1 (S1) and Stage 2 (S2). Task cells report Micro-F1 / Macro-F1 (\%); Mean averages the three task Macro-F1 scores. $N/N_A$ denotes object/event examples and evaluated attribute examples. Stage 1 uses \CatalogMergedModel{1}{object}, \CatalogMergedModel{1}{attribute}, and \CatalogMergedModel{1}{event} for object, attribute, and event tasks, respectively; Stage 2 uses \CatalogMergedModel{2}{object} for all tasks. These scores use recomputed checkpoint predictions; Table~\ref{tab:paper-merged-models} uses archived class-level counts.}
\label{tab:paper-merged-subsets}
\begin{tabular}{@{}w{l}{\dimexpr(\textwidth-12\tabcolsep)*16/100\relax}w{c}{\dimexpr(\textwidth-12\tabcolsep)*16/100\relax}w{c}{\dimexpr(\textwidth-12\tabcolsep)*8/100\relax}*{3}{w{c}{\dimexpr(\textwidth-12\tabcolsep)*16/100\relax}}w{c}{\dimexpr(\textwidth-12\tabcolsep)*12/100\relax}@{}}\toprule
Test subset&$N/N_A$&Stage&\makecell{Object\\{\scriptsize Micro / Macro-F1}}&\makecell{Attribute\\{\scriptsize Micro / Macro-F1}}&\makecell{Event\\{\scriptsize Micro / Macro-F1}}&\makecell{Mean\\{\scriptsize Macro-F1}}\\\midrule
\PaperOutputRows\bottomrule\end{tabular}}

%% file: tables/model_stage_scores.tex
\begin{table*}[!t]
    \centering
    \caption{Stage 1 and Stage 2 model scores across three datasets. Each task cell reports Micro-F1 / Macro-F1 (\%). Within each dataset, Stage 1 task pairs with the highest Macro-F1 are bold. For Stage 2, only the three task pairs and mean Macro-F1 of the model with the highest mean Macro-F1 are bold.}
    \label{tab:model-stage-scores}
    \footnotesize
    \setlength{\tabcolsep}{2pt}
    \renewcommand{\arraystretch}{1.02}
    \PaperPrepareCombinedModelRows
    \begin{tabular*}{\textwidth}{@{\extracolsep{\fill}}l*{7}{r}@{}}
        \toprule
        \multicolumn{8}{c}{\textbf{\LevirDataset{}}} \\
        \midrule
        & \multicolumn{3}{c}{Stage 1} & \multicolumn{4}{c}{Stage 2} \\
        \cmidrule(lr){2-4}\cmidrule(lr){5-8}
        Model & Object & Attribute & Event & Object & Attribute & Event & Mean Macro-F1 \\
        \midrule
        \PaperModelScoreRows{levircc}
        \midrule
        \multicolumn{8}{c}{\textbf{\SecondDataset{}}} \\
        \midrule
        & \multicolumn{3}{c}{Stage 1} & \multicolumn{4}{c}{Stage 2} \\
        \cmidrule(lr){2-4}\cmidrule(lr){5-8}
        Model & Object & Attribute & Event & Object & Attribute & Event & Mean Macro-F1 \\
        \midrule
        \PaperModelScoreRows{secondcc}
        \midrule
        \multicolumn{8}{c}{\textbf{\WhuDataset{}}} \\
        \midrule
        & \multicolumn{3}{c}{Stage 1} & \multicolumn{4}{c}{Stage 2} \\
        \cmidrule(lr){2-4}\cmidrule(lr){5-8}
        Model & Object & Attribute & Event & Object & Attribute & Event & Mean Macro-F1 \\
        \midrule
        \PaperModelScoreRows{whucdc}
        \bottomrule
    \end{tabular*}
\end{table*}

%% file: tables/fusion_ablation.tex
\ExplSyntaxOn
\NewDocumentCommand \FusionDataset {m}
  {\str_case:nnF {#1}
    {{levircc}{\LevirDataset{}}{secondcc}{\SecondDataset{}}
     {whucdc}{\WhuDataset{}}{all_merged}{\CombinedDataset{}}}{#1}}
\NewDocumentCommand \FusionScore {mm}
  {\CatalogPercent{#1}\,(%
    \fp_compare:nNnTF {#1}>{#2}{\ensuremath{+}}{\fp_compare:nNnT {#1}<{#2}{\ensuremath{-}}}%
    \fp_compare:nNnTF {abs(100*(#1-#2))}<{0.005}
      {\num[round-mode=places,round-precision=3,round-pad=true]{\fp_eval:n{abs(100*(#1-#2))}}}
      {\CatalogDecimal{\fp_eval:n{abs(100*(#1-#2))}}}%
    )}
\ExplSyntaxOff
\CatalogPrepareCsv{tables/fusion_ablation.csv}
  {1=\FuDataset,2=\FuBackbone,
   9=\FuObjGlobalOne,10=\FuObjSpatialOne,
   11=\FuAttrGlobalOne,12=\FuAttrSpatialOne,
   13=\FuEventGlobalOne,14=\FuEventSpatialOne,
   15=\FuObjGlobalTwo,16=\FuAttrGlobalTwo,17=\FuEventGlobalTwo,
   18=\FuObjSpatialTwo,19=\FuAttrSpatialTwo,20=\FuEventSpatialTwo}
  {\noexpand\FusionDataset{\FuDataset}&\FuBackbone&
   \noexpand\FusionScore{\FuObjSpatialOne}{\FuObjGlobalOne}&
   \noexpand\FusionScore{\FuAttrSpatialOne}{\FuAttrGlobalOne}&
   \noexpand\FusionScore{\FuEventSpatialOne}{\FuEventGlobalOne}&
   \noexpand\FusionScore{\FuObjSpatialTwo}{\FuObjGlobalTwo}&
   \noexpand\FusionScore{\FuAttrSpatialTwo}{\FuAttrGlobalTwo}&
   \noexpand\FusionScore{\FuEventSpatialTwo}{\FuEventGlobalTwo}\noexpand\\}
\begin{table*}[!t]\centering\scriptsize
\caption{Spatial-fusion Macro-F1 (\%) for each label family, with the difference from the matched global-fusion model in parentheses. $\Delta$ is spatial minus global in percentage points, calculated before rounding. Stage 1 columns refer to three independently trained task models; Stage 2 columns refer to one joint model. Each dataset contributes a fixed subset of three backbones selected using the originally recorded global Stage 2 rankings.}
\label{tab:fusion-ablation}
\setlength{\tabcolsep}{2pt}
\renewcommand{\arraystretch}{0.98}
\begin{tabular*}{\textwidth}{@{\extracolsep{\fill}}llrrrrrr@{}}\toprule
&&\multicolumn{3}{c}{Stage 1: spatial score ($\Delta$)}&\multicolumn{3}{c}{Stage 2: spatial score ($\Delta$)}\\
\cmidrule(lr){3-5}\cmidrule(lr){6-8}
Dataset&Backbone&Object&Attribute&Event&Object&Attribute&Event\\\midrule
\CatalogRows\bottomrule\end{tabular*}
\end{table*}

\begin{figure*}[!t]\centering
\includegraphics[width=0.75\textwidth]{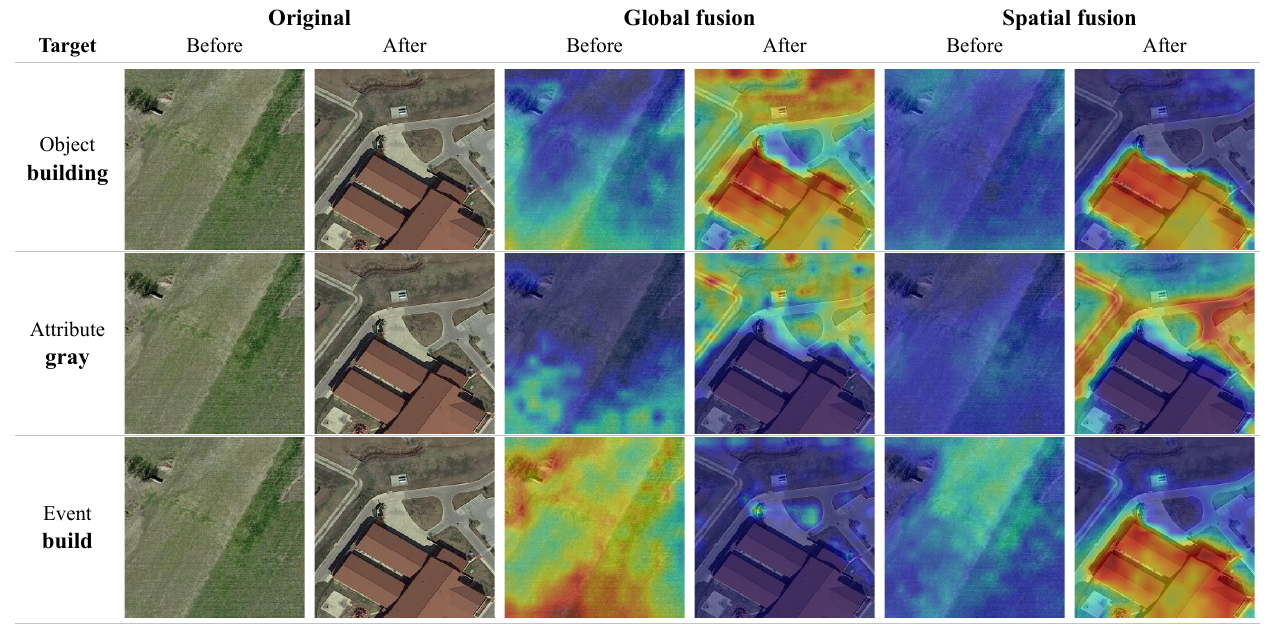}
\caption{Global versus spatial fusion for DINOv3 ViT-Base Stage 2 models trained on \CombinedDataset{}. All rows use the same \LevirDataset{} image pair from the \CombinedDataset{} test set, with building, gray, and build as positive object, attribute, and event targets. Original panels retain the source RGB pixels. Grad-CAM explains the complete class logit at the final per-date backbone feature maps in both models. Each model and target uses a shared positive-map maximum across the two dates; intensities are not calibrated across models.}
\label{fig:global-spatial-gradcam}
\end{figure*}